%% file: main.tex
\RequirePackage{fix-cm}
\PassOptionsToPackage{nopatch=footnote}{microtype}
\PassOptionsToPackage{table}{xcolor}
\documentclass[numbers]{mhug}

\usepackage[font=footnotesize,skip=3pt,subrefformat=parens]{subcaption}
\usepackage{setspace}
\input{preamble}

\input{notation}

\title{\ourmethod: Keeping Manual and Non-Manual Cues in 3D Sign Language Motion Through Occlusion and Blur%
  \texorpdfstring{\\[4pt]{\sffamily\mdseries\fontsize{10}{12}\selectfont\href{https://keepsign-3d.pages.dev/}{https://keepsign-3d.pages.dev}}}{}}

\author[1]{Gloria Isotton}
\author[1]{Niccolò Biondi}
\author[1]{Chang Liu}
\author[2]{Davide Talon}
\author[1]{Elisa Ricci}

\affiliation[1]{University of Trento, Italy}
\affiliation[2]{Fondazione Bruno Kessler, Italy}

\input{sec/0_abstract}

\date{\today}

\begin{document}
\maketitle
\input{sec/teaser}

\input{sec/1_intro}

\input{sec/fig_method}

\input{sec/2_related}
\input{sec/3_method}
\input{sec/4_experiments}

\input{sec/5_conclusion}
\input{sec/6_llm}
\input{sec/ack}

{
    \small
    \bibliographystyle{ieeenat_fullname}
    \bibliography{main}
}

\input{sec/supp/0_supp}
\end{document}

%% file: preamble.tex
\providecommand{\vs}{\emph{vs.}\@\xspace}
\ifPDFTeX\else
\fi
\usepackage{pifont}
\definecolor{oursaccent}{HTML}{3F5BF2}      %
\colorlet{oursaccenttext}{oursaccent}       %
\definecolor{oursbg}{HTML}{EDF0FF}          %
\definecolor{signface}{HTML}{F0657A}        %
\definecolor{signhands}{HTML}{14A6A0}       %
\definecolor{signbetter}{HTML}{1F9D63}      %
\definecolor{signworse}{HTML}{E0453A}       %
\colorlet{signnavy}{oursaccent}             %
\newcommand{\tsd}[1]{{\color{black!55}\,\scalebox{0.7}{$\pm$#1}}}  %
\newcommand{\tbest}[1]{\textbf{#1}}                               %
\newcommand{\tsecond}[1]{\underline{#1}}                           %
\newcommand{\oursrow}{\rowcolor{oursbg}}
\newcommand{\oursname}{\textcolor{oursaccenttext}{\ourmethod}}
\newcommand{\tabgroup}[2]{\multicolumn{#1}{@{}l}{\textcolor{oursaccenttext}{#2}}}  %
\colorlet{lveheat}{oursaccent}
\newcommand{\tfr}[1]{{\color{black!55}\scriptsize #1}}              %

\makeatletter
\newcommand{\mhug@fauxsc}[1]{{\fontsize{\fpeval{0.78*\f@size}}{\f@baselineskip}\selectfont #1}}
\DeclareRobustCommand{\keepsignname}[1][]{%
  \ifx\f@family\rmdefault
    \textsc{KeepSign#1}%
  \else
    K\mhug@fauxsc{EEP}S\mhug@fauxsc{IGN}#1%
  \fi}
\makeatother

\newcommand{\ourmethod}{\texorpdfstring{\keepsignname}{KeepSign}\xspace} %

\usepackage[normalem]{ulem}

\usepackage{tabularx}
\usepackage{multirow}

\newcommand{\suppmat}{Appendix}
\usepackage[percent]{overpic}
\usepackage{graphicx}

\ifPDFTeX\pdfsuppressptexinfo=-1\fi
\newcommand{\cslc}{CSL-Daily~\citep{csldaily}\xspace}
\newcommand{\phoenixc}{PHOENIX-2014T~\citep{phoenix}\xspace}
\newcommand{\mskac}{MSKA~\citep{guan2025mska}\xspace}
\newcommand{\cosignc}{CoSign~\citep{jiao2023cosign}\xspace} %
\newcommand{\unisignc}{Uni-Sign~\citep{li2025uni}\xspace}
\newcommand{\cvsltc}{CV-SLT~\citep{zhao2024conditional}\xspace} 
\newcommand{\osxc}{OSX~\citep{lin2023one}\xspace}
\newcommand{\sokec}{SOKE~\citep{zuo2025signs}\xspace}
\newcommand{\smplestxc}{SMPLest-X~\citep{yin2025smplest}\xspace}
\newcommand{\sgnfyc}{SGNify~\citep{forte2023reconstructing}\xspace}
\newcommand{\trivisc}{TriViS~\citep{trivis}\xspace}

\newcommand{\csl}{CSL-Daily\xspace}
\newcommand{\phoenix}{PHOENIX-2014T\xspace}
\newcommand{\mska}{MSKA\xspace}
\newcommand{\cosign}{CoSign\xspace}
\newcommand{\unisign}{Uni-Sign\xspace}
\newcommand{\cvslt}{CV-SLT\xspace}
\newcommand{\soke}{SOKE\xspace}
\newcommand{\osx}{OSX\xspace}
\newcommand{\smplestx}{SMPLest-X\xspace}
\newcommand{\sgnfy}{SGNify\xspace}
\newcommand{\trivis}{TriViS\xspace}
\newcommand{\sokestar}{SOKE$^{*}$\xspace} %

\newcommand{\inlineColorbox}[2]{\begingroup\setlength{\fboxsep}{1pt}\colorbox{#1}{\hspace*{2pt}\vphantom{Ay}#2\hspace*{2pt}}\endgroup}

\definecolor{initialcolor}{HTML}{d9ecde}
\definecolor{faceocclusioncolor}{HTML}{f7d3da}
\definecolor{fusioncolor}{HTML}{dee1fa}
\definecolor{blurcolor}{HTML}{f9f2c5}

 \usepackage{bm}

%% file: notation.tex
\usepackage{bbold}

%% file: sec/0_abstract.tex
\abstract{%
Sign language models increasingly rely on 3D motion extracted from monocular video by general-purpose human mesh estimators.
These estimators lose the handshape and the face, which carry lexical and grammatical meaning, when the signer's own hands interfere: fast motion blurs the handshape, and the hands hide the mouth. Both degradations are typically short-lived, with lost cues often remaining observable in neighboring frames.
We present \ourmethod, a pipeline built on off-the-shelf estimators that scores how reliable the hands and the face are in each frame and recovers unreliable frames from reliable neighbors.
Sign phonology determines how each cue is recovered: a held handshape is copied from sharper frames without training, whereas a mouthing, which continues behind the hand, is inferred by a temporal face residual trained on synthetic hand--face occlusions.
Compared with the motion publicly released by a sign-specific method, \ourmethod reduces recognition WER by up to 6.0 points and improves translation BLEU-4 by up to 4.6 points on two benchmarks.
We will publicly release code, the trained models and data.%
}

%% file: sec/teaser.tex
\begin{figure}[!b]
    \centering
    \includegraphics[width=0.92\linewidth]{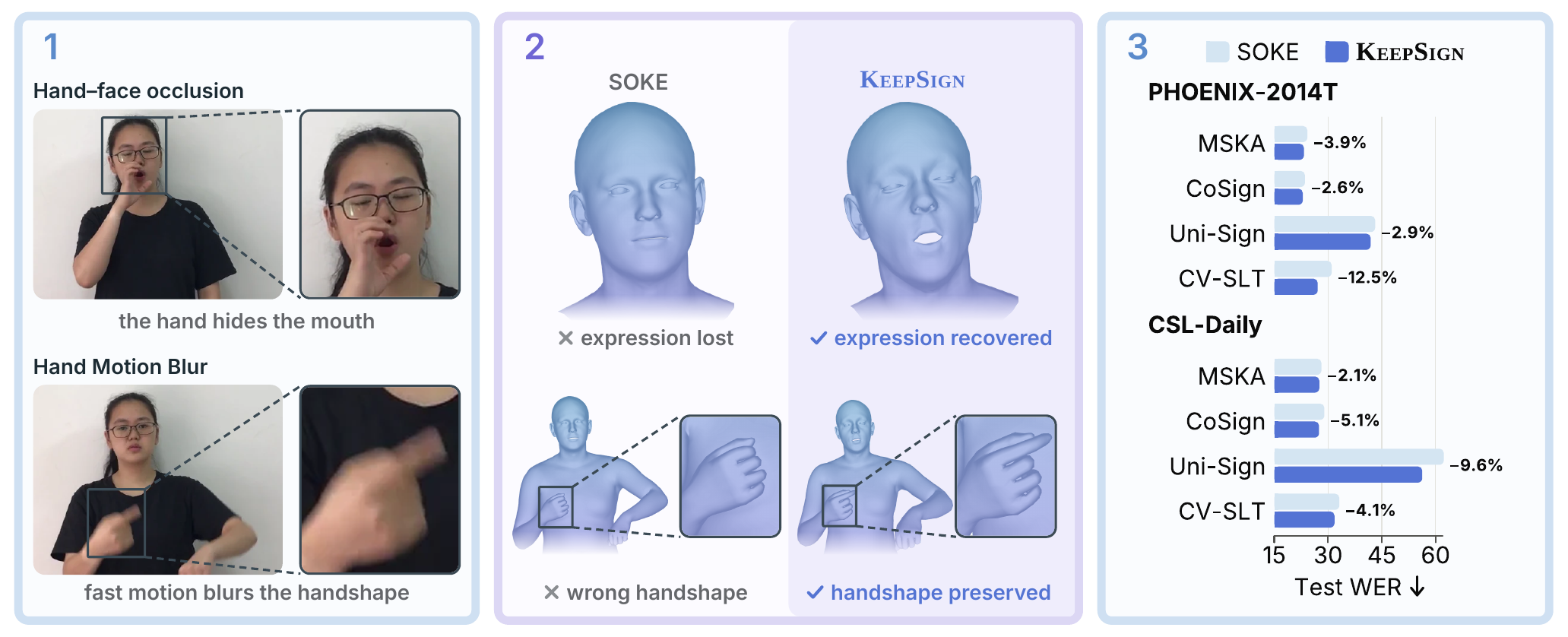}
    \caption{
    \textbf{Existing 3D motion estimators miss signing's meaningful cues.}
{(1)~Two challenges affect 3D motion reconstruction: the hand hides the mouth (\textit{hand--face occlusion}), and fast motion blurs the handshape (\textit{hand motion blur}).}
(2)~On such frames, \soke~\cite{zuo2025signs} loses the facial expression and the handshape, while \ourmethod recovers both.
(3)~Test WER of four models on \phoenixc and \cslc, trained on \soke poses (light blue) or on \ourmethod ones (dark blue).
With \ourmethod, WER drops by up to 12.5\%.
    }
    \label{fig:teaser}
\end{figure}

%% file: sec/1_intro.tex
\section{Introduction}
\label{sec:intro}
Sign languages are the primary means of communication for more than 70 million deaf and hard-of-hearing
people~\cite{wfd}.
They are natural languages with their own phonology, morphology and syntax, expressed through the simultaneous use of the hands, the body and the
face~\cite{Sandler_Lillo-Martin_2006,10.3389/fpsyg.2022.992589}.
Models for sign language recognition, translation and generation increasingly represent signing as 3D parametric
motion, such as SMPL-X~\cite{SMPL-X:2019}, rather than as RGB frames or 2D
keypoints~\citep{zuo2024simple, baltatzis2024neural, zuo2025signs, liu2026kinematics, forte2023reconstructing, zuo2026madis, khan2025signflow, yu2024signavatars}.
This motion is compact, independent from the signer's appearance or background, and can drive
avatars~\cite{zuo2025signs, zuo2026madis} or feed recognition and translation
models~\citep{zhang2026large, kratimenos2021independent, liu2026kinematics, fang2025signx}.
Because 3D capture is expensive, it is extracted from monocular video~\cite{zuo2025signs, yu2024signavatars} with
estimators built for generic human motion~\cite{cai2023smplerx,pavlakos2024reconstructing,liu2025teaser}.

Signing, however, differs from generic human motion: the hands move fast and often pass in front of the face, precisely where the linguistic information lies (\cref{fig:teaser}.1).
In the \textit{manual channel}, handshape distinguishes signs, and two signs can differ in handshape alone~\cite{stokoe2005sign}.
Yet fast movements cause \textit{hand motion blur}, and the estimated fingers no longer match the true handshape.
In the \textit{non-manual channel}, mouthings and facial expressions carry lexical and grammatical information~\cite{boyesbraem2001hands,pfau2010nonmanuals}.
Yet, many signs are articulated on or near the face~\cite{stokoe2005sign}, causing frequent \textit{hand--face occlusions} that hide these cues from the estimator.
On a 3D benchmark, these are small errors on a few frames; for a sign language model, they are errors on the cues
that separate one sign or one sentence from another.

Sign-specific pipelines address these failures only in part.
They add upper-body reconstruction~\cite{zuo2024simple}, linguistic hand priors~\cite{forte2023reconstructing}, or learned hand and body priors~\cite{Kundu_2026_WACV}.
A prior makes a blurred hand plausible, but not necessarily correct, and none of these pipelines recovers facial motion under hand occlusion.
Moreover, corpora of extracted motion are often released without the pipeline that produced them~\cite{zuo2025signs,yu2024signavatars,baltatzis2024neural}.
This limits reproducibility, hinders adaptation to new sign languages and downstream comparisons.

Our key observation is that the failures caused by hand motion blur and hand--face occlusion share a common origin and a common temporal structure.
The origin is the signer's own hands: moving fast, they \textit{blur} themselves; passing in front of the face, they \textit{occlude} it.
{Both corruptions are typically short-lived. Phonological models describe signing as sequences of movements and holds, with handshape often preserved across movement segments~\citep{Liddellmovementhold}. Thus, blurred handshapes can be recovered from neighboring sharp frames, while facial expressions obscured by the hands can be inferred from their temporal evolution~\citep{boyesbraem2001hands}.}
Building on this observation, we introduce \textbf{\ourmethod} (\cref{fig:teaser}.2). Our approach first estimates an SMPL-X sequence frame by frame.
It then scores how reliable the hands and the face are in each frame, and corrects only the unreliable ones; reliable frames stay close to the initial estimate.
Blurred hands are fixed without training: when the sharper frames on both sides show the same handshape, the blurred frame {keeps that handshape between them.}
Occluded faces need a learned model, because the mouth keeps moving behind the hand and cannot be copied from nearby frames.
A temporal face residual, trained on unoccluded faces with real signing hands pasted over them, infers the face in these frames{, keeping the mouthing}.
The output is a single SMPL-X sequence of body, hands and face.

We evaluate \ourmethod on 3D reconstruction (\sgnfyc, \trivisc) and on downstream recognition and translation (\phoenixc, \cslc).
\ourmethod achieves the lowest TR-V2V error on \sgnfyc, also under synthetic motion blur, and the lowest lip error in 8 of the 10 hand--face occlusion settings of \trivisc.
Compared with the released \soke poses, it lowers recognition WER by up to 6.0 points and raises translation BLEU-4 by up to 4.6 points on \phoenixc and \cslc (\cref{fig:teaser}.3).

Our main \textbf{contributions} are:
(i)~we investigate reliability-guided temporal recovery, where per-frame blur and occlusion scores decide which frames to correct, and sign phonology decides how, transferring held handshapes without training and refining occluded faces with a model trained on synthetic hand--face occlusions;
(ii) we propose ~\ourmethod, to our knowledge the first pipeline for 3D sign language motion from monocular video that keeps both the handshape under motion blur and the face under hand--face occlusion;
(iii)~we evaluate ~\ourmethod on 3D reconstruction and on downstream recognition and translation, with four models on two benchmarks.

%% file: sec/fig_method.tex
\begin{figure}[t]
    \centering
    \includegraphics[width=\linewidth]{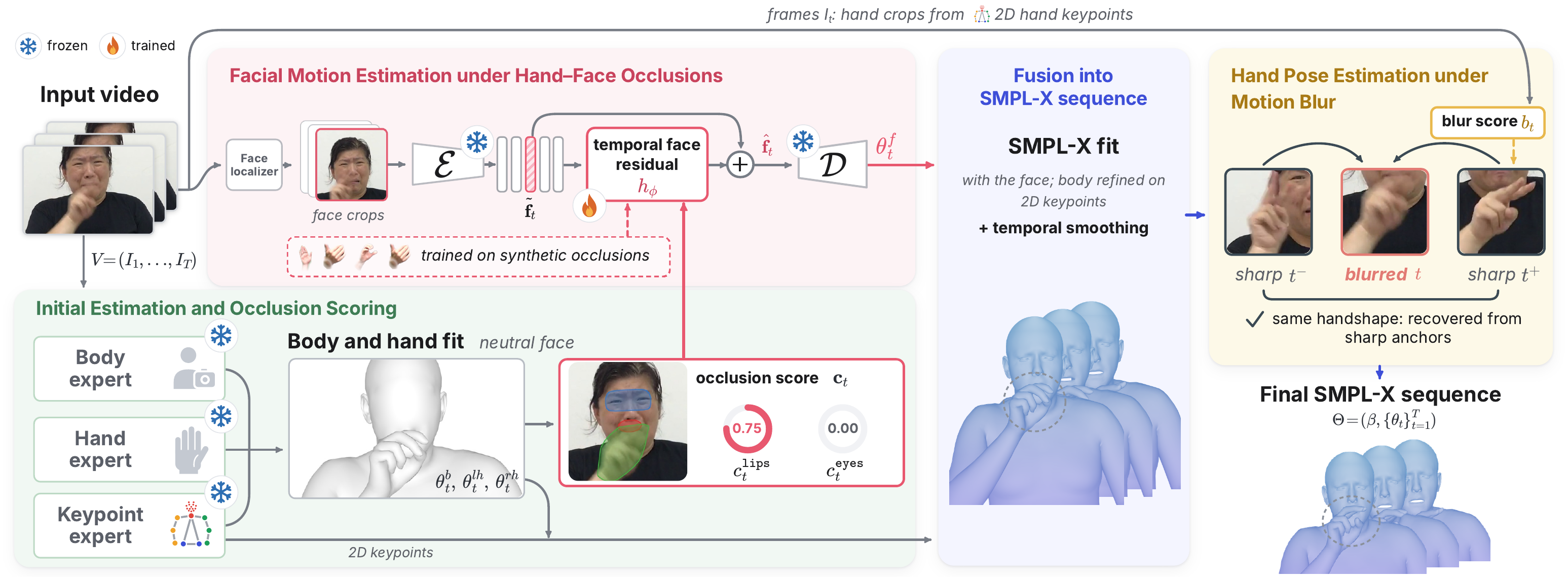}
    \caption{\textbf{Overview of \ourmethod}.
    Given a monocular signing video, our pipeline reconstructs an SMPL-X motion sequence in four stages.
(1)~\inlineColorbox{initialcolor!60}{\emph{Initial Estimation and Occlusion Scoring:}}
frozen experts estimate body, hands, and 2D keypoints.
Body and hand fitting with a neutral face yields per-frame lip and eye occlusion scores.
(2)~\inlineColorbox{faceocclusioncolor!60}{\emph{Facial Motion Estimation under Hand--Face Occlusions:}}
a temporal residual model refines facial features using occlusion scores and neighboring frames, then decodes them into facial parameters.
(3)~\inlineColorbox{fusioncolor!60}{\emph{Fusion into SMPL-X sequence:}}
the refined face is combined with body and hands; body pose and shape are optimized against 2D keypoints, followed by temporal smoothing.
(4)~\inlineColorbox{blurcolor!60}{\emph{Hand Pose Estimation under Motion Blur:}}
blur scores and handshape agreement between sharper frames before and after each target frame control the transfer of reliable hand poses to blurred frames.
Only the temporal face residual model and its gate are trained; all pretrained estimators remain frozen.}
    \label{fig:method}
\end{figure}

%% file: sec/2_related.tex
\section{Related work}
\label{sec:related}
\noindent\textbf{Expressive 3D Human Reconstruction.}\quad
Unlike 2D whole-body keypoints~\citep{yang2023effective,DBLP:conf/cvpr/LiCLG26,DBLP:conf/eccv/KhirodkarBMZJSAS24}, parametric models such as Adam, SMPL-X and GHUM represent body, hands and face in a single 3D model~\citep{DBLP:conf/cvpr/JooSS18,SMPL-X:2019,DBLP:conf/cvpr/XuBZFSS20}. They are fitted to images by optimization~\citep{xiang2019monocular,SMPL-X:2019} or regressed from RGB, with body-guided refinement of hands and face~\citep{ExPose:2020,PIXIE:2021,Moon_2022_CVPRW_Hand4Whole,pymafx2023}, single-stage architectures such as OSX and AiOS~\citep{lin2023one,Sun_2024_CVPR}, or larger training data, as in SMPLer-X, SMPLest-X and PEAR~\citep{cai2023smplerx,yin2025smplest,wu2026pear}. Modular approaches such as FrankMocap~\citep{rong2021frankmocap} combine specialized estimators, including hand models such as HaMeR and WiLoR~\citep{pavlakos2024reconstructing,Potamias_2025_CVPR}, and video-based methods such as WHAM and GVHMR recover coherent body motion in global coordinates~\citep{wham:cvpr:2024,shen2024gvhmr}. None is designed for signing videos, where the hands are small, move fast and often occlude the face.

\noindent\textbf{Faces and Hands under Occlusion and Blur.}\quad
SPECTRE~\citep{filntisis2023spectre} improves mouth articulation through visual speech supervision, while SMIRK~\citep{SMIRK:CVPR:2024} and TEASER~\citep{liu2025teaser} target accurate 3D facial expressions; none explicitly addresses facial motion under hand occlusion. Decaf~\citep{DecafTOG2023} and DICE~\citep{wudice} reconstruct hand--face interactions, focusing on contact and the resulting deformations rather than on the occluded articulation. For hands, BlurHandNet~\citep{Oh_2023_CVPR} recovers 3D hand motion from a single blurry image, and Deformer~\citep{Fu_2023_ICCV} fuses neighboring video frames to make hand pose robust to blur and occlusion; both are trained for the task. \ourmethod, instead, leverages the hold and move property of signing~\citep{Liddellmovementhold} to refine blurred hand poses from sharper neighbors, without additional training.

\noindent\textbf{3D Sign Language Reconstruction.}\quad
Early work relied on skeletal representations obtained by part-wise estimation, inverse kinematics or 2D-to-3D lifting~\citep{brock2020learning,Krishna_2021_ICCV,ivashechkin2023improving}. \citet{kratimenos2021independent} first fitted SMPL-X per frame and showed its benefit for isolated sign recognition. Later methods adapt the fitting to signing through external linguistic knowledge.
SGNify~\citep{forte2023reconstructing} applies sign-class-dependent hand-pose constraints; it targets isolated signs and requires a prior segmentation for continuous signing. DexAvatar~\citep{Kundu_2026_WACV} learns hand and body pose priors from signing data to constrain ambiguous reconstructions toward plausible configurations. Both rely on optimization-based fitting, severely limiting their scalability to large corpora.
Neural Sign Actors~\citep{baltatzis2024neural}, SignAvatars~\citep{yu2024signavatars} and SOKE~\citep{zuo2025signs} build large-scale SMPL-X annotations using specialized estimators, smoothing and biomechanical constraints, but their extraction pipelines remain closed-source and struggle to model the non-manual channel.
Tamaththul3D~\citep{alghamdi2026tamaththul3d} uses inverse kinematics, while multi-view approaches~\citep{Tempfli_2026_CVPR,wang2026phosa} cannot process existing monocular corpora.
Unlike previous approaches, \ourmethod explicitly accounts for frame-wise reliability in monocular videos to recover both manual and non-manual cues from blurred hands and occluded faces, without linguistic priors.

%% file: sec/3_method.tex
\section{\texorpdfstring{\ourmethod}{KeepSign}} %
\label{sec:method}
We present \ourmethod, a pipeline that overcomes a key limitation of generic 3D motion estimators applied to sign language videos, which fail under \textit{hand motion blur} and \textit{hand--face occlusions}.
{This section first gives an overview of \ourmethod and then details its key design choices.}

\subsection{Overview}
\label{sec:method:overview}

\textbf{Problem formulation.}\quad
Given a monocular RGB video $V=(I_1,\ldots,I_T)$ of a single signer, we estimate a sequence of SMPL-X~\cite{SMPL-X:2019} parameters
$\Theta=\big(\beta,\{\theta_t\}_{t=1}^{T}\big)$, where $\beta$ is a shape shared by all frames and
$\theta_t=\big(\mathbf{r}_t,\theta^b_t,\theta^{lh}_t,\theta^{rh}_t,\theta^f_t\big)$ collects, for frame $t$, the global orientation $\mathbf{r}_t$, the body pose $\theta^b_t$, the left and right hand poses $\theta^{lh}_t$ and $\theta^{rh}_t$, and the facial parameters $\theta^f_t$ (jaw pose, eyelids and expression), together with a per-frame camera pose.
{We assume no 3D annotations and no language-specific priors, which are hard to obtain for low-resource sign languages.}

\begin{sloppypar}
\noindent\textbf{Pipeline.}\quad
\Cref{fig:method} illustrates the four main blocks of the pipeline.
\ding{172} \textit{\inlineColorbox{initialcolor!60}{Initial Estimation and Occlusion Scoring}} (\cref{sec:method:init}):
off-the-shelf estimators give per-frame body, camera, hands, 2D keypoints and face crops; body and hands are fitted into an initial SMPL-X sequence with a neutral face, used to measure how much the hands occlude the face per frame.
\ding{173} \inlineColorbox{faceocclusioncolor!60}{\textit{Facial motion under hand--face occlusions}} (\cref{sec:method:face-occlusion}):
we recover the facial motion of occluded frames with a temporal face residual model, which corrects the per-frame face estimates over a window of frames, guided by the occlusion scores and trained on synthetic hand--face occlusions.
\ding{174}~\inlineColorbox{fusioncolor!60}{\textit{Fusion into SMPL-X sequence}} (\cref{sec:method:joining}):
the refined face, the body and the hands form one SMPL-X sequence, whose body is refined against the 2D keypoints.
\ding{175}~\inlineColorbox{blurcolor!60}{\textit{Hand pose estimation under motion blur}} (\cref{sec:method:hands-blur}): 
we score the blur per hand crop and correct the hand pose of blurred frames from the sharper frames around them.
Since a handshape is often held across a movement~\cite{Liddellmovementhold,Sandler1989}, a blurred frame's finger rotations are pulled toward those of its sharper neighbors.
\end{sloppypar}

\subsection{Initial Estimation and Occlusion Scoring}
\label{sec:method:init}

\noindent\textbf{Per-part estimators.}\quad
The initial estimates come from frozen off-the-shelf estimators, each built for one part of the body.
{From the entire video, a monocular human mesh estimator gives the body pose, the global orientation and the camera pose of each frame; as it processes the whole video, it is temporally stable but not always aligned with the signer in the image.}
A per-frame hand regressor gives, for each detected hand, the finger articulation and the wrist orientation. Finally,
{a whole-body 2D keypoint detector gives the body and hand keypoints, used to refine the body (\cref{sec:method:joining}), to crop the hands (\cref{sec:method:hands-blur}) and assess hand--face occlusion.
We implement these estimators with GVHMR~\cite{shen2024gvhmr}, WiLoR~\cite{Potamias_2025_CVPR} and Sapiens2~\cite{khirodkar2026sapiens2}. Each module of our pipeline can be replaced by a stronger model.}

\noindent\textbf{Body and hand fit.}\quad
{We register the hands to the body,} expressing the wrist orientation relative to the forearm, and obtain an initial
SMPL-X sequence with a neutral face.
Projected with the estimated camera, this sequence tells where the hands are with respect to the face in every frame.

\noindent\textbf{Occlusion score.}\quad
We measure the reliability of the face by how much the hands hide the lips and the eyes, which carry mouthings and eye
movements~\cite{boyesbraem2001hands,pfau2010nonmanuals}.
The score $c_t^r\in[0,1]$, $r\in\{\texttt{lips},\texttt{eyes}\}$, is the fraction of the image area of region $r$ on
the fitted face covered by the hands:
\begin{equation}
c_t^{r} = \frac{|H_t \cap R_t^{r}|}{|R_t^{r}|},
\label{eq:coverage}
\end{equation}
where $R_t^r$ is the convex hull of the projected vertices of region $r$, and $H_t$ the union of the convex hulls of
the projected vertices of the hands.

\subsection{Facial Motion under Hand–Face Occlusions}
\label{sec:method:face-occlusion}

\noindent\textbf{Initial facial features.}\quad
On every frame, a face landmark detector localizes the face, and we crop it around the detected landmarks.
Each crop is processed by a frozen frame-based face regressor, made of an expression encoder and a linear head that decodes FLAME~\cite{flame2017} expression, jaw and eyelid parameters. The encoder $\mathcal{E}$ gives features $\mathbf{f}_t\in\mathbb{R}^{d}$.
We implement the landmark detector with MediaPipe~\cite{Lugaresi2019MediaPipeAF} with FaceLandmarker~\citep{kartynnik2019real} and the regressor with TEASER~\cite{liu2025teaser}.
Seeing one frame at a time, the regressor has no evidence of the mouthing when a hand covers the mouth, and its output becomes unstable near the occlusion boundaries (\suppmat ~\ref{sec:supp_face}).
We therefore refine its features with a temporal model that reads a window of frames and knows which of them are occluded, before decoding them.

\noindent\textbf{Temporal face refinement.}\quad
Let $\mathcal{W}$ be a window of $W$ consecutive frames.
The temporal face residual model $h_\phi$, a small bidirectional Transformer encoder with parameters $\phi$, reads the features and occlusion scores $\mathbf{c}_t=(c_t^{\texttt{lips}},c_t^{\texttt{eyes}})$ (\cref{eq:coverage}) of all frames in the window and predicts a residual for each of them, \textit{i.e.}, $\boldsymbol{\delta}_t = h_\phi\big(([\mathbf{f}_t;\mathbf{c}_t])_{t\in\mathcal{W}}\big)$, where $[\cdot\,;\cdot]$ denotes concatenation.
A learned gate then scales the residual according to the reliability of the frame, as determined by the occlusion score:
\begin{equation}
    \hat{\mathbf{f}}_t = \mathbf{f}_t + \mathbf{g}_t \odot \boldsymbol{\delta}_t,
    \qquad
    \mathbf{g}_t = \sigma\big(g_\psi([\mathbf{f}_t;\boldsymbol{\delta}_t;\mathbf{c}_t])\big),
    \label{eq:face-gate}
\end{equation}
where $\sigma$ is the sigmoid, $\odot$ the element-wise product and $g_\psi$ a small MLP module.
Because the gate sees the occlusion scores, it can leave visible frames close to the initial estimate and correct occluded ones.
At inference, we process overlapping windows with a stride of $S$ frames and average their predictions with weights that favor the central frames.
The frozen head $\mathcal{D}$ finally decodes the refined features into the facial parameters, $\theta^f_t$. %

\noindent\textbf{Synthetic hand--face occlusions.}\quad
{Since the face behind a hand is never observed, we create training pairs synthetically: we occlude frames where the face is fully visible and train the refiner to recover the features of the original crop, $\mathbf{f}_t$, used as pseudo-label. We leverage training data from signing clips, partitioning their frames into clean and occluded sets, $\mathcal{O}$ and $\tilde{\mathcal{O}}$, respectively, based on the occlusion score defined in \cref{sec:method:init}.
To reproduce realistic hand appearance and motion, we construct two banks from signing clips. The \emph{hand bank} $\mathcal{H}=\{(P_i, M_i, q_i)\}_{i=1}^{N}$ contains sharp, fully visible hands, each represented by its RGB appearance $P_i$ and mask $M_i$. The \emph{occlusion episode bank} $\mathcal{T}=\{\bm{\xi}_j\}_{j=1}^{J}$ contains real hand--face interactions, \ie, the face-relative transformations $\bm{\xi}_j$ describing position, orientation, scale, and occlusion coverage in the episode. During training, we augment each clean window with probability $0.5$ by sampling an occlusion episode $\bm{\xi}\sim \mathcal{T}$ and a same-side hand from $(P, M, q) \in \mathcal{H}$ with a similar pose. We replay the episode by warping the hand appearance and mask according to $\bm{\xi}_{j}$: %
\begin{equation}
(\tilde P_t,\tilde M_t)
= \mathcal{W}_{\bm{\xi}_{j}}(P,M),
\end{equation}
where $\mathcal{W}_{\bm{\xi}_{j}}$ denotes the spatial warping induced by the transformation $\bm{\xi}$.}
The synthetic frame is obtained as: %
\begin{equation}
\tilde I_t = (1-\tilde M_t)\odot I_t
+ \tilde M_t\odot\tilde P_t,
\end{equation}
where $\tilde P_t$ and $\tilde M_t$ denote the hand appearance and mask warped according to the replayed transformations. Compositing is performed on the full frame, before face detection and cropping, so that synthetic hands affect the input as real occlusions would.

{Training combines signing frames, partitioned into $\mathcal{O}$ and $\tilde{\mathcal{O}}$, with synthetically occluded ones $\mathcal{S}$}. We collect hands and occlusion episodes from 100, 100, and 87 training clips of \phoenixc, \cslc, and How2Sign~\cite{duarte2021how2sign}. Implementation details in \suppmat ~\ref{sec:supp_face}.

\noindent\textbf{Training objective.}\quad
To weight the face regions separately, we compare refined features $\hat{\mathbf{f}}_t$ and pseudo-labels: both are mapped
into FLAME meshes $M(\hat{\mathbf{f}}_t)$ with neutral identity and head pose. {We train the temporal face residual $h_\phi$ and $g_\psi$ using an L1 distance on three regions:}
\begin{equation}
    \mathcal{L}_t = \sum_{r\in\{\texttt{lips},\texttt{eyes},\texttt{rest}\}} \lambda_r\, w_t^r\,
    \big\| M_r(\hat{\mathbf{f}}_t) - M_r(\mathbf{f}_t) \big\|_1,
    \label{eq:face-loss}
\end{equation}
where $M_r$ returns the vertices of region $r$ (\texttt{rest}: remaining face vertices, with occlusion set to the maximum of lips and eyes), $\lambda_r$ denotes the associated weights and $w_t^r$ accounts for the
reliability of the pseudo-label: $w_t^r=1-c_t^r$ decreases with the real occlusion and is zero above a threshold
$\tau_{\mathrm{occ}}$.
A penalty on acceleration of predicted vertices $M(\hat{\mathbf{f}}_t)$ discourages jitter {over all frames:}
\begin{equation}
    \mathcal{L}_{\mathrm{accel}} = \mathbb{E}_t\,\big\| M(\hat{\mathbf{f}}_{t+1}) - 2M(\hat{\mathbf{f}}_{t}) + M(\hat{\mathbf{f}}_{t-1}) \big\|_2.
\end{equation}
{The final training loss averages $\mathcal{L}_t$ separately over the set $\mathcal{S}$ of synthetically occluded frames and
over the others $\tilde{\mathcal{O}} \cup \mathcal{O}$}, and adds the acceleration penalty:
\begin{equation}
\mathcal{L}_{\mathrm{face}} = \frac{1}{|\mathcal{S}|}\sum_{t\in\mathcal{S}}\mathcal{L}_t + \frac{1}{|\tilde{\mathcal{O}} \cup \mathcal{O}|}\sum_{t\in\tilde{\mathcal{O}} \cup \mathcal{O}}\mathcal{L}_t + \mathcal{L}_{\mathrm{accel}}.
    \label{eq:face-objective}
\end{equation}
During training, the features of 15\% of the frames, chosen at random, are replaced by a learned mask token, so that
the refiner also learns to infer a frame from its neighbors alone.

\subsection{Fusion into SMPL-X}
\label{sec:method:joining}
We integrate the reconstructed body and hands (\cref{sec:method:init}) and refined face (\cref{sec:method:face-occlusion}) into a unified SMPL-X motion sequence. Since the initial body estimates may favor temporal stability over image alignment, we refine body pose and shape against 2D keypoints of the shoulders, elbows, wrists, hips, and neck.
Following~\citep{SMPL-X:2019}, we optimize the shared body shape $\beta$ and per-frame body pose corrections $\Delta\theta^{b}_{t}$ by minimizing:
\begin{equation}
\mathcal{L}_{\mathrm{body}} =
\mathcal{L}_{\mathrm{2D}}
+ \lambda_{\mathrm{prior}}\mathcal{L}_{\mathrm{prior}}
+ \lambda_{\mathrm{depth}}\mathcal{L}_{\mathrm{depth}}
+ \lambda_{\beta}\|\beta\|_2^2 ,
\label{eq:body-objective}
\end{equation}
where $\mathcal{L}_{\mathrm{2D}}$ aligns projected SMPL-X joints with 2D keypoints, $\mathcal{L}_{\mathrm{prior}}$ penalizes deviations from the initial body pose, and $\mathcal{L}_{\mathrm{depth}}$ preserves depth along the line of sight. The shape regularizer constrains body proportions.
Finally, temporal smoothing reduces frame-wise jitter. The output is a temporally coherent SMPL-X sequence combining the refined body pose and shape with the existing hand estimates and refined facial motion (settings in \suppmat ~\ref{sec:supp_fusion}).

\subsection{Hand Pose under Motion Blur}
\label{sec:method:hands-blur}
Phonological models describe signing as a sequence of movements and holds~\cite{Liddellmovementhold}, with the
handshape often unchanged across a movement~\cite{Sandler1989}.
Blur arises when the hands move fast, so the handshape of a blurred frame is often visible in the sharper frames
around it.
The handshape may also change during a movement, so we transfer it from sharper neighbors only when their finger
configurations agree.
{Specifically, we crop each hand around its 2D keypoints and assess its reliability based on motion blur.} 

\noindent\textbf{Blur score.}\quad
{We adopt the re-blur metric of~\citep{creteroffet}, which measures the loss of local contrast after additional blurring: sharp hand crops exhibit larger losses than blurred ones.
The resulting score $b_t\in[0,1]$ is low for sharp crops and grows with motion blur.}

\noindent\textbf{Handshape consistency.}\quad
{Building on the blur score, we first identify sharper neighboring frames as reliable anchors, then compare their hand configurations to distinguish stable handshapes from genuine articulatory transitions.}
Let $\mathbf{q}^j_t$ be the rotation of hand joint $j$ at frame $t$, as a unit quaternion.
Within a temporal window of radius $W_a$ centered at $t$, the sharper frames are candidate anchors,
$\mathcal{A}_t=\left\{s:\,0<|s-t|\leq W_a,\;b_s<b_t\right\}$; {and denote by $t^-$ and $t^+$ the sharpest anchors preceding and following $t$, respectively, which we use to assess handshape consistency across the target frame.}
To this end, we split the hand into six joint groups $\mathcal{G}_g$, one per finger (three joints) and one for the wrist, {and measure the change in each group configuration between anchors $t^-$ and $t^+$}:
\begin{equation}
    \begin{aligned}
        \gamma_t^g &= \exp\!\Big(-\big(\phi_t^g/\tau_g\big)^2\Big), \\
        \phi_t^g &= \frac{1}{|\mathcal{G}_g|}\sum_{j\in\mathcal{G}_g} \angle\big(\mathbf{q}^j_{t^-},\mathbf{q}^j_{t^+}\big),
    \end{aligned}
    \label{eq:hand-consistency}
\end{equation}
where $\angle(\mathbf{q},\mathbf{q}')=2\arccos|\langle\mathbf{q},\mathbf{q}'\rangle|$ is the geodesic angle between two
rotations and $\tau_g$ a tolerance.
The score $\gamma_t^g$ is close to $1$ in a handshape hold and close to $0$ otherwise; it is $0$ if $t$ has no
anchor within $W_a$ frames on one side.
Per-group scores let a held finger be corrected while another changes, {accounting for sub-hand transitions.}

\noindent\textbf{Handshape transfer.}\quad
{We refine blurred hand poses by transferring information from reliable sharper neighboring frames, while preserving genuine handshape transitions.}
For each joint $j$, we construct a pseudo-label $\bar{\mathbf{q}}^j_t$ averaging the anchor rotations $\mathbf{q}^j_s$,
$s\in\mathcal{A}_t$, {weighted by their temporal proximity to $t$ and their sharpness:
\begin{equation}
K_{ts} \propto
\underbrace{\exp\left(-|t-s|\right)}_{\text{temporal proximity}}
\underbrace{\exp\left(-b_s\right)}_{\text{anchor sharpness}},
\end{equation}
thus reducing the influence of temporally distant and more blurred anchors.}
The refined rotation of joint $j\in\mathcal{G}_g$ is
\begin{equation}
    \begin{aligned}
        \hat{\mathbf{q}}^j_t &= \max\big(1-\omega_t^g,\,a_{\min}\big)\,\mathbf{q}^j_t + \omega_t^g\,\bar{\mathbf{q}}^j_t, \\
        \omega_t^g &= \sigma\big((b_t-b_0)/\rho\big)\,\gamma_t^g,
    \end{aligned}
    \label{eq:hand-blend}
\end{equation}
normalized to unit norm, where $b_0$ is a blur threshold, $\rho$ a softness and $a_{\min}$ the minimum share of the
initial estimate.
The weight $\omega_t^g$ is large only when frame $t$ is blurred and the handshape is held (\cref{eq:hand-consistency}).
It plays the role of the facial temporal gate:
sharp frames and transitions stay close to the initial estimate, while blurred frames within a hold keep the
handshape that their sharp neighbors show. {The refined rotations give hand pose parameters $\theta^{lh}_t$ and $\theta^{rh}_t$.}
Implementation details are provided in \suppmat ~\ref{sec:supp_hand}.

%% file: sec/4_experiments.tex
\input{tables/pose-reconstruction-signify_v2}
\section{Experiments}
\label{sec:experiments}

We first evaluate 3D motion reconstruction quality, focusing on the hands under motion blur and the face under hand--face occlusion (\cref{sec:exp:reconstruction}). We then assess the impact of the reconstructed motion on downstream sign language recognition and translation (\cref{sec:exp:understanding}).

\subsection{Experimental Setup}

\noindent\textbf{Datasets.}\quad
{We evaluate \ourmethod on four datasets. For downstream recognition and translation, we use \phoenixc, comprising about 8{,}000 German Sign Language (DGS) videos of weather forecasts, and \cslc, comprising about 20{,}000 Chinese Sign Language (CSL) videos of everyday communication. Both datasets feature low recording quality and frequent motion blur from fast hand movements.
For 3D reconstruction evaluation, we use two additional datasets. \sgnfyc contains 57 isolated DGS signs with ground-truth SMPL-X meshes obtained from 4D body scans. \trivisc captures continuous Vietnamese signing from three synchronized views ($-45^\circ$, $0^\circ$, $+45^\circ$). Multi-view estimates serve as ground truth to evaluate frontal-view reconstruction under hand--face occlusion.}

\noindent\textbf{Metrics and downstream models.}\quad
Reconstruction accuracy is measured using translation-aligned vertex-to-vertex error (TR-V2V) and Procrustes-aligned mean per-vertex error (PA-MPVE), which additionally removes global rotation and scale in each frame.
For the lips, we report the mean-subtracted lip vertex error
(LVE-ms), derived from the lip vertex error~\cite{richard2021meshtalk}.
Evaluation protocols and downstream pose preprocessing are detailed
in \suppmat ~\ref{sec:supp_protocols}. Temporal jitter around occlusions is analyzed in \suppmat ~\ref{sec:supp_recon}.
To assess downstream performance, we follow the \unisign~\cite{li2025uni} protocol, and adapt models \mskac, \cosignc , \unisignc and
\cvsltc to have 3D poses as input.
All four perform continuous sign language recognition (SLR), measured by the word error rate (WER); all but \cosign
also perform sign language translation (SLT), measured by BLEU-1, BLEU-4, ROUGE and WER.

\noindent\textbf{Baselines.}\quad
For reconstruction, we run the public methods \osxc, \sgnfyc, PIXIE~\cite{PIXIE:2021}, \smplestxc,
FrankMocap~\cite{rong2021frankmocap}, PEAR~\cite{wu2026pear}, PyMAF-X~\cite{pymafx2023} and
DexAvatar~\cite{Kundu_2026_WACV}.
Since the SOKE pipeline~\cite{zuo2025signs} is closed-source and its SGNify annotations are unavailable, we use our re-implementation, \sokestar.
For downstream evaluation, we compare against the generic estimators \smplestx and \osx, alongside the poses released by \soke.
The sign-language-specific optimizers SGNify and DexAvatar are too computationally expensive to scale to the full training corpora, with estimated 55K and 23K GPU-h, respectively (detailed cost estimates in \suppmat~\ref{sec:supp_runtime}).

\subsection{3D Motion Reconstruction}
\label{sec:exp:reconstruction}
\noindent\textbf{Body and hands.}\quad
We evaluate reconstruction accuracy on SGNify, using ground-truth 3D meshes. \ourmethod achieves the lowest TR-V2V for the body and both hands (\cref{tab:pose-reconstruction}), despite using no linguistic priors. It outperforms the second-best method, \smplestx, on the body (34.7 \vs 39.2), with a substantial improvement over SGNify (90.2). It also improves over \sokestar and DexAvatar on both hands (14.3 \vs 15.8 and 16.8 on the right hand). For PA-MPVE, \ourmethod achieves the best body and right-hand results, while remaining competitive on the left hand (11.1 \vs 9.9 for DexAvatar). Consistent gains are observed on the right dominant hand (\textit{Avg.} +9.5\% TR-V2V, +5.4\% PA-MPVE).

\input{tables/lip_occlusion} %
\begin{figure}[t!]
    \centering
    \begin{subfigure}{0.49\linewidth}
        \centering
        {\scriptsize
        \makebox[\linewidth]{%
            \makebox[0.25\linewidth][c]{\hspace{15pt}\textbf{Input frame}}%
            \makebox[0.25\linewidth][c]{\hspace{16pt}\textbf{Input crop}}%
            \makebox[0.25\linewidth][c]{\hspace{11pt}\textbf{\sokec}}%
            \makebox[0.25\linewidth][c]{\hspace{2pt}\textbf{\ourmethod}}%
        }}
        \vspace{-5pt}

        \includegraphics[width=\linewidth]{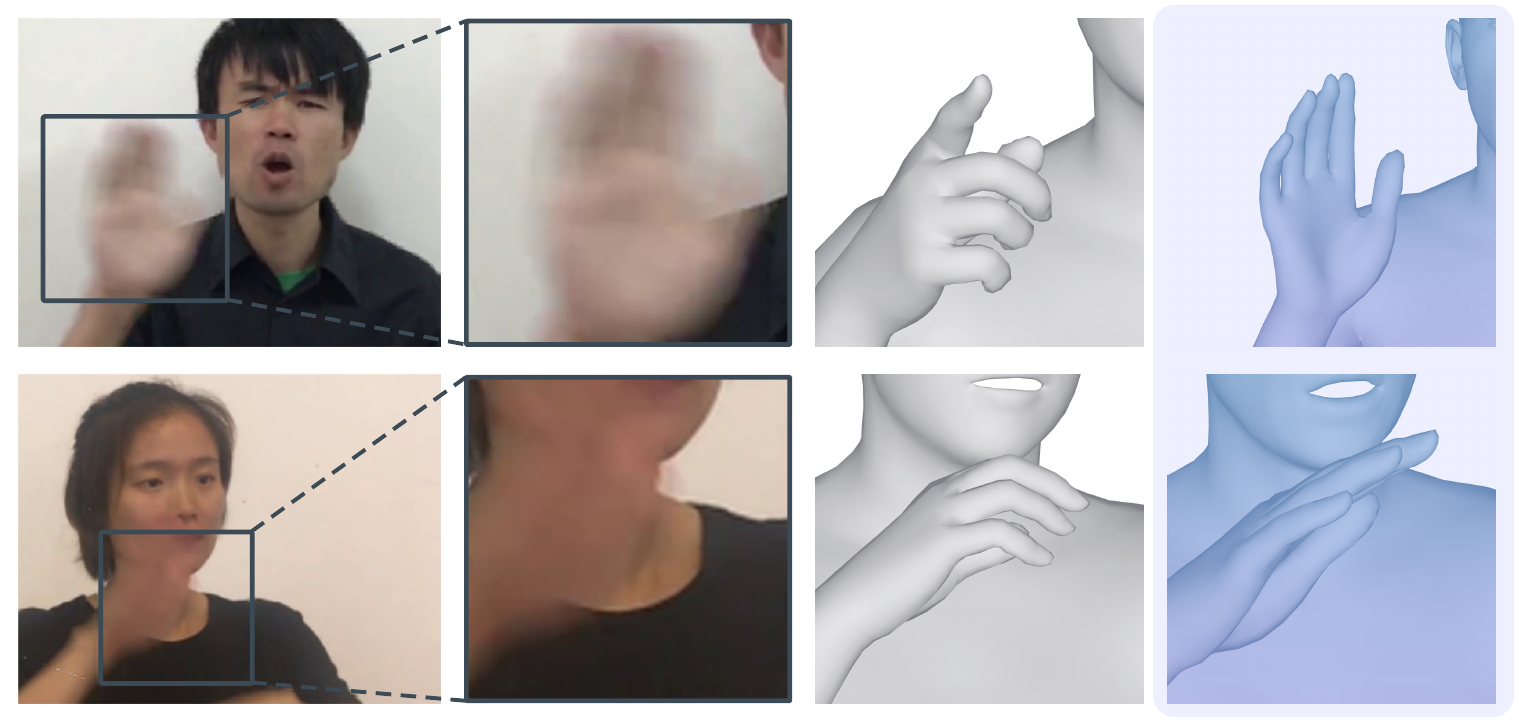}
        \caption{Hands under motion blur.}
        \label{fig:qualitatives-hands}
    \end{subfigure}
    \hfill
    \begin{subfigure}{0.49\linewidth}
        \centering
        {\scriptsize
        \makebox[\linewidth]{%
            \makebox[0.20\linewidth][c]{\hspace{13pt}\textbf{Input frame}}%
            \makebox[0.20\linewidth][c]{\hspace{16pt}\textbf{Visible}}%
            \makebox[0.20\linewidth][c]{\hspace{7pt}\textbf{Occluded}}%
            \makebox[0.20\linewidth][c]{\hspace{4pt}\textbf{\sokec}}%
            \makebox[0.20\linewidth][c]{\hspace{2pt}\textbf{\ourmethod}}%
        }}
        \vspace{-5pt}

        \includegraphics[width=\linewidth]{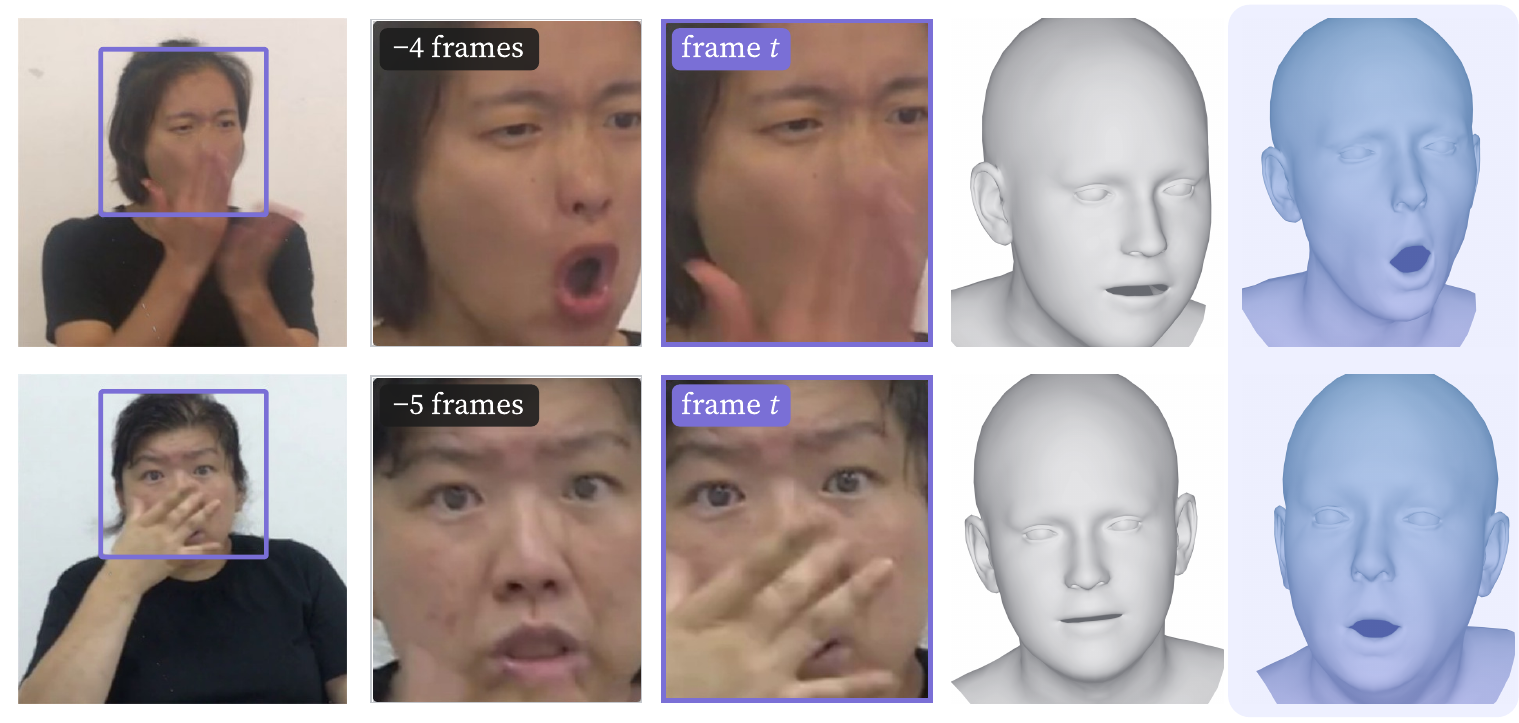}
        \caption{Face under hand--face occlusion.}
        \label{fig:qualitatives-face}
    \end{subfigure}

    \caption{Qualitative comparison between the released \soke poses~\citep{zuo2025signs} and \ourmethod on \csl.
        (a)~Input frame and blurred crop.
        (b)~Input frame, a visible frame shortly before (offset in the label) and the occluded frame $t$, at which the
        meshes are shown.}
    \label{fig:qualitatives}
\end{figure}
\noindent\textbf{Hands under motion blur.}\quad
Motion blur is common in signing videos, but large-scale signing datasets lack 3D ground truth. To evaluate its impact, we synthetically blur the studio-recorded \sgnfy videos and measure the increase in hand reconstruction error.
We simulate a 1/25\,s exposure by temporally interpolating frames with RIFE~\cite{huang2022eccv-realtime} and averaging them over the exposure window~\cite{Nah_2017_CVPR}.
The resulting blur matches that of large-scale signing videos, with a median Crété-Roffet score~\cite{creteroffet} of 0.47, compared with 0.41 on \csl and 0.54 on \phoenix. Further details are provided in \suppmat ~\ref{sec:supp_protocols}.
Under motion blur, \ourmethod achieves the lowest TR-V2V and PA-MPVE on both hands (\cref{tab:pose-reconstruction}, right).
Its TR-V2V is 15.9/16.9 for the left/right hand, compared with 20.6/21.3 for \sokestar. When compared to the original signing clips, on the dominant right hand, blur increases the motion reconstruction error by only 2.6 TR-V2V, versus 5.5 for \sokestar and 4.6 for DexAvatar.
\input{tables/recognition_v2}
\input{tables/translation_v2}

\noindent\textbf{Lips under hand--face occlusion.}\quad
\ourmethod has the lowest lip error in 8 of the 10 columns of \cref{tab:lip-reconstruction}, which groups the \trivis
frames by occlusion (low or severe) and by lip deformation, \ie, how far lips move from their
average pose in the clip.
For most methods, the error grows with occlusion and with deformation, consistent with
predicting an average mouth rather than the pronounced articulations.
The gain is largest in case of severe occlusion and most deformed lips: 9.6\,mm for \ourmethod, against
11.0\,mm for the best baseline (PIXIE) and 13.1\,mm for \sokestar.
\ourmethod remains competitive with respect to PIXIE on strongly deformed lips under low occlusion (7.0 \vs 6.7\,mm) while it slightly trails  SMPLest-X on nearly
static lips under severe occlusion (4.0 \vs 3.5\,mm).

\noindent\textbf{Qualitative results.}\quad
\cref{fig:qualitatives} compares \ourmethod with the released \soke poses on \csl.
Under motion blur (\cref{fig:qualitatives-hands}), \soke incorrectly bends extended fingers or predicts a pointing gesture instead of an open palm, whereas \ourmethod preserves the intended handshape.
Under hand--face occlusion (\cref{fig:qualitatives-face}), \soke produces nearly static lips and loses facial expressions, while \ourmethod preserves both, even when the mouth is fully occluded. Additional qualitative results, synthetic corruption examples,
and failure cases are provided in \suppmat ~\ref{sec:supp_qualitative}.

\subsection{Sign Language Understanding}
\label{sec:exp:understanding}
We assess whether improvements in 3D motion reconstruction translate into better sign language recognition and translation.
To this end, we train each downstream model on poses extracted by different reconstruction methods, keeping all other settings fixed.

\noindent\textbf{Continuous recognition.}\quad
\ourmethod gives the lowest WER with all four models, on both datasets and both splits (\cref{tab:recognition}).
Compared with the released \soke poses, it reduces the test WER by up to 3.89 points on \phoenix (\cvslt) and
6.0 points on \csl (\unisign).
The generic estimators \smplestx and \osx consistently yield higher errors.

\noindent\textbf{Continuous translation.}\quad
A similar trend emerges for translation (\cref{tab:translation}).
\ourmethod outperforms \smplestx and \osx across all metrics and models, and consistently improves over \soke with \unisign and \cvslt.
The largest BLEU-4 gain is achieved with \cvslt on \phoenix (+4.63), alongside a 4.37-point reduction in WER.
With \unisign, \ourmethod improves BLEU-4 over \soke by 0.48 on \phoenix and 1.02 on \csl.
Results with \mska are mixed: \soke achieves higher scores on some translation metrics, while \ourmethod reduces WER on \phoenix.
The largest translation gains occur on \phoenix, where motion blur is more pronounced.
\begin{figure}[!htb]
    \centering
    \includegraphics[width=0.68\linewidth]{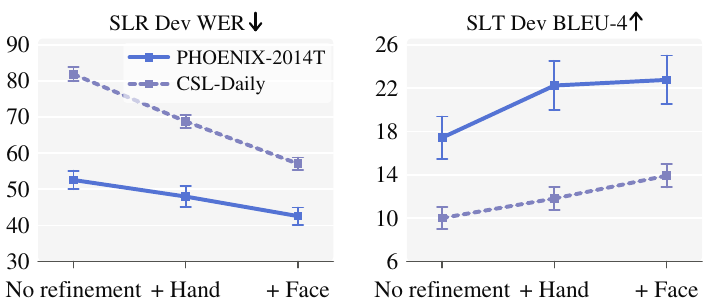}
    \caption{
        \textbf{Ablation of the motion refinements with \unisign on \phoenix and \csl Dev.}
        SLR WER ($\downarrow$, left) and SLT BLEU-4 ($\uparrow$, right) as the refinements are added. Test results are in the \suppmat ~\ref{sec:supp_downstream}.
    }
    \label{fig:motion-ablation-phoenix}
\end{figure}
\subsection{Ablation}
We assess the downstream impact of our refinements by training \unisignc on three SMPL-X motion variants (\cref{fig:motion-ablation-phoenix}): no refinement, hand refinement only, and both refinements.
Both modules contribute to downstream performance, with hand refinement providing the larger individual gains. Combining both refinements yields the best overall results, reducing SLR WER by 10.0 and 24.1 points and improving SLT BLEU-4 by 5.3 and 3.9 points on the \phoenix and \csl dev sets, respectively.

%% file: tables/pose-reconstruction-signify_v2.tex
\begin{table}[t]
    \centering

\caption{
\textbf{3D motion reconstruction on SGNify~\citep{forte2023reconstructing}.}
TR-V2V$\downarrow$ and PA-MPVE$\downarrow$ on original and synthetically blurred videos.
Results are mean $\pm$ bootstrap standard error.
Best in bold, second best underlined.
SOKE$^{*}$ is our re-implementation of the closed-source pipeline.
}

    \label{tab:pose-reconstruction}
    \setlength{\tabcolsep}{3pt}
    \footnotesize
    \resizebox{\linewidth}{!}{%
    \begin{tabular}{@{}l cccccc cccc@{}}
        \toprule
        & \multicolumn{6}{c}{Original} & \multicolumn{4}{c}{Motion blur} \\
        \cmidrule(lr){2-7} \cmidrule(l){8-11}
        & \multicolumn{2}{c}{Body} & \multicolumn{2}{c}{Left hand} & \multicolumn{2}{c}{Right hand}
        & \multicolumn{2}{c}{Left hand} & \multicolumn{2}{c}{Right hand} \\
        \cmidrule(lr){2-3} \cmidrule(lr){4-5} \cmidrule(lr){6-7} \cmidrule(lr){8-9} \cmidrule(l){10-11}
        Method & TR-V2V$\downarrow$ & PA-MPVE$\downarrow$ & TR-V2V$\downarrow$ & PA-MPVE$\downarrow$ & TR-V2V$\downarrow$ & PA-MPVE$\downarrow$ & TR-V2V$\downarrow$ & PA-MPVE$\downarrow$ & TR-V2V$\downarrow$ & PA-MPVE$\downarrow$ \\
        \midrule
        OSX~\citep{lin2023one} & 57.6\tsd{3.0} & 44.7\tsd{2.1} & 35.8\tsd{1.6} & 19.7\tsd{0.7} & 33.6\tsd{1.5} & 19.9\tsd{0.7} & 39.3\tsd{1.7} & 21.7\tsd{0.9} & 36.0\tsd{1.8} & 22.2\tsd{1.0} \\
        SGNify~\citep{forte2023reconstructing} & 90.2\tsd{7.9} & 65.0\tsd{5.2} & 26.2\tsd{1.5} & 16.4\tsd{0.7} & 25.2\tsd{1.8} & 15.8\tsd{0.6} & 28.4\tsd{2.5} & 15.5\tsd{1.1} & 26.4\tsd{1.6} & 16.1\tsd{0.7} \\
        PIXIE~\citep{PIXIE:2021} & 60.8\tsd{2.3} & 48.4\tsd{2.0} & 32.3\tsd{1.9} & 13.6\tsd{0.6} & 28.9\tsd{1.8} & 15.5\tsd{0.7} & 36.5\tsd{2.4} & 15.5\tsd{1.1} & 35.2\tsd{1.6} & 17.8\tsd{1.0} \\
        SMPLest-X~\citep{yin2025smplest} & \tsecond{39.2}\tsd{1.7} & \tsecond{31.4}\tsd{1.3} & 30.2\tsd{1.7} & 17.2\tsd{0.8} & 31.7\tsd{1.8} & 19.0\tsd{0.7} & 34.4\tsd{2.5} & 17.6\tsd{1.1} & 34.2\tsd{1.6} & 19.7\tsd{1.0} \\
        FrankMocap~\citep{rong2021frankmocap} & 69.3\tsd{1.4} & 50.2\tsd{1.3} & 24.7\tsd{1.1} & 14.5\tsd{0.6} & 25.9\tsd{1.2} & 15.3\tsd{0.6} & 32.5\tsd{2.4} & 16.5\tsd{0.9} & 32.6\tsd{2.1} & 17.4\tsd{0.9} \\
        PEAR~\citep{wu2026pear} & 57.9\tsd{2.0} & 44.6\tsd{2.2} & 26.5\tsd{1.9} & 14.5\tsd{0.8} & 21.1\tsd{1.0} & 15.1\tsd{0.7} & 24.0\tsd{2.1} & 14.7\tsd{1.4} & 22.6\tsd{0.9} & 16.6\tsd{1.0} \\
        PyMAF-X~\citep{pymafx2023} & 66.7\tsd{1.6} & 47.1\tsd{1.6} & 27.1\tsd{1.6} & 13.8\tsd{0.6} & 24.9\tsd{1.1} & 15.3\tsd{0.6} & 34.6\tsd{2.5} & 16.6\tsd{0.8} & 32.8\tsd{1.6} & 18.6\tsd{0.9} \\
        \midrule
        SOKE$^{*}$~\citep{zuo2025signs} & 46.4\tsd{2.7} & 34.8\tsd{1.8} & \tsecond{21.2}\tsd{1.9} & 11.5\tsd{0.7} & \tsecond{15.8}\tsd{0.7} & \tsecond{11.2}\tsd{0.5} & \tsecond{20.6}\tsd{2.1} & \tsecond{12.0}\tsd{1.0} & \tsecond{21.3}\tsd{1.1} & \tsecond{14.4}\tsd{0.8} \\
        DexAvatar~\citep{Kundu_2026_WACV} & 47.9\tsd{3.1} & 35.4\tsd{2.3} & 22.4\tsd{2.0} & \tbest{9.9}\tsd{0.4} & 16.8\tsd{0.9} & 11.8\tsd{0.5} & 22.5\tsd{2.3} & 12.3\tsd{1.0} & 21.4\tsd{1.1} & 14.7\tsd{0.8} \\
        \oursrow \oursname & \tbest{34.7}\tsd{1.1} & \tbest{27.3}\tsd{0.8} & \tbest{15.7}\tsd{0.9} & \tsecond{11.1}\tsd{0.7} & \tbest{14.3}\tsd{0.5} & \tbest{10.6}\tsd{0.5} & \tbest{15.9}\tsd{1.3} & \tbest{10.3}\tsd{0.8} & \tbest{16.9}\tsd{0.9} & \tbest{12.4}\tsd{0.8} \\
        \bottomrule
    \end{tabular}%
    }
\end{table}

%% file: tables/lip_occlusion.tex
\begin{table}[t]
    \centering
    \caption{
  \textbf{Lip reconstruction under hand--face occlusion on TriViS~\citep{trivis}.}
  Lip vertex error (LVE-ms, mm)$\downarrow$.
  Columns bin frames by lip deformation,
  frames per bin in \textcolor{gray}{gray}.
  Low/severe occlusion: mouth occlusion score $\leq 0.3$ / $>0.3$ (share of frames in parentheses).
  Darker cells are lower error within each column; best in bold, second best underlined.}
    \label{tab:lip-reconstruction}
    \setlength{\tabcolsep}{3pt}
    \footnotesize
    \begin{tabular*}{\linewidth}{@{\extracolsep{\fill}}l ccccc ccccc@{}}
        \toprule
        & \multicolumn{5}{c}{Low occlusion (92.8\%)} & \multicolumn{5}{c}{Severe occlusion (7.2\%)} \\
        \cmidrule(lr){2-6} \cmidrule(l){7-11}
        Method & \scriptsize$<$4.1 & \scriptsize$<$6.9 & \scriptsize$<$9.7 & \scriptsize$<$12.6 & \scriptsize$\geq$12.6 & \scriptsize$<$4.1 & \scriptsize$<$6.9 & \scriptsize$<$9.7 & \scriptsize$<$12.6 & \scriptsize$\geq$12.6 \\
        & \tfr{26.2k} & \tfr{20.0k} & \tfr{6.7k} & \tfr{1.9k} & \tfr{1.4k} & \tfr{1.4k} & \tfr{1.8k} & \tfr{716} & \tfr{269} & \tfr{135} \\
        \midrule
        OSX & \cellcolor{lveheat!5}3.6 & \cellcolor{lveheat!15}4.7 & \cellcolor{lveheat!20}6.1 & \cellcolor{lveheat!24}7.5 & \cellcolor{lveheat!24}9.7 & \cellcolor{lveheat!10}4.9 & \cellcolor{lveheat!12}6.2 & \cellcolor{lveheat!9}7.9 & \cellcolor{lveheat!17}9.6 & \cellcolor{lveheat!17}12.7 \\
        PIXIE & \cellcolor{lveheat!9}3.5 & \cellcolor{lveheat!19}4.5 & \cellcolor{lveheat!28}\tsecond{5.4} & \cellcolor{lveheat!33}\tsecond{6.0} & \cellcolor{lveheat!35}\tbest{6.7} & \cellcolor{lveheat!10}5.0 & \cellcolor{lveheat!13}6.1 & \cellcolor{lveheat!13}\tsecond{7.6} & \cellcolor{lveheat!25}\tsecond{8.7} & \cellcolor{lveheat!27}\tsecond{11.0} \\
        SMPLest-X & \cellcolor{lveheat!18}3.3 & \cellcolor{lveheat!1}5.4 & \cellcolor{lveheat!0}8.2 & \cellcolor{lveheat!0}11.1 & \cellcolor{lveheat!1}15.7 & \cellcolor{lveheat!35}\tbest{3.5} & \cellcolor{lveheat!25}\tsecond{5.6} & \cellcolor{lveheat!0}8.4 & \cellcolor{lveheat!0}11.4 & \cellcolor{lveheat!0}15.7 \\
        FrankMocap & \cellcolor{lveheat!20}3.2 & \cellcolor{lveheat!0}5.5 & \cellcolor{lveheat!0}8.2 & \cellcolor{lveheat!0}11.1 & \cellcolor{lveheat!0}15.9 & \cellcolor{lveheat!33}\tsecond{3.6} & \cellcolor{lveheat!21}5.8 & \cellcolor{lveheat!1}8.4 & \cellcolor{lveheat!4}11.0 & \cellcolor{lveheat!5}14.9 \\
        PEAR & \cellcolor{lveheat!0}3.7 & \cellcolor{lveheat!14}4.7 & \cellcolor{lveheat!23}5.8 & \cellcolor{lveheat!26}7.1 & \cellcolor{lveheat!26}9.2 & \cellcolor{lveheat!0}5.5 & \cellcolor{lveheat!0}6.7 & \cellcolor{lveheat!2}8.3 & \cellcolor{lveheat!8}10.6 & \cellcolor{lveheat!11}13.8 \\
        PyMAF-X & \cellcolor{lveheat!33}\tsecond{2.9} & \cellcolor{lveheat!20}\tsecond{4.4} & \cellcolor{lveheat!24}5.7 & \cellcolor{lveheat!31}6.4 & \cellcolor{lveheat!32}7.6 & \cellcolor{lveheat!25}4.1 & \cellcolor{lveheat!22}5.7 & \cellcolor{lveheat!14}\tsecond{7.6} & \cellcolor{lveheat!25}\tsecond{8.7} & \cellcolor{lveheat!24}11.5 \\
        \midrule
        SOKE$^{*}$ & \cellcolor{lveheat!4}3.6 & \cellcolor{lveheat!14}4.7 & \cellcolor{lveheat!19}6.2 & \cellcolor{lveheat!21}7.8 & \cellcolor{lveheat!22}10.0 & \cellcolor{lveheat!9}5.0 & \cellcolor{lveheat!11}6.2 & \cellcolor{lveheat!9}7.9 & \cellcolor{lveheat!16}9.7 & \cellcolor{lveheat!15}13.1 \\
        \midrule
        \cellcolor{oursbg}\oursname & \cellcolor{lveheat!35}\tbest{2.8} & \cellcolor{lveheat!35}\tbest{3.5} & \cellcolor{lveheat!35}\tbest{4.6} & \cellcolor{lveheat!35}\tbest{5.7} & \cellcolor{lveheat!34}\tsecond{7.0} & \cellcolor{lveheat!27}4.0 & \cellcolor{lveheat!35}\tbest{5.2} & \cellcolor{lveheat!35}\tbest{6.4} & \cellcolor{lveheat!35}\tbest{7.7} & \cellcolor{lveheat!35}\tbest{9.6} \\
        \bottomrule
    \end{tabular*}
\end{table}

%% file: tables/recognition_v2.tex
\begin{table}[t]
    \centering
\caption{
    \textbf{Continuous sign language recognition (SLR).}
WER$\downarrow$ on dev and test splits for four recognition models trained on reconstructed motion from each pose baseline.
Results are mean $\pm$ bootstrap standard error.
Within each model, best in bold, second best underlined.
}

    \label{tab:recognition}
    \setlength{\tabcolsep}{6pt}
    \footnotesize
    \begin{tabular}{@{}l cc cc@{}}
        \toprule
        & \multicolumn{2}{c}{\phoenixc} & \multicolumn{2}{c}{\cslc} \\
        \cmidrule(lr){2-3} \cmidrule(l){4-5}
        Pose source & Dev & Test & Dev & Test \\
        \midrule
        \tabgroup{5}{\mskac} \\
        \hspace{0.6em}\smplestxc & 37.66\tsd{0.95} & 37.47\tsd{0.88} & 39.12\tsd{0.68} & 38.37\tsd{0.64} \\
        \hspace{0.6em}\osxc & 28.08\tsd{0.83} & 28.50\tsd{0.85} & 37.28\tsd{0.68} & 36.80\tsd{0.64} \\
        \hspace{0.6em}\sokec & \tsecond{23.83}\tsd{0.82} & \tsecond{24.21}\tsd{0.76} & \tsecond{28.28}\tsd{0.63} & \tsecond{28.15}\tsd{0.63} \\
        \oursrow \hspace{0.6em}\oursname & \tbest{21.67}\tsd{0.78} & \tbest{23.27}\tsd{0.77} & \tbest{27.80}\tsd{0.62} & \tbest{27.56}\tsd{0.63} \\
        \addlinespace[3pt]
        \tabgroup{5}{\cosignc} \\
        \hspace{0.6em}\smplestxc & 43.25\tsd{1.03} & 42.42\tsd{0.95} & 47.07\tsd{0.68} & 45.79\tsd{0.65} \\
        \hspace{0.6em}\osxc & 28.74\tsd{0.89} & 27.04\tsd{0.84} & 40.72\tsd{0.68} & 41.06\tsd{0.64} \\
        \hspace{0.6em}\sokec & \tsecond{22.87}\tsd{0.85} & \tsecond{23.55}\tsd{0.79} & \tsecond{28.61}\tsd{0.64} & \tsecond{28.98}\tsd{0.62} \\
        \oursrow \hspace{0.6em}\oursname & \tbest{21.61}\tsd{0.81} & \tbest{22.94}\tsd{0.78} & \tbest{27.62}\tsd{0.64} & \tbest{27.49}\tsd{0.62} \\
        \addlinespace[3pt]
        \tabgroup{5}{\unisignc} \\
        \hspace{0.6em}\smplestxc & 103.44\tsd{0.82} & 106.50\tsd{0.79} & 97.42\tsd{0.59} & 97.49\tsd{0.57} \\
        \hspace{0.6em}\osxc & 73.93\tsd{1.17} & 73.80\tsd{1.07} & 95.63\tsd{0.86} & 95.39\tsd{0.67} \\
        \hspace{0.6em}\sokec & \tsecond{42.96}\tsd{1.20} & \tsecond{43.15}\tsd{1.18} & \tsecond{62.49}\tsd{1.83} & \tsecond{62.29}\tsd{1.83} \\
        \oursrow \hspace{0.6em}\oursname & \tbest{42.56}\tsd{1.21} & \tbest{41.89}\tsd{1.17} & \tbest{57.05}\tsd{1.74} & \tbest{56.29}\tsd{1.57} \\
        \addlinespace[3pt]
        \tabgroup{5}{\cvsltc} \\
        \hspace{0.6em}\smplestxc & 47.31\tsd{0.92} & 47.93\tsd{0.97} & 48.93\tsd{0.69} & 48.21\tsd{0.68} \\
        \hspace{0.6em}\osxc & 36.11\tsd{0.91} & 36.83\tsd{0.96} & 45.42\tsd{0.69} & 45.66\tsd{0.67} \\
        \hspace{0.6em}\sokec & \tsecond{32.57}\tsd{0.84} & \tsecond{31.01}\tsd{0.89} & \tsecond{33.54}\tsd{0.65} & \tsecond{33.15}\tsd{0.63} \\
        \oursrow \hspace{0.6em}\oursname & \tbest{26.34}\tsd{0.80} & \tbest{27.12}\tsd{0.88} & \tbest{31.52}\tsd{0.67} & \tbest{31.80}\tsd{0.64} \\
        \bottomrule
    \end{tabular}
\end{table}

%% file: tables/translation_v2.tex
\begin{table}[t]
    \centering

\caption{
\textbf{Continuous sign language translation (SLT), test splits.}
Three translation models trained on motion from each pose baseline.
Results are mean $\pm$ bootstrap standard error.
Within each model, best in bold, second best underlined.
Dev results in \suppmat ~\ref{sec:supp_downstream}.
}

    \label{tab:translation}
    \setlength{\tabcolsep}{4pt}
    \footnotesize
    \begin{tabular}{@{}l cccc @{\hspace{12pt}} cccc@{}}
        \toprule
        & \multicolumn{4}{c}{\phoenixc, test} & \multicolumn{4}{c}{\cslc, test} \\
        \cmidrule(lr){2-5} \cmidrule(l){6-9}
        Pose source & BLEU-1$\uparrow$ & BLEU-4$\uparrow$ & ROUGE$\uparrow$ & WER$\downarrow$ & BLEU-1$\uparrow$ & BLEU-4$\uparrow$ & ROUGE$\uparrow$ & WER$\downarrow$ \\
        \midrule
        \tabgroup{9}{\mskac} \\
        \hspace{0.6em}\smplestxc & 41.66\tsd{0.93} & 17.12\tsd{0.89} & 42.04\tsd{0.97} & 79.98\tsd{2.76} & 27.29\tsd{0.55} & 8.16\tsd{0.40} & 27.61\tsd{0.56} & 94.68\tsd{1.76} \\
        \hspace{0.6em}\osxc & 45.86\tsd{1.00} & 20.96\tsd{1.03} & 45.81\tsd{1.01} & 74.77\tsd{2.87} & 30.78\tsd{0.59} & 10.41\tsd{0.46} & 30.95\tsd{0.61} & 89.39\tsd{1.77} \\
        \hspace{0.6em}\sokec & \tbest{49.04}\tsd{0.94} & \tsecond{22.87}\tsd{1.06} & \tsecond{47.07}\tsd{1.01} & \tsecond{71.75}\tsd{2.88} & \tbest{37.33}\tsd{0.65} & \tbest{13.90}\tsd{0.55} & \tbest{36.37}\tsd{0.65} & \tbest{82.40}\tsd{1.76} \\
        \oursrow \hspace{0.6em}\oursname & \tsecond{48.36}\tsd{1.00} & \tbest{23.17}\tsd{1.10} & \tbest{48.27}\tsd{1.02} & \tbest{69.84}\tsd{2.52} & \tsecond{35.98}\tsd{0.64} & \tsecond{12.96}\tsd{0.51} & \tsecond{35.44}\tsd{0.64} & \tsecond{84.18}\tsd{1.79} \\
        \addlinespace[3pt]
        \tabgroup{9}{\unisignc} \\
        \hspace{0.6em}\smplestxc & 33.83\tsd{1.64} & 12.17\tsd{1.52} & 27.99\tsd{1.96} & 81.64\tsd{1.98} & 14.01\tsd{0.24} & 0.64\tsd{0.11} & 14.29\tsd{0.24} & 110.02\tsd{0.74} \\
        \hspace{0.6em}\osxc & 21.43\tsd{1.26} & 5.63\tsd{1.11} & 13.80\tsd{1.45} & 92.09\tsd{1.57} & 14.81\tsd{0.26} & 1.14\tsd{0.13} & 15.76\tsd{0.27} & 115.01\tsd{1.02} \\
        \hspace{0.6em}\sokec & \tsecond{46.34}\tsd{1.85} & \tsecond{21.60}\tsd{2.06} & \tsecond{42.50}\tsd{2.16} & \tsecond{69.35}\tsd{2.32} & \tsecond{36.48}\tsd{1.21} & \tsecond{12.87}\tsd{1.01} & \tsecond{38.22}\tsd{1.22} & \tsecond{80.39}\tsd{1.34} \\
        \oursrow \hspace{0.6em}\oursname & \tbest{46.84}\tsd{1.85} & \tbest{22.08}\tsd{2.06} & \tbest{43.41}\tsd{2.17} & \tbest{67.81}\tsd{2.25} & \tbest{37.90}\tsd{1.16} & \tbest{13.89}\tsd{1.01} & \tbest{39.18}\tsd{1.20} & \tbest{79.27}\tsd{1.35} \\
        \addlinespace[3pt]
        \tabgroup{9}{\cvsltc} \\
        \hspace{0.6em}\smplestxc & 41.24\tsd{0.83} & 15.69\tsd{0.85} & 40.59\tsd{0.89} & 74.18\tsd{2.01} & 26.33\tsd{0.47} & 6.57\tsd{0.35} & 26.46\tsd{0.48} & 86.79\tsd{1.06} \\
\hspace{0.6em}\osxc & 41.38\tsd{0.82} & 16.42\tsd{0.84} & 42.21\tsd{0.87} & 70.19\tsd{1.87} & 27.79\tsd{0.50} & 7.50\tsd{0.39} & 27.95\tsd{0.52} & 85.45\tsd{1.13} \\

\hspace{0.6em}\sokec & \tsecond{42.06}\tsd{0.85} & \tsecond{17.05}\tsd{0.87} & \tsecond{43.34}\tsd{0.90} & \tsecond{69.22}\tsd{1.89} & \tsecond{48.11}\tsd{0.60} & \tsecond{20.89}\tsd{0.59} & \tsecond{48.03}\tsd{0.62} & \tsecond{66.85}\tsd{1.38} \\

\oursrow \hspace{0.6em}\oursname & \tbest{47.45}\tsd{0.87} & \tbest{21.68}\tsd{1.01} & \tbest{47.74}\tsd{0.93} & \tbest{64.85}\tsd{2.03} & \tbest{48.35}\tsd{0.60} & \tbest{21.01}\tsd{0.60} & \tbest{48.25}\tsd{0.62} & \tbest{66.28}\tsd{1.37} \\

        \bottomrule
    \end{tabular}
\end{table}

%% file: sec/5_conclusion.tex
\section{Conclusion}
\label{sec:conclusion}
We presented \ourmethod, an open pipeline that extracts SMPL-X motion from monocular signing videos and keeps the
manual and non-manual cues that generic estimators lose to hand motion blur and hand--face occlusion.
It scores how reliable the hands and the face are in each frame and recovers unreliable frames from reliable neighbors: held handshapes are derived from sharper frames, and hidden mouthings are inferred by a face refiner trained
on synthetic hand--face occlusions.
\ourmethod has the lowest hand error, also under blur, and gives the lowest recognition WER with four models on two
datasets.

\noindent\textbf{Limitations.}\quad
Recovery requires reliable neighboring frames, limiting performance under prolonged blur or occlusion. For continuous signing, 3D accuracy is assessed mainly through downstream tasks.

%% file: sec/6_llm.tex
\section*{LLM Usage Statement} %

Generative AI tools, including Anthropic Claude and OpenAI ChatGPT, were used to support various stages of this research.
Their use included critically assessing author-defined research concepts, drafting and refining manuscript text, reviewing the coverage and accuracy of related work, assisting with code implementation and experimental design, and suggesting preliminary figure concepts and layouts.
Google Deep Review and Anthropic Claude were also used to provide reviewer-style feedback on the manuscript.
AI-generated outputs were critically reviewed, refined, and validated by the authors, who retain full responsibility for the research methodology, experimental results, scientific claims, and final content of this work.

%% file: sec/ack.tex
\section*{Acknowledgement} %
We acknowledge ISCRA for awarding this project access to the LEONARDO supercomputer, owned by the EuroHPC Joint Undertaking, hosted by CINECA (Italy). 
GI acknowledges financial support from \href{https://www.veasyt.com/}{VEASYT}.
NB acknowledges the support of the EU Horizon Europe projects
ELIAS (No.~101120237) and ELLIOT (No.~101214398), and of the FIS project GUIDANCE (No.~FIS2023-03251). This work was carried out in the Vision and Learning joint laboratory of FBK and UniTN.

%% file: sec/supp/0_supp.tex
\beginappendix
\crefalias{section}{appendix}\crefalias{subsection}{subappendix}\crefalias{subsubsection}{subsubappendix}
\crefname{appendix}{\suppmat}{\suppmat}\Crefname{appendix}{\suppmat}{\suppmat}
\crefname{subappendix}{\suppmat}{\suppmat}\Crefname{subappendix}{\suppmat}{\suppmat}
\crefname{subsubappendix}{\suppmat}{\suppmat}\Crefname{subsubappendix}{\suppmat}{\suppmat}
\suppressfloats[t]

\noindent
This appendix provides implementation details (Sec.~\ref{sec:supp_method}), evaluation protocols and additional experiments (Sec.~\ref{sec:supp_experiments}), and qualitative results (Sec.~\ref{sec:supp_qualitative}).

The project page (\url{https://keepsign-3d.pages.dev}) provides videos comparing our reconstructions against baselines on continuous signing (\phoenixc, \cslc), illustrating hand-blur correction and reconstruction under hand--face occlusion.

\section{Method and Implementation Details}
\label{sec:supp_method}
This section provides the implementation details of the face refiner
(\cref{sec:supp_face}), the fusion into SMPL-X~\citep{SMPL-X:2019} (\cref{sec:supp_fusion}),
and the hand refinement under motion blur (\cref{sec:supp_hand}).

\subsection{Facial Motion under Hand–Face Occlusions}
\label{sec:supp_face}

\noindent\textbf{Instability near occlusion boundaries.}\quad
When a hand enters or leaves the face region, the frame-based regressor can react
to small changes in the visible facial evidence with abrupt variations in mouth
opening, lip configuration, or cheek deformation. These discontinuities are
particularly visible at the first and last occluded frames, even when the
underlying articulation evolves smoothly. The face refiner uses the
neighboring visible frames and the regional occlusion scores to reduce these
boundary artifacts without forcing a constant expression throughout the
occlusion. A quantitative analysis of this behavior is reported in
\cref{sec:supp_face_instability}.

\begin{figure}[tb]
    \centering

    \newsavebox{\occlbox}
    \sbox{\occlbox}{%
        \includegraphics[width=0.46\textwidth]{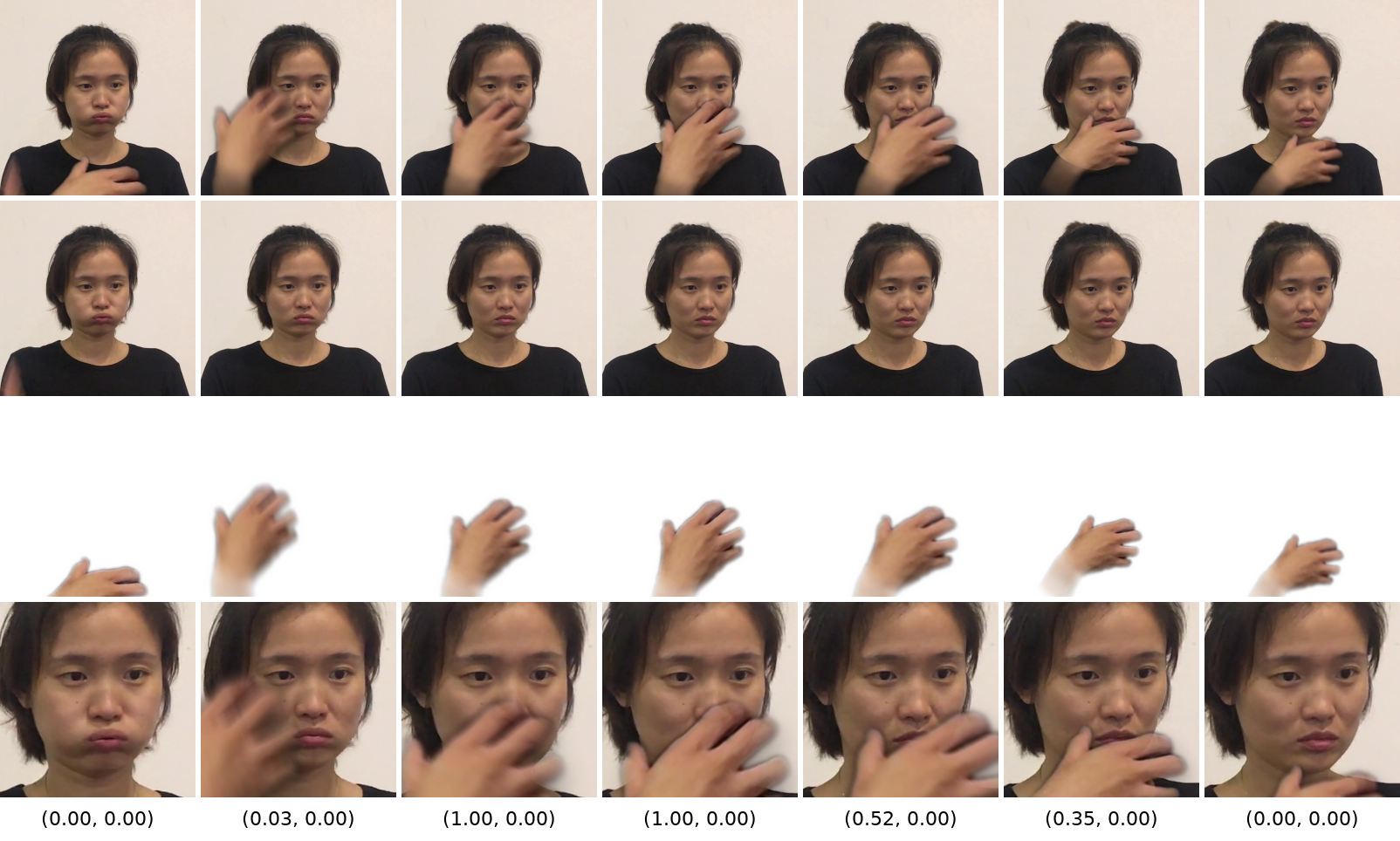}%
    }

    \raisebox{15pt}{%
    \begin{minipage}[c][\dimexpr\ht\occlbox+\dp\occlbox\relax][c]{0.035\textwidth}
        \centering
        \scriptsize\bfseries
        \vfill
        (a)\par
        \vfill
        (b)\par
        \vfill
        (c)\par
        \vfill
        (d)\par
        \vfill
    \end{minipage}%
    }%
    \hfill
    \begin{minipage}[c]{0.94\textwidth}
        \centering
        \includegraphics[width=0.49\linewidth]{figures/c2_occl_csl.png}
        \hfill
        \includegraphics[width=0.49\linewidth]{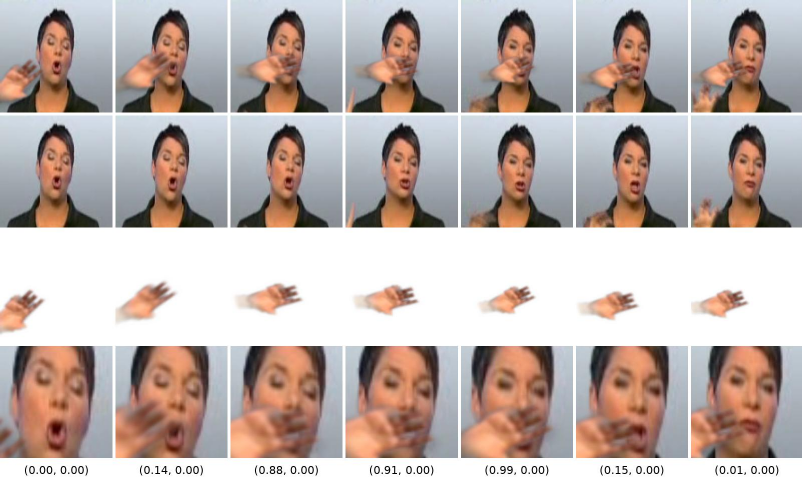}
    \end{minipage}

    \caption{\textbf{Synthetic hand--face occlusions used to train the face refiner.}
    One clip from \cslc (left) and one from \phoenixc (right); each column is a frame.
    (a)~Synthetically occluded frames, input to the refiner.
    (b)~Original frames with the face visible, whose facial features serve as pseudo-labels.
    (c)~Hand crops from the hand bank $\mathcal{H}$, composited onto (b) along the face-relative trajectory of a
    real occlusion episode.
    (d)~Close-ups of the composites with their occlusion score
    $\mathbf{c}_t=(c_t^{\texttt{lips}},c_t^{\texttt{eyes}})\in[0,1]^2$, the fractions of the lips and of the eyes
    covered by the hand.}
    \label{fig:supp_occlusion_examples}
\end{figure}

\begin{figure}[tb]
    \centering
    \setlength{\tabcolsep}{4pt}
    \renewcommand{\arraystretch}{1.1}
    \begin{tabular}{@{}rc@{}}
        \textbf{\scriptsize \cslc} &
        \raisebox{-0.5\height}{%
            \includegraphics[width=0.5\linewidth]{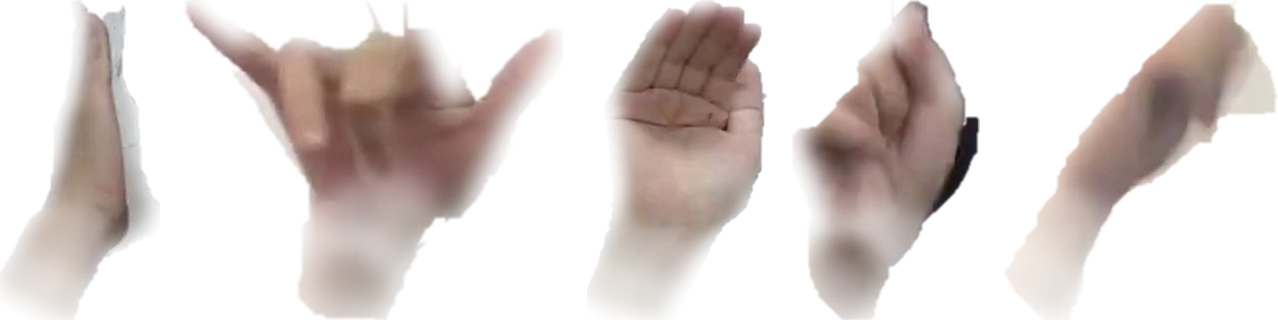}
        } \\[5pt]
        \textbf{\scriptsize How2Sign~\citep{duarte2021how2sign}} &
        \raisebox{-0.5\height}{%
            \includegraphics[width=0.5\linewidth]{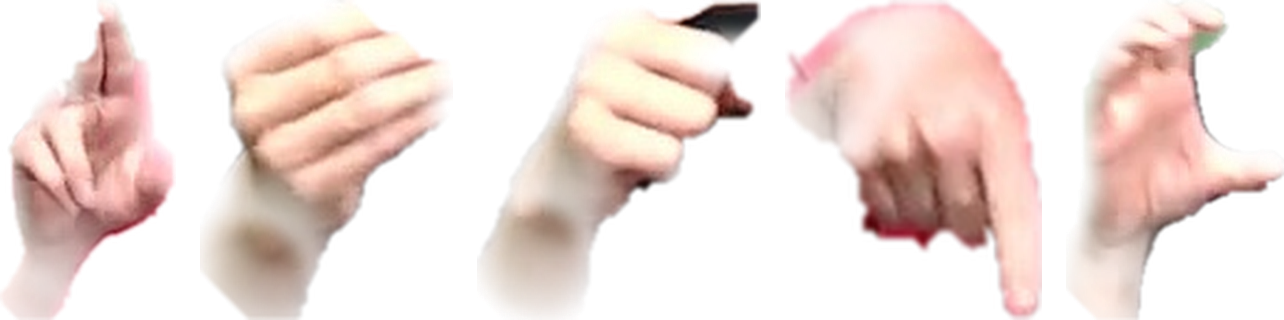}
        } \\[5pt]
        \textbf{\scriptsize \phoenixc} &
        \raisebox{-0.5\height}{%
            \includegraphics[width=0.5\linewidth]{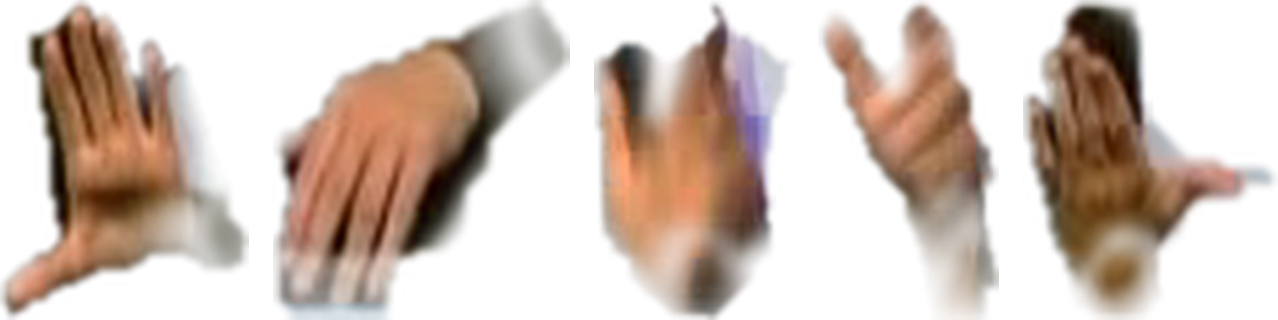}
        }
    \end{tabular}

    \caption{\textbf{Examples from the hand bank $\mathcal{H}$.}
    Segmented hand crops from training clips of \cslc, How2Sign~\citep{duarte2021how2sign}, and \phoenixc (one row
    each), restricted to sharp hands that overlap neither the face nor the other hand.
    They are composited onto frames with a visible face to synthesize hand--face occlusions.}
    \label{fig:supp_hand_banks}
\end{figure}

\subsubsection{Hand and Occlusion Episode Banks}
\label{sec:supp_banks}

We train the temporal face residual model on clean signing frames with synthetic
hand--face occlusions, so that every occluded input has an unoccluded pseudo-label
$\mathbf{f}_t$ (\cref{sec:method:face-occlusion}). The hand bank $\mathcal{H}$ and
occlusion episode bank $\mathcal{T}$ are built from $100$ \phoenixc, $100$ \cslc,
and $87$ How2Sign~\cite{duarte2021how2sign} clips processed by the initial estimation of
\cref{sec:method:init}. Signers are disjoint across training, validation, and test,
and the banks are constructed separately for training and evaluation signers.

\noindent\textbf{Clean and occluded frames.}\quad
We compute \(c_t^{\texttt{mnc}}\) as in \cref{eq:coverage}, using \(R_t^{\texttt{mnc}}\) as the convex hull of the projected mouth, nose, and chin vertices. Frames are considered occluded when \(c_t^{\texttt{mnc}}>0.2\), and clean when \(c_t^{\texttt{mnc}}<0.05\) and at least two frames away from an occlusion. Clean segments of at least \(24\) consecutive frames are used for training and synthetic occlusion generation, resulting in \(36{,}741\) training frames.

\noindent\textbf{Hand bank \(\mathcal{H}\).}\quad
We collect sufficiently large, sharp hands that do not overlap the face or the other hand. Sharpness is measured using the variance of the Laplacian~\cite{pechpacheco2000diatom}, while the projected fitted-hand silhouette initializes GrabCut segmentation~\cite{rother2004grabcut}. We retain cut-outs whose GrabCut mask has an IoU of at least \(0.6\) with the
projected fitted-hand silhouette and contains at least \(40\%\) skin-colored
pixels. Each entry stores appearance \(P_i\), mask \(M_i\), hand side, and MANO~\cite{MANO:SIGGRAPHASIA:2017} pose \(q_i\in\mathbb{R}^{45}\). The resulting training bank contains \(N=1{,}688\) hands.

\noindent\textbf{Occlusion episode bank $\mathcal{T}$.}\quad
During real hand--face occlusions, hand and facial skin cannot be reliably
separated; we therefore retain the occluder's motion rather than its appearance. Each $\bm{\xi}_j$ spans a maximal
sequence with $c_t^{\texttt{mnc}}>0.2$, capped at $20$ frames and extended with three context frames on each side.
For each frame, it stores the occluding hand's position relative to the lips,
its size and orientation relative to the face, and the covered fractions of
the lips and mouth--nose--chin region. Position and size are normalized by face size, and
orientation is measured relative to the eye axis. Each episode also records the hand side and mean MANO pose.
The resulting training bank contains \(J=3{,}715\) episodes.
Occlusions are short (median $3$ and $4$ frames for \phoenix and \csl; 90th
percentile $9$ and $12$) and often severe (median peak lip coverage $0.94$ and
$0.71$).

\noindent\textbf{Synthetic occlusions.}\quad
We generate $\mathcal{S}$ once before training. For each
$\bm{\xi}_j\sim\mathcal{T}$, we sample uniformly among the five same-side hands in
$\mathcal{H}$ whose MANO pose is closest to the episode's mean MANO pose. $\mathcal{W}_{\bm{\xi}_j}$ replays the episode's
face-relative scale, rotation, position, and lip coverage; we then add displacement
blur, color adaptation, mask feathering, and a soft shadow before compositing
(\cref{sec:method:face-occlusion}). Half of the training windows contain
one such episode, placed at a random valid offset with clean context on both sides.

\subsubsection{Synthetic Hand–Face Occlusions}
\label{sec:supp_qual_synth}
\Cref{fig:supp_occlusion_examples,fig:supp_hand_banks} illustrate
the synthetic hand--face occlusions used to train the temporal face residual
model. Hand crops from the hand bank $\mathcal{H}$ are composited onto clean
signing frames by replaying face-relative trajectories from the occlusion episode
bank $\mathcal{T}$. This preserves the appearance of real signing hands and the
temporal structure of recorded occlusion episodes, while retaining the original
facial features as pseudo-labels. Compositing precedes face detection and
cropping, allowing the synthetic occluder to affect both face localization and
the regressor input. The composites approximate hand--face occlusions: the soft shadow added before compositing only
roughly imitates real shading, and neither the lighting of the scene, the shading where the hand
touches the face, nor depth relationships are fully reproduced.

\subsubsection{Temporal Face Residual Model: Architecture and Training}
\label{sec:supp_face_impl}
We detail the architecture, training, and inference settings of the temporal
face residual model.
All settings are shared across datasets. Videos are processed at \(25\) fps for
\phoenix, \(30\) fps for \csl, and \(24\) fps for How2Sign.

\begin{itemize}

    \item \textbf{Temporal face residual model \(h_\phi\).}
    The \(962\)-dimensional input
    \([\mathbf{f}_t;\mathbf{c}_t]\) is layer-normalized and projected to
    \(256\) dimensions. A two-layer Transformer encoder with four attention
    heads and sinusoidal positional encodings predicts a \(960\)-dimensional
    residual \(\boldsymbol{\delta}_t\). Its zero-initialized output layer
    ensures \(\hat{\mathbf{f}}_t=\mathbf{f}_t\) at initialization.

    \item \textbf{Gate \(g_\psi\).}
    A two-layer MLP processes
    \([\mathbf{f}_t;\boldsymbol{\delta}_t;\mathbf{c}_t]\) through a
    \(256\)-dimensional hidden layer and produces one sigmoid weight per
    feature.

    \item \textbf{Decoder \(\mathcal{D}\).}
    The frozen TEASER~\citep{liu2025teaser} head maps the refined features to \(50\) expression
coefficients, \(2\) eyelid parameters, and \(3\) jaw parameters. Eyelids are clamped to
    \([0,1]\), and jaw opening is constrained to be non-negative.
    Only \(h_\phi\), \(g_\psi\), and the mask token are trained.

    \item \textbf{Windows.}
    We use \(W=32\) frames. At inference, windows slide with stride \(S=4\),
    using reflection padding and Hann-weighted averaging of overlapping
    predictions.

    \item \textbf{Training data.}
    We use the training clips and banks described in
    \cref{sec:supp_banks}, together with \(63\) signer-disjoint validation
    clips for model selection.

    \item \textbf{Optimization.}
    We train for \(8{,}000\) iterations with AdamW, batch size \(64\), and
    a peak learning rate of \(3\cdot10^{-4}\) followed by cosine decay.

\item \textbf{Loss.}
We set \(\lambda_{\texttt{lips}}=\lambda_{\texttt{eyes}}=1\),
\(\lambda_{\texttt{rest}}=0.5\), and
\(\tau_{\mathrm{occ}}=0.5\). The synthetic reconstruction term is also
evaluated on the two neighboring frames on each side of each synthetic
occlusion. The three terms in \cref{eq:face-objective} have equal weight, \ie, the weight of $\mathcal{L}_{\mathrm{accel}}$ is $\lambda_{\mathrm{accel}}=1$.

    \item \textbf{Model selection.}
    We select the best checkpoint on signer-disjoint validation clips using
    a combined score based on lip error under synthetic occlusion,
    clean-frame face error, and vertex acceleration.

\end{itemize}

\subsection{Fusion into SMPL-X}
\label{sec:supp_fusion}

We refine the initial reconstruction by optimizing its shared body shape and
per-frame corrections to the global orientation $\mathbf{r}_t$ and body pose $\theta^b_t$
(root, spine, neck, head, collars, shoulders, and elbows), while keeping the camera, registered hand poses, facial parameters,
and lower-body pose fixed.
Following \cref{eq:body-objective}, we minimize:
\begin{equation}
\mathcal{L}_{\mathrm{body}} =
\mathcal{L}_{\mathrm{2D}}
+ \lambda_{\mathrm{prior}}\mathcal{L}_{\mathrm{prior}}
+ \lambda_{\mathrm{depth}}\mathcal{L}_{\mathrm{depth}}
+ \lambda_{\beta}\|\beta\|_2^2 .
\end{equation}
The confidence-weighted reprojection loss is
\begin{equation}
\mathcal{L}_{\mathrm{2D}} =
\frac{
\sum_{t,k}s_{t,k}
\sqrt{
\|\pi(\mathbf{x}_{t,k})-\mathbf{u}_{t,k}\|_2^2/\ell_{\mathrm{sh}}^2
+\epsilon^2
}
}{
\sum_{t,k}s_{t,k}
},
\end{equation}
where $\epsilon=0.01$. Here, \(t\) indexes frames and \(k\) the retained body keypoints.
The point \(\mathbf{x}_{t,k}\) is the corresponding SMPL-X joint in camera
coordinates, \(\pi\) is the fixed camera projection, and
\(\mathbf{u}_{t,k}\) is the detected image location. The confidence
\(s_{t,k}\) weights each residual, and keypoints with \(s_{t,k}<0.3\) are
discarded. Residuals are normalized by \(\ell_{\mathrm{sh}}\), the clip's median shoulder
width, lower-bounded at \(10\) pixels. The robust penalty reduces the influence
of inaccurate keypoints, while the denominator makes the loss a weighted
average over frames and keypoints.

The remaining terms keep the solution close to the initial reconstruction.
The pose prior \(\mathcal{L}_{\mathrm{prior}}\) is the mean squared magnitude
of the rotation corrections, while
\begin{equation}
\mathcal{L}_{\mathrm{depth}} =
\operatorname{mean}_{t,j}
\left(z_{t,j}-z_{t,j}^{0}\right)^2
\end{equation}
preserves the depth of \(14\) upper-body joints. Here, \(z_{t,j}\) is the
camera-frame depth of joint \(j\) under the current pose and
\(z_{t,j}^{0}\) its depth in the initial reconstruction, both expressed in
decimeters. The final term regularizes body shape.

\noindent\textbf{Optimization.}\quad
We set
\((\lambda_{\mathrm{prior}},\lambda_{\mathrm{depth}},\lambda_{\beta})
=(0.2,50,0.01)\) and run Adam for \(300\) iterations with learning rate
\(0.02\), accumulating gradients over \(64\)-frame chunks. After each update,
the model translation is adjusted to preserve the initial pelvis position.
Finally, a zero-phase Savitzky--Golay filter (window \(9\), order \(2\))
smooths root, body, hand, jaw, and eye rotations, as well as expression and
eyelid coefficients. Translation and camera parameters are not smoothed.

\subsection{Hand Pose under Motion Blur}
\label{sec:supp_hand}

The correction of \cref{sec:method:hands-blur} is applied after the fusion of
\cref{sec:method:joining} to each hand independently. It is closed-form, has no
trained parameters, and uses the same settings across all datasets.

\noindent\textbf{Crop and blur score.}\quad
We crop each hand around keypoints with confidence $\geq 0.3$, using a square
whose side is $1.5$ times their largest extent; crops retaining less than $60$\% of
a side are discarded. The grayscale $64\!\times\!64$ crop is scored with the
Cr\'et\'e-Roffet re-blur measure~\cite{creteroffet}, using a 9-tap box filter and
the larger row/column response. In practice, $b_t$ is about $0.3$ for sharp hands and
approaches $1$ with blur; unreliable detections receive $b_t=b_0=0.5$.

\noindent\textbf{Joints and groups.}\quad
We use unit quaternions $\mathbf{q}^j_t$ for the $15$ finger joints in absolute
hand pose (including the SMPL-X mean pose) and for the forearm-relative wrist.
The six groups $\mathcal{G}_g$ in \cref{eq:hand-consistency} are the five fingers
and the wrist. Anchors $t^-$ and $t^+$ are the sharpest frames with $b_s<b_t$ within
$W_a=6$ frames on either side of $t$; $\tau_g=20^\circ$ for fingers and $30^\circ$ for
the wrist. If either anchor is missing, $\gamma_t^g=0$. Quaternion signs are
aligned before averaging.

\noindent\textbf{Pseudo-label.}\quad
The pseudo-label $\bar{\mathbf{q}}^j_t$ averages the candidate anchors $s\in\mathcal{A}_t$ with weights $K_{ts}$.
The main paper gives $K_{ts}$ in schematic form, as the product of a temporal-proximity factor, which depends on
$|t-s|$, and an anchor-sharpness factor; in practice, we implement both factors as Gaussians:
\begin{equation}
K_{ts} \propto
\underbrace{\exp\!\left(-\frac{(t-s)^2}{2\sigma_t^2}\right)}_{\text{temporal proximity}}
\underbrace{\exp\!\left(-\frac{\tilde b_s^{\,2}}{2\sigma_c^2}\right)}_{\text{anchor sharpness}},
\label{eq:supp_hand_kernel}
\end{equation}
normalized to sum to one over $\mathcal{A}_t$, where $\tilde b_s=\max(b_s-b_{\mathrm{ref}},0)$.
The temporal factor has width $\sigma_t$; the sharpness factor penalizes only anchors blurrier than a clip-specific
reference $b_{\mathrm{ref}}$, so that all sufficiently sharp anchors weigh the same.
We use $\sigma_t=3$ and $\sigma_c=0.1$, and set $b_{\mathrm{ref}}$ to the 10th-percentile blur score of that hand in
the clip.

\noindent\textbf{Blend.}\quad
In \cref{eq:hand-blend}, $b_0=0.5$, $\rho=0.05$, and $a_{\min}=0.2$; hence sharp
hands change negligibly, while even strongly blurred hands retain at least $20$\%
of their initial estimate.
\section{Experiments}
\label{sec:supp_experiments}
This section details the experimental protocols (\cref{sec:supp_protocols}),
analyzes frame-based facial instability (\cref{sec:supp_face_instability}),
reports additional downstream results
(\cref{sec:supp_downstream}), ablates the estimation of facial motion and hand pose (\cref{sec:supp_ablation}), studies hyperparameter sensitivity
(\cref{sec:supp_sensitivity}), and reports computational cost
(\cref{sec:supp_runtime}).

\subsection{Experimental Protocols}
\label{sec:supp_protocols}
We specify the controlled blur synthesis and validation, the reconstruction
metrics, and the pose representation used by the downstream models.

\subsubsection{Synthetic Motion Blur on SGNify}
\label{sec:supp_blur_synth}

\noindent\textbf{Blur synthesis.}\quad
SGNify~\citep{forte2023reconstructing} provides RGB videos with limited motion blur thanks to its high-quality multi-view studio recording.
To assess \ourmethod's robustness to motion blur that characterizes large-scale data, we simulate an exposure time $T_e$ by averaging interpolated frames over the interval $[t - T_e/2,\, t + T_e/2]$ centered on each frame time $t$.
Intermediate frames are generated with RIFE~\cite{huang2022eccv-realtime} through five levels of recursive midpoint interpolation, yielding a temporal resolution of $1/32$ frame.
We use $T_e = 1/25$\,s, \ie, the full interval between two consecutive frames of the 25\,fps videos.

Midpoint interpolation avoids the endpoint artifacts of arbitrary-timestep
interpolation, which can leave short exposures nearly sharp.
Frames are converted from gamma-encoded RGB to linear light using a fixed
gamma-$2.2$ approximation and then averaged, using $33$ samples
for $T_e=1/25$\,s.
Boundary frames use one-sided integration.
This produces motion-dependent blur without hand masks or compositing.

\noindent\textbf{Blur validation.}\quad
To verify that the synthetic blur is realistic, we compute the Cr\'et\'e-Roffet blur score~\cite{creteroffet} on hand crops defined by the keypoints of the original frames, and compare it with real sign language corpora (\cref{tab:supp_blur_scores}).
The original SGNify videos are much sharper than large-scale corpora, with only $6.3\%$ of hand crops above $b_0=0.5$.
Both the median score and this fraction grow steadily with exposure.
At $1/25$\,s, the median ($0.47$) lies between those of \cslc ($0.41$) and \phoenixc ($0.54$), and so does the fraction of crops above $b_0$ ($40\%$, against $32\%$ and $61\%$), indicating blur levels comparable to real signing videos.
We therefore use this exposure for the blurred SGNify results in \cref{tab:pose-reconstruction}.
Examples are shown in \cref{fig:supp_blur_comparison} (\cref{sec:supp_qual_blur}).

\begin{table}[!htb]
    \centering
    \caption{
        \textbf{Hand motion blur in real corpora and in synthetically blurred SGNify.}
        Median Cr\'et\'e-Roffet blur score~\citep{creteroffet} $b_t\in[0,1]$ of the hand crops (higher is blurrier) and
        percentage of crops above the threshold $b_0{=}0.5$ used by hand refinement.
    }
    \label{tab:supp_blur_scores}
    \footnotesize
    \setlength{\tabcolsep}{7pt}
    \captionsetup[subtable]{skip=2pt}
    \begin{subtable}[b]{0.48\linewidth}
    \centering
    \begin{tabular}{@{}lcc@{}}
        \toprule
        Dataset & Median $b_t$ & $b_t>b_0$ (\%) \\
        \midrule
        SGNify~\citep{forte2023reconstructing} & $0.40$ & $6.3$ \\
        \cslc     & $0.41$ & $32$ \\
        \phoenixc & $0.54$ & $61$ \\
        \bottomrule
    \end{tabular}
    \caption{Original videos: SGNify~\citep{forte2023reconstructing} and the training clips of \cslc ($2{,}686$) and \phoenixc ($7{,}094$).}
    \end{subtable}\hfill
    \begin{subtable}[b]{0.48\linewidth}
    \centering
    \begin{tabular}{@{}lcc@{}}
        \toprule
        SGNify exposure & Median $b_t$ & $b_t>b_0$ (\%) \\
        \midrule
        $1/100$\,s & $0.41$ & $14$ \\
        $1/50$\,s  & $0.43$ & $25$ \\
        $1/25$\,s  & $0.47$ & $40$ \\
        $1/10$\,s  & $0.50$ & $50$ \\
        \bottomrule
    \end{tabular}
    \caption{SGNify with synthetic blur at increasing simulated exposure times ($5{,}290$ hand crops).}
    \end{subtable}
\end{table}

\subsubsection{Evaluation Protocol on SGNify}
\label{sec:supp_sgnify_protocol}
For the results in \cref{tab:pose-reconstruction} we follow SGNify and compute
translation-aligned vertex-to-vertex error (TR-V2V) per frame,
separately for the body and each hand.
The body metric uses vertices above the pelvis, excluding hands and face.
Since predictions are in camera coordinates and the SGNify ground-truth meshes
are in the coordinate frame of the capture system, we first estimate a single rigid
transformation per sign from a subset of frames.
Per-frame evaluation then uses translation alignment only.
We additionally report Procrustes-aligned mean per-vertex error
(PA-MPVE)~\citep{ExPose:2020}, which removes per-frame
rotation, translation, and scale.
We report full-set means $\pm$ bootstrap standard error, estimated with
$10{,}000$ sign-level resamples and by averaging errors over the sampled
frames of each resampled sign set.

\subsubsection{TriViS Pseudo-Ground Truth and Lip Metric}
\label{sec:supp_trivis}

\noindent\textbf{Multi-view body fit.}\quad
\trivisc records each signer from three views ($-45^\circ$, $0^\circ$, $+45^\circ$).
We temporally align the views and fit a single SMPL-X~\citep{SMPL-X:2019} sequence using GVHMR~\citep{shen2024gvhmr}, Sapiens2~\citep{khirodkar2026sapiens2}, and WiLoR~\citep{Potamias_2025_CVPR} estimates by minimizing
\begin{equation}
\begin{aligned}
\mathcal{L} ={}&
\mathcal{L}_{\mathrm{kp}}
+ 0.5\,\mathcal{L}_{\mathrm{hand}}
+ \mathcal{L}_{\mathrm{sil}} \\
&+ 0.2\|\Delta\theta\|^2
+ 0.01\|\beta\|^2
+ \mathcal{L}_{\mathrm{smooth}},
\end{aligned}
\end{equation}
where $\mathcal{L}_{\mathrm{kp}}$ and $\mathcal{L}_{\mathrm{hand}}$ enforce multi-view body and hand keypoint alignment, $\mathcal{L}_{\mathrm{sil}}$ enforces silhouette consistency, the two quadratic terms regularize the pose corrections $\Delta\theta$ and the body shape $\beta$, and $\mathcal{L}_{\mathrm{smooth}}$ penalizes temporal variations.
Hand poses are fused across views and temporally smoothed.
Facial expressions and jaw poses are estimated using EMOCA~v2~\cite{danecek2022emoca}, fused according to face visibility, while eyelids are estimated from the frontal view.
The resulting pseudo-ground truth uses facial estimates independent of \ourmethod.

\noindent\textbf{Lip metric and occlusion bins.}\quad
For the results in \cref{tab:lip-reconstruction}, we decode each method's facial estimates into FLAME vertices~\citep{flame2017}, remove global pose, and apply per-frame Procrustes alignment to the pseudo-ground truth using expression-stable vertices.
We subtract each vertex's temporal mean to isolate lip motion and, following~\citep{richard2021meshtalk}, take the maximum error over the lip vertices:
\begin{equation}
\mathrm{LVE\text{-}ms}_t =
\max_{i\in\mathcal{V}_{\texttt{lips}}}
\left\|
(\mathbf{v}_{t,i}-\bar{\mathbf{v}}_i)
-
(\mathbf{v}^{\mathrm{gt}}_{t,i}-\bar{\mathbf{v}}^{\mathrm{gt}}_i)
\right\|_2,
\label{eq:supp_lve_ms}
\end{equation}
where $\mathcal{V}_{\texttt{lips}}$ contains $254$ lip vertices, $\mathbf{v}_{t,i}$ and $\mathbf{v}^{\mathrm{gt}}_{t,i}$ are aligned predicted and pseudo-ground-truth vertices, and $\bar{\mathbf{v}}_i$ and $\bar{\mathbf{v}}^{\mathrm{gt}}_i$ their temporal means.
Mean subtraction removes the constant per-clip offset between the expression spaces of prediction and pseudo-ground truth, so that LVE-ms measures lip motion only.
FVE-ms is defined in the same way over the face region $\mathcal{V}_{\texttt{face}}$ ($1{,}787$ FLAME face vertices, \ie, excluding scalp, neck, ears, and eyeballs).
\Cref{tab:lip-reconstruction} reports mean errors (mm) after grouping frames along two axes.
Occlusion is measured by the frontal lip occlusion score $c_t^{\texttt{lips}}$ (\cref{eq:coverage}): low ($c_t^{\texttt{lips}}\leq0.3$, $92.8\%$ of the frames) or severe ($c_t^{\texttt{lips}}>0.3$, $7.2\%$).
Lip deformation is measured on the pseudo-ground truth as
$d_t=\max_{i\in\mathcal{V}_{\texttt{lips}}}\|\mathbf{v}^{\mathrm{gt}}_{t,i}-\bar{\mathbf{v}}^{\mathrm{gt}}_i\|_2$,
\ie, how far the lips move from their average pose in the clip, and divided into five fixed-width bins with edges at $4.1$, $6.9$, $9.7$, and $12.6$\,mm.
Low-deformation bins contain nearly static lips, for which predicting an average mouth already yields a small error, while high-deformation bins contain pronounced articulations.

\noindent\textbf{Hand metric.}\quad
For the TriViS hand results (\cref{tab:abl_components,tab:abl_hparams}), we compute per-hand TR-V2V between the frontal-view reconstruction and the multi-view fit, on frames whose frontal hand crop has $b_t>b_0$.
Since the multi-view hand poses are also obtained from WiLoR and are temporally smoothed, they are not independent of the initial hand estimates of \ourmethod.
We therefore use TriViS to verify that hand refinement does not degrade frames with real blur, rather than as an absolute measure of hand accuracy.

\noindent\textbf{Generalization.}\quad
TriViS contains Vietnamese Sign Language and is excluded from training.
The face refiner is trained only on \phoenix, \csl, and How2Sign~\citep{duarte2021how2sign},
making TriViS an evaluation of generalization to an unseen sign language
and recording setup.

\subsubsection{Pose Preprocessing for Downstream Models}
\label{sec:supp_downstream_input}
The downstream SLR and SLT models used to assess reconstruction quality originally rely on 2D keypoints or RGB inputs.
We adapt them to 3D by converting each reconstructed sequence into 144 SMPL-X joints in metric $xyz$ coordinates, using canonical body shape and root orientation with zero translation.
These include hand joints and mouth landmarks driven by the estimated facial motion.
For \mskac, we replace its 133 2D keypoints with 3D joints, substituting confidence with depth and 2D augmentation with Gaussian noise ($\sigma=1$\,cm) on body and hand joints.
\unisignc retains its four ST-GCN streams~\citep{yan2018stgcn}, using SMPL-X joint subsets (78 body, 24 per hand, 26 face) and kinematic-tree graphs, with hands and face centered on the wrist and nose and cross-part context from the corresponding body joints.
\cosignc retains its body, left-hand, right-hand, and mouth groups (15, 21, 21, and 20 points), now selected from SMPL-X joints with three input channels.
For \cvsltc, a part-wise ST-GCN (body, hands, face) replaces the RGB encoder, while the visual head and the gloss CTC loss are retained.
Its features reach the translation stage through the original VL-mapper; since no gloss-to-text pre-training is performed, the translation network is initialized from mBART~\citep{liu2020mbart} without the gloss-embedding and gloss-to-text checkpoints.
The rest of each pipeline is unchanged, so that the comparison isolates the effect of the 3D input.
All downstream models are trained from scratch with their official hyperparameters; in particular, \unisign is trained without its large-scale pretraining corpus.
Absolute scores are therefore not comparable with published results obtained from RGB input or with pretraining, and only comparisons across pose sources within the same model are meaningful.

\subsection{Instability of the Frame-Based Face Regressor}
\label{sec:supp_face_instability}
\label{sec:supp_recon}

\input{tables/jitter_analysis}
\Cref{tab:occlusion-correction} quantifies the instability of the frame-based face regressor around hand--face occlusions.
We measure temporal instability with the parameter jerk, the magnitude of the third temporal derivative of the SMPL-X parameters.
For each component $p\in\{\text{expression},\text{jaw}\}$, let $\theta_t^p$ denote its SMPL-X parameters at frame $t$ and $\Delta t$ the frame interval. We compute:
\begin{equation}
\mathcal{J}_t^p = \frac{\|\theta^p_{t+3}-3\theta^p_{t+2}+3\theta^p_{t+1}-\theta^p_t\|_2}{\Delta t^3}.
\end{equation}
We divide frames into three groups:
\emph{occluded}, the frames of episodes of up to $15$ frames where a hand covers the mouth, nose, and chin region ($c_t^{\texttt{mnc}} > 0.2$);
\emph{boundary}, the five frames before and after each occluded segment;
and \emph{clean}, all remaining frames.
For each part and method $m$, we pool the per-frame jerk $\mathcal{J}_t^{p,m}$ of all clips of a split and divide the median of each group by a reference common to all methods, the median jerk of \emph{Per-frame + SG} (defined below) on the clean frames:
\begin{equation}
R_{p,m}^{\,s} =
\frac{\operatorname{median}_{t\in s} \mathcal{J}_t^{p,m}}
{\operatorname{median}_{t\in \mathrm{clean}} \mathcal{J}_t^{p,\mathrm{SG}}},
\quad s\in\{\mathrm{occluded},\mathrm{boundary}\}.
\end{equation}
With a common reference, ratios are directly comparable across methods; values above $1$ indicate greater instability than in clean, filtered frames.
Since only ratios are reported, they depend neither on $\Delta t$ nor on the frame rate ($25$\,fps for \phoenix, $30$\,fps for \csl).
We compare four facial estimates:
the frame-based regressor, without and with the Savitzky--Golay filter of the pipeline (\emph{Per-frame}, \emph{Per-frame + SG});
an interpolation baseline (\emph{Interpolation}), which replaces expression and jaw parameters in occluded segments of up to $15$ frames with cubic splines anchored on the frames immediately before and after the segment ($\pm1$ frame around the occlusion), whose positions and velocities constrain the spline;
and our face refiner (\ourmethod).

\noindent\textbf{Per-frame.}\quad
Without filtering, expression and jaw jerk reaches $14$--$15\times$ the reference at the boundaries and $29$--$34\times$ inside occlusions on \csl ($8$--$9\times$ and $15$--$16\times$ on \phoenix).
The Savitzky--Golay filter removes most of this noise, but expression and jaw remain at $2.9$--$3.6\times$ on \csl and $1.8$--$2.0\times$ on \phoenix, with boundary ratios as high as the occluded ones: the filter spreads the occlusion jitter onto the neighboring frames instead of removing it.
Since the reference is measured on clean frames, these ratios indicate that most of the facial jerk around occlusions is caused by the occlusion rather than by the signing.
This motivates refining facial motion separately; \cref{fig:supp_occlusion_qualitative} (\cref{sec:supp_qual_instability}) illustrates the resulting discontinuities.

\noindent\textbf{Interpolation.}\quad
Splines remove the jitter inside the occlusions but over-smooth it: occluded ratios drop to $0.4$--$0.6$, below the reference, so the face is nearly frozen while the hand covers it.
Boundary ratios remain high ($2.6$--$3.0\times$ on \csl, $1.6$--$1.7\times$ on \phoenix), since the anchor frames at $\pm1$ and the boundary frames beyond them are not interpolated and keep the instability of the regressor.

\noindent\textbf{\ourmethod.}\quad
The face refiner lowers both ratios to $1.2$--$1.4\times$ on \csl and $0.9$--$1.1\times$ on \phoenix, close to the clean-frame reference, without freezing the face inside the occlusions ($0.9$--$1.4\times$ \vs $0.4$--$0.6\times$ for \emph{Interpolation}): it removes the occlusion-induced jitter without over-smoothing facial motion.
Ratios are similar on the training and test splits.
Jerk ratios measure stability, not accuracy: lip accuracy under occlusion is evaluated against multi-view pseudo-ground truth in \cref{tab:lip-reconstruction,tab:ablation-lve} (\cref{sec:supp_ablation_face}) and under synthetic occlusions in \cref{tab:supp_sensitivity}.

\subsection{Additional Downstream Results}
\label{sec:supp_downstream}
This subsection complements the main-paper evaluation with dev-split
translation scores, test-split ablations of the two motion refinements, and the same ablation with a
second downstream model, \cvslt.

\subsubsection{Translation on the Dev Splits}
\label{sec:supp_slt_dev}

\input{tables/translation_dev}

\Cref{tab:translation-dev} reports translation results on the dev splits of \csl and \phoenix.
With \unisign and \cvslt, \ourmethod obtains the best score on every metric of both datasets, as on the test splits (\cref{tab:translation}).
With \mska, results on the dev splits are mixed: \ourmethod improves over \sokec only in ROUGE on \phoenix, while remaining competitive on the other metrics, with differences within one standard error on \phoenix and of about $1$--$3$ points on \csl.
This is in line with the mixed \mska results on test, where \ourmethod leads in BLEU-4, ROUGE, and WER on \phoenix.
Generic estimators trail far behind with all three models, consistent with translation quality depending strongly on pose accuracy.

\subsubsection{Ablation on the Test Splits}
\label{sec:supp_abl_test}

\begin{figure}[!htb]
    \centering
    \includegraphics[width=0.62\linewidth]{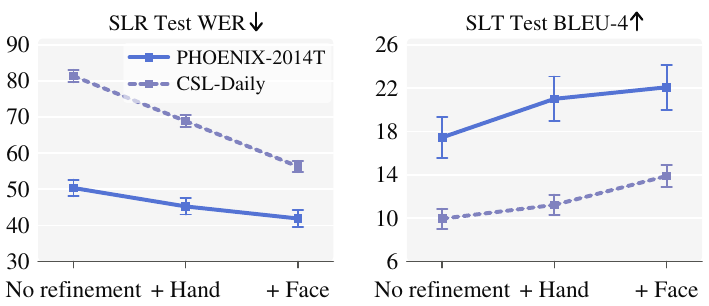}
    \caption{
        \textbf{Downstream ablation of the two refinements, test splits.}
        SLR WER and SLT BLEU-4 of \unisignc on \phoenixc and \cslc, trained on three versions of the \ourmethod
        motion: without refinement, with hand refinement (+\,Hand), and with hand refinement and the face refiner
        (+\,Face, the complete pipeline).
        All versions apply the Savitzky--Golay filter to body, hand, and facial parameters, so each step isolates
        one refinement; the same holds for the dev results of \cref{fig:motion-ablation-phoenix}.
        Error bars: bootstrap standard error.
    }
    \label{fig:supp_motion_ablation_test}
\end{figure}

We report the downstream ablation on the test splits in
\cref{fig:supp_motion_ablation_test}, complementing the dev results in the main
paper (\cref{fig:motion-ablation-phoenix}).
As on the dev splits, each refinement step improves \unisign on both datasets, and the complete pipeline gives the best results: from no refinement to the complete pipeline, SLR WER decreases by $8.46$ and $25.05$ points and SLT BLEU-4 increases by $4.63$ and $3.94$ points on \phoenix and \csl, respectively.

The two steps contribute differently on the two datasets.
On \phoenix, adding hand refinement gives most of the gain (WER $-5.11$, BLEU-4 $+3.56$), and adding the face refiner on top gives a smaller one ($-3.35$ and $+1.07$).
On \csl, the face refiner contributes as much as hand refinement to WER ($-12.57$ \vs $-12.48$) and more to BLEU-4 ($+2.67$ \vs $+1.27$).
This agrees with the stronger hand blur of \phoenix, where $61\%$ of the hand crops exceed the blur threshold, against $32\%$ on \csl (\cref{tab:supp_blur_scores}).
Since the face refiner is added after hand refinement, these gains are incremental rather than individual contributions.

All variants share the rest of the pipeline, including the Savitzky--Golay filter, which is applied to body, hand, and facial parameters in each of them.
The +\,Face step therefore compares the face refiner with Savitzky--Golay smoothing of the frame-based facial estimates, \ie, the \emph{Per-frame + SG} baseline of \cref{tab:occlusion-correction,tab:ablation-lve,tab:ablation-fve}.
Its gain (WER $-12.57$ and BLEU-4 $+2.67$ on \csl) is thus not explained by temporal smoothing alone, consistently with the 3D results: under severe occlusion, smoothing reduces the lip error only from $10.34$ to $8.64$\,mm, against $5.30$\,mm for the face refiner (\cref{tab:ablation-lve}), and spreads the occlusion jitter onto the neighboring frames (\cref{tab:occlusion-correction}).

\subsubsection{Ablation with \cvslt}
\label{sec:supp_abl_cvslt}
\begin{figure}[!htb]
    \centering
    \includegraphics[width=0.62\linewidth]{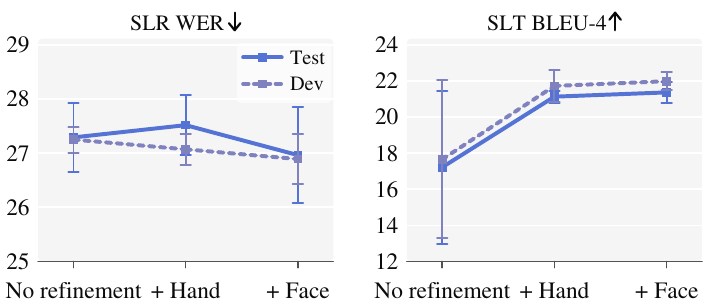}
    \caption{
        \textbf{Downstream ablation of \ourmethod with \cvslt on \phoenix.}
        SLR WER ($\downarrow$, left) and SLT BLEU-4 ($\uparrow$, right) of \cvsltc on \phoenixc as hand
        refinement (+\,Hand) and the face refiner (+\,Face) are added.
        Mean over three training seeds; error bars: standard deviation. Solid: test, dashed: dev.
    }
    \label{fig:ablation_cvslt}
\end{figure}

The ablations in \cref{fig:motion-ablation-phoenix,fig:supp_motion_ablation_test} use our 3D pose-only adaptation of \unisign. We further validate the results using \cvsltc on \phoenix across three training seeds (\cref{fig:ablation_cvslt}), reporting standard deviations across runs as error bars rather than bootstrap standard errors.
Since the three versions of the motion share the same seeds, we also compare them seed by seed.
The complete pipeline improves over the unrefined motion in every seed, in both tasks and on both splits.

\noindent\textbf{Translation.}\quad
The gain comes from hand refinement, which raises BLEU-4 in all three seeds on both splits (test: median
$+2.98$, range $+0.52$ to $+8.23$; dev: median $+3.03$).
As with \unisign, hand refinement thus gives most of the gain on \phoenix, consistent with its strong hand
blur ($61\%$ of the hand crops above $b_0$) and the predominant linguistic role of the manual channel.
The face refiner slightly improves BLEU-4 (test $21.13\rightarrow21.36$).
Without refinement, one seed lags far behind the others, whereas the refined runs stay close to each other
(standard deviation $0.34$ and $0.58$ on test).

\noindent\textbf{Recognition.}\quad
WER varies less across the three versions of the motion.
Hand refinement lowers dev WER in all three seeds ($-0.18$ on average) but leaves test WER unchanged
($+0.23$ on average, range $-0.10$ to $+0.73$).
The face refiner then lowers test WER in all three seeds ($-0.55$ on average, range $-0.82$ to $-0.12$), so
that the complete pipeline gives the lowest WER on both splits (dev $26.89$, test $26.96$).

\subsection{Ablation of Facial Motion and Hand Pose Estimation}
\label{sec:supp_additional_recon}
\label{sec:supp_ablation}
We ablate the estimation of facial motion under hand--face occlusions (\cref{sec:supp_ablation_face}) and of hand
pose under motion blur (\cref{sec:supp_ablation_hand}) on 3D reconstruction.

\subsubsection{Facial Motion under Hand–Face Occlusions}
\label{sec:supp_ablation_face}

\input{tables/ablation_face_lve}
\input{tables/ablation_face_fve}

The face refiner removes the jerk of the frame-based regressor under occlusion (\cref{tab:occlusion-correction}), but
jerk measures stability, not accuracy.
We therefore measure reconstruction error against the multi-view pseudo-ground truth of \trivis, with the same metric
and occlusion bins as \cref{tab:lip-reconstruction}, plus FVE-ms on the whole face,
comparing the temporal face residual model with two alternatives on the same frontal-view input
(\cref{tab:ablation-lve,tab:ablation-fve}).
\emph{Per-frame} keeps the estimates of the frame-based regressor (TEASER~\citep{liu2025teaser}) without temporal refinement,
alone or followed by the Savitzky--Golay filter of the pipeline (\emph{+ SG}).
\emph{Per-frame + SG} is the facial estimate of the +\,Hand variant in the downstream ablation (\cref{fig:motion-ablation-phoenix,fig:supp_motion_ablation_test}), so \cref{tab:ablation-lve,tab:ablation-fve} and the downstream ablation compare the face refiner against the same alternative.
\emph{Interpolation} replaces every severe-occlusion episode, \ie, every maximal sequence of frames with
$c_t^{\texttt{lips}}>0.3$, with the linear interpolation between the last frame before and the first frame after it.
It bridges episodes of any length and uses the same occlusion score as the face refiner.

On low-occlusion frames, \ourmethod preserves the accuracy of the per-frame regressor and slightly improves it
(LVE-ms $3.74 \rightarrow 3.52$\,mm, FVE-ms $4.42 \rightarrow 4.12$\,mm): with the face visible, the gate of
\cref{eq:face-gate} keeps these frames close to the initial estimate, so the refinement does not degrade visible faces.
Under severe occlusion, \ourmethod is substantially better.
The per-frame error nearly triples (LVE-ms $10.34$\,mm), as the regressor is corrupted by the occluding hand, while
\ourmethod reduces it to $5.30$\,mm ($-49\%$).
Smoothing alone recovers only part of this gap ($8.64$\,mm): it averages corrupted estimates instead of replacing them.
Interpolation removes more of these artifacts ($6.25$\,mm), but imposes a single linear trajectory and cannot recover
the articulation that takes place during the occlusion; \ourmethod lowers its error by a further $15\%$.
The face refiner, trained on synthetic hand--face occlusions, instead infers the facial motion of occluded frames from
the neighboring visible ones, and thus follows the mouthing rather than bridging it.
The same holds on the whole face (\cref{tab:ablation-fve}).
Although severe occlusion affects only $7.2\%$ of the frames, \ourmethod also gives the lowest error over all frames
(LVE-ms $3.65$ \vs $3.87$--$4.21$\,mm for the alternatives), confirming that the gain on occluded frames
comes at no cost on visible ones.

\subsubsection{Hand Pose under Motion Blur}
\label{sec:supp_ablation_hand}

\begin{table}[!htb]
    \centering
    \caption{
        \textbf{Ablation of hand refinement.}
        Change in hand TR-V2V error, $\Delta$TR-V2V (mm), with respect to \oursname{} without hand refinement
        (negative is better), on blurred frames ($b_t>b_0$) only.
        SGNify~\citep{forte2023reconstructing}: 3D ground truth, original and synthetically blurred videos;
        \trivisc: real blur, multi-view pseudo-ground truth.
        Finger, Wrist: whether the finger or the wrist pose is transferred from sharper neighboring frames; Gate:
        whether the transfer is weighted by the handshape consistency $\gamma_t^g$ (\cref{eq:hand-consistency}) or
        always applied.
        Mean $\pm$ bootstrap standard error ($10{,}000$ resamples); best in bold, second best underlined.
    }
    \label{tab:abl_components}
    \setlength{\tabcolsep}{3pt}
    \footnotesize
    \begin{tabular}{@{}l ccc cccccc@{}}
        \toprule
        & \multicolumn{3}{c}{Components}
        & \multicolumn{4}{c}{SGNify~\citep{forte2023reconstructing}}
        & \multicolumn{2}{c}{TriViS~\citep{trivis}} \\
        \cmidrule(lr){2-4}
        \cmidrule(lr){5-8}
        \cmidrule(l){9-10}
        & & &
        & \multicolumn{2}{c}{Original}
        & \multicolumn{2}{c}{Blurred ($1/25$\,s)}
        & \multicolumn{2}{c}{Original} \\
        \cmidrule(lr){5-6}
        \cmidrule(lr){7-8}
        \cmidrule(l){9-10}
        Variant & Finger & Wrist & Gate
        & Left hand & Right hand
        & Left hand & Right hand
        & Left hand & Right hand \\
        \midrule

        Finger, no gate
        & \checkmark & $\times$ & $\times$
        & \tbest{-0.13}\tsd{0.19}
        & +1.04\tsd{2.63}
        & \tsecond{-1.03}\tsd{0.32}
        & \tsecond{-1.12}\tsd{0.29}
        & +0.41\tsd{0.05}
        & +0.41\tsd{0.05} \\

        Finger + gate
        & \checkmark & $\times$ & \checkmark
        & \tsecond{-0.12}\tsd{0.11}
        & \tsecond{+0.02}\tsd{0.10}
        & -0.86\tsd{0.20}
        & -0.95\tsd{0.21}
        & \tsecond{-0.10}\tsd{0.02}
        & \tsecond{-0.13}\tsd{0.02} \\

        Wrist + gate
        & $\times$ & \checkmark & \checkmark
        & +0.01\tsd{0.15}
        & \tbest{-0.08}\tsd{0.02}
        & -0.37\tsd{0.16}
        & -0.57\tsd{0.19}
        & -0.02\tsd{0.02}
        & -0.04\tsd{0.02} \\

        \oursrow \oursname
        & \checkmark & \checkmark & \checkmark
        & -0.11\tsd{0.07}
        & \tbest{-0.08}\tsd{0.09}
        & \tbest{-1.34}\tsd{0.33}
        & \tbest{-1.65}\tsd{0.31}
        & \tbest{-0.14}\tsd{0.03}
        & \tbest{-0.18}\tsd{0.03} \\

        \bottomrule
    \end{tabular}
\end{table}

\Cref{tab:abl_components} isolates the components of hand refinement, comparing each variant with
\ourmethod{} without hand refinement. Errors are computed only on blurred frames ($b_t>b_0$).
\emph{Finger, no gate} always pulls the $15$ finger rotations of blurred frames toward the sharper
neighbors ($\gamma_t^g=1$); \emph{Finger + gate} weights this transfer per finger by $\gamma_t^g$
($\tau_g=20^\circ$), so that a finger is corrected only if its rotation agrees between the anchors;
\emph{Wrist + gate} corrects only the local wrist rotation ($\tau_g=30^\circ$); \ourmethod combines the
two gated transfers.

Without the gate, finger transfer improves blurred SGNify by $1.03/1.12$\,mm (left/right) but
increases both TriViS errors by $0.41$\,mm. This reflects the difference between isolated and continuous
signing: an isolated sign often keeps one handshape throughout, so copying it from sharp neighbors is
safe, whereas continuous signing chains many signs, and blurred frames often fall within handshape
transitions, where an ungated transfer copies the wrong handshape.
The gate restricts the transfer to held handshapes, trading part of the SGNify gain ($0.86/0.95$\,mm)
for robustness on continuous signing, where the losses become gains of $0.10/0.13$\,mm.
Wrist transfer alone gives small gains ($0.37/0.57$\,mm on blurred SGNify, $0.02/0.04$\,mm on TriViS)
and never increases the error by more than $0.01$\,mm.
Combining the two gated transfers gives the best results on blurred SGNify ($1.34/1.65$\,mm) and on
TriViS ($0.14/0.18$\,mm), and is the only variant that improves both hands in every setting.

\subsection{Hyperparameter Sensitivity}
\label{sec:supp_sensitivity}
We vary the main hyperparameters of each step of the pipeline (\cref{sec:supp_method}) one at a time, keeping the
others at their default values, and measure each variant with the metric that
evaluates the corresponding step.
\subsubsection{Face Refiner}
\label{sec:supp_sens_face}

\begin{table}[!htb]
    \centering
    \caption{
        \textbf{Sensitivity of the face refiner.}
        Lip vertex error~\citep{richard2021meshtalk} (LVE, mm) on the occluded frames of held-out signers under
        synthetic hand--face occlusions, against the frame-based regressor's estimate on the original, unoccluded
        clip; LVE-G9: after the Savitzky--Golay filter of the pipeline (window 9).
        One parameter is varied at a time from the \oursname{} setting (tinted row): window length $W{=}32$ frames,
        inference stride $S{=}4$, weight $\lambda_{\mathrm{accel}}{=}1$ of $\mathcal{L}_{\mathrm{accel}}$
        (\cref{eq:face-objective}), and $15\%$ masked frames during training.
        Mean $\pm$ standard deviation over three training seeds; best in bold, second best underlined within each
        parameter.
    }
    \label{tab:supp_sensitivity}
    \setlength{\tabcolsep}{7pt}
    \renewcommand{\arraystretch}{1.12}
    \footnotesize
    \begin{tabular}{l c cc}
        \toprule
        Parameter & Value & LVE$\downarrow$ & LVE-G9$\downarrow$ \\
        \midrule

        \multirow{3}{*}{$W$}
        & 8
        & 2.13\tsd{0.03}
        & 1.99\tsd{0.03} \\

        & 16
        & \tbest{1.85}\tsd{0.03}
        & \tsecond{1.72}\tsd{0.03} \\

        & 64
        & \tbest{1.85}\tsd{0.02}
        & \tbest{1.70}\tsd{0.03} \\

        \midrule

        \multirow{5}{*}{$S$}
        & 1
        & \tbest{1.80}\tsd{0.03}
        & \tbest{1.65}\tsd{0.02} \\

        & 2
        & \tbest{1.80}\tsd{0.03}
        & \tbest{1.65}\tsd{0.02} \\

        & 8
        & \tbest{1.80}\tsd{0.03}
        & \tbest{1.65}\tsd{0.02} \\

        & 16
        & \tsecond{1.81}\tsd{0.03}
        & \tsecond{1.66}\tsd{0.02} \\

        & 32
        & 1.87\tsd{0.03}
        & 1.69\tsd{0.02} \\

        \midrule

        \multirow{2}{*}{$\lambda_{\mathrm{accel}}$}
        & 0
        & \tbest{1.88}\tsd{0.02}
        & \tbest{1.68}\tsd{0.02} \\

        & 10
        & \tsecond{1.94}\tsd{0.02}
        & \tsecond{1.87}\tsd{0.01} \\

        \midrule

        \multirow{2}{*}{Masking ratio}
        & 0\%
        & \tbest{1.85}\tsd{0.01}
        & \tbest{1.67}\tsd{0.01} \\

        & 30\%
        & \tsecond{1.87}\tsd{0.01}
        & \tsecond{1.71}\tsd{0.01} \\

        \midrule

        \oursrow \oursname
        & --
        & \tbest{1.80}\tsd{0.03}
        & \tbest{1.65}\tsd{0.02} \\

        \bottomrule
    \end{tabular}
\end{table}

\noindent\textbf{Experimental setup.}\quad
We assess the sensitivity of the face refiner by varying one
hyperparameter at a time, keeping the others fixed to the final configuration:
window length $W{=}32$, inference stride $S{=}4$,
weight $\lambda_{\mathrm{accel}}{=}1$ of $\mathcal L_{\mathrm{accel}}$ in \cref{eq:face-objective}, masking ratio $15\%$, and
augmentation probability $0.5$.
Each variant is trained from scratch with the same schedule
(\cref{sec:supp_face_impl})
and three random seeds, except for inference stride, which requires no
retraining.
We use multiple seeds because the configurations yield closely overlapping results, so that
differences between them must be distinguished from the variability due to random initialization.
Evaluation uses the signer-disjoint test split with synthetic hand--face
occlusions replayed from the held-out portion of $\mathcal T$.
We measure a mean variant of the lip vertex error (LVE, mm), without the
mean subtraction of LVE-ms (\cref{sec:supp_trivis}), \ie, the mean L2 distance between predicted
lip vertices and TEASER predictions on the original unoccluded clips,
using canonical FLAME meshes with fixed identity and head pose.
Errors are averaged over occluded frames and reported before and after
the Savitzky--Golay smoothing of the pipeline.

\noindent\textbf{Results.}\quad
\Cref{tab:supp_sensitivity} shows that the temporal window has the largest effect:
$W{=}8$ increases LVE by $0.33$\,mm, while $W\geq16$ gives similar accuracy,
indicating that about half a second of context suffices to bridge the short
hand--face occlusions of signing videos (median of $3$--$4$ frames).
Overlapping inference is stable for $S\leq16$, whereas non-overlapping windows
($S{=}32$) increase LVE by $0.07$\,mm.
Removing the acceleration term or increasing its weight tenfold raises LVE by
$0.08$ and $0.14$\,mm, while the tested masking ratios have only a minor effect
around the default.
Savitzky--Golay filtering lowers LVE by $0.13$--$0.20$\,mm in all settings except
$\lambda_{\mathrm{accel}}{=}10$ ($0.07$\,mm), whose gap to the default thus widens
to $0.22$\,mm.

\subsubsection{Fusion and Smoothing}
\label{sec:supp_sens_fusion}

\begin{table}[!htb]
    \centering
    \caption{
        \textbf{Sensitivity of the body fit and of the temporal smoothing in the fusion into SMPL-X~\citep{SMPL-X:2019}.}
        TR-V2V and PA-MPVE~\citep{ExPose:2020} (mm) on SGNify~\citep{forte2023reconstructing}.
        One parameter is varied at a time from the \oursname{} setting (tinted row; \cref{sec:supp_fusion}): weights
        $\lambda_{\mathrm{depth}}{=}50$, $\lambda_{\mathrm{prior}}{=}0.2$, and $\lambda_{\beta}{=}0.01$ of
        \cref{eq:body-objective}, $N_{\mathrm{opt}}{=}300$ optimization iterations, and Savitzky--Golay window
        $W_{\mathrm{SG}}{=}9$ frames ($0$: no smoothing).
        Mean $\pm$ bootstrap standard error; best in bold, second best underlined within each parameter.
    }
    \label{tab:supp_sens_fusion}
    \footnotesize
    \setlength{\tabcolsep}{10.5pt}
    \begin{tabular}{l c ccc ccc}
        \toprule
        & & \multicolumn{3}{c}{TR-V2V (mm) $\downarrow$}
        & \multicolumn{3}{c}{PA-MPVE (mm) $\downarrow$} \\
        \cmidrule(lr){3-5} \cmidrule(l){6-8}
        Parameter & Value & Body & Left hand & Right hand
        & Body & Left hand & Right hand \\
        \midrule
        \multirow{2}{*}{$\lambda_{\mathrm{depth}}$}
        & 0 & 46.69\tsd{1.19} & 15.75\tsd{0.88} & \tbest{14.30}\tsd{0.57}
        & 33.48\tsd{1.04} & 11.11\tsd{0.67} & \tbest{10.61}\tsd{0.46} \\
        & 200 & \tsecond{35.04}\tsd{1.12} & \tbest{15.70}\tsd{0.88} & \tsecond{14.34}\tsd{0.56}
        & \tsecond{27.55}\tsd{0.76} & \tbest{11.08}\tsd{0.67} & \tsecond{10.62}\tsd{0.46} \\
        \midrule
        \multirow{2}{*}{$\lambda_{\mathrm{prior}}$}
        & 0 & 40.75\tsd{1.03} & \tbest{15.70}\tsd{0.88} & \tbest{14.33}\tsd{0.57}
        & 32.41\tsd{0.82} & 11.10\tsd{0.68} & \tbest{10.58}\tsd{0.46} \\
        & 0.8 & \tbest{34.55}\tsd{1.13} & 15.75\tsd{0.87} & 14.35\tsd{0.56}
        & \tbest{26.76}\tsd{0.74} & \tbest{11.08}\tsd{0.68} & \tsecond{10.63}\tsd{0.46} \\
        \midrule
        \multirow{2}{*}{$\lambda_{\beta}$}
        & 0.001 & \tbest{34.49}\tsd{1.15} & \tsecond{15.73}\tsd{0.87} & 14.38\tsd{0.56}
        & \tbest{27.06}\tsd{0.78} & \tbest{11.08}\tsd{0.67} & \tbest{10.63}\tsd{0.46} \\
        & 0.04 & 36.22\tsd{1.09} & \tbest{15.69}\tsd{0.88} & \tsecond{14.35}\tsd{0.57}
        & 28.80\tsd{0.75} & 11.10\tsd{0.68} & 10.64\tsd{0.46} \\
        \midrule
        \multirow{2}{*}{$N_{\mathrm{opt}}$}
        & 50 & 36.10\tsd{1.14} & \tbest{15.68}\tsd{0.87} & 14.35\tsd{0.56}
        & 28.94\tsd{0.79} & \tbest{11.09}\tsd{0.67} & 10.65\tsd{0.46} \\
        & 1000 & \tbest{34.63}\tsd{1.13} & \tsecond{15.70}\tsd{0.88} & \tbest{14.34}\tsd{0.56}
        & \tbest{27.25}\tsd{0.76} & \tbest{11.09}\tsd{0.68} & \tbest{10.63}\tsd{0.46} \\
        \midrule
        \multirow{2}{*}{$W_{\mathrm{SG}}$}
        & 0 & \tsecond{34.90}\tsd{1.11} & \tbest{15.68}\tsd{0.88} & \tsecond{14.42}\tsd{0.59}
        & \tsecond{27.48}\tsd{0.75} & \tbest{11.07}\tsd{0.67} & \tbest{10.56}\tsd{0.45} \\
        & 21 & 35.95\tsd{1.05} & 16.17\tsd{0.89} & 15.34\tsd{0.61}
        & 28.60\tsd{0.74} & 11.15\tsd{0.68} & 10.80\tsd{0.47} \\
        \midrule
        \oursrow \oursname & -- & 34.75\tsd{1.12} & 15.71\tsd{0.88} & 14.34\tsd{0.56}
        & 27.33\tsd{0.76} & 11.09\tsd{0.68} & 10.63\tsd{0.46} \\
                \bottomrule
    \end{tabular}
\end{table}
\Cref{tab:supp_sens_fusion} varies one parameter of the body refit and of the temporal smoothing at a
time; $N_{\mathrm{opt}}$ is the number of optimization steps and $W_{\mathrm{SG}}$ the Savitzky--Golay
window ($0$: no smoothing).
The depth and pose-prior terms are essential: removing them raises body TR-V2V from $34.75$ to $46.69$
and $40.75$\,mm, respectively.
Around the defaults the refit is stable: $\lambda_{\mathrm{depth}}{=}200$, $\lambda_{\mathrm{prior}}{=}0.8$,
$\lambda_{\beta}{=}0.001$, and $1{,}000$ steps stay within $0.3$\,mm of the default, well within one
standard error, while stronger shape regularization ($\lambda_{\beta}{=}0.04$) and fewer steps ($50$)
raise body TR-V2V to $36.22$ and $36.10$\,mm.
Hand errors barely change, since the refit keeps the hand poses fixed.
Smoothing has little effect on per-frame accuracy (body TR-V2V $34.90$\,mm without it), as its purpose
is temporal stability; a $21$-frame window, however, over-smooths fast hand motion, raising right-hand
TR-V2V from $14.34$ to $15.34$\,mm and PA-MPVE from $10.63$ to $10.80$\,mm.
Overall, the refit is insensitive to the exact weights as long as the depth and pose-prior terms are
present: they anchor the solution to the initial 3D reconstruction, while the 2D term corrects its
image alignment.

\subsubsection{Hand Refinement}
\label{sec:supp_sens_hand}

\begin{table}[!htb]
    \centering
    \caption{
        \textbf{Sensitivity of hand refinement.}
        Change in hand TR-V2V error, $\Delta$TR-V2V (mm), with respect to \oursname{} without hand refinement
        (negative is better), on blurred frames ($b_t>b_0$) only.
        SGNify~\citep{forte2023reconstructing}: synthetic blur, 3D ground truth; \trivisc: real blur, multi-view
        pseudo-ground truth.
        One parameter is varied at a time from the \oursname{} setting (tinted row): finger tolerance
        $\tau_g{=}20^\circ$ of the handshape consistency (\cref{eq:hand-consistency}; wrist tolerance fixed at
        $30^\circ$) and width $\sigma_t{=}3$ frames of the temporal kernel that averages the sharper neighbors.
        Mean $\pm$ bootstrap standard error; best in bold, second best underlined within each parameter.
    }
    \label{tab:abl_hparams}
    \setlength{\tabcolsep}{3pt}
    \footnotesize
    \begin{tabular}{@{}l cccc@{}}
        \toprule
        & \multicolumn{4}{c}{$\Delta\mathrm{TR\text{-}V2V}$ (mm) $\downarrow$} \\
        \cmidrule(l){2-5}
        & \multicolumn{2}{c}{SGNify~\citep{forte2023reconstructing}}
        & \multicolumn{2}{c}{TriViS~\citep{trivis}} \\
        \cmidrule(lr){2-3}
        \cmidrule(l){4-5}
        & \multicolumn{2}{c}{Blurred ($1/25$\,s)}
        & \multicolumn{2}{c}{Original} \\
        \cmidrule(lr){2-3}
        \cmidrule(l){4-5}
        Setting & Left hand & Right hand & Left hand & Right hand \\
        \midrule

        $\tau_g=30^\circ$
        & \tsecond{-1.46}\tsd{0.34}
        & \tsecond{-1.79}\tsd{0.35}
        & \tsecond{-0.10}\tsd{0.04}
        & \tsecond{-0.16}\tsd{0.04} \\

        $\tau_g=40^\circ$
        & \tbest{-1.49}\tsd{0.35}
        & \tbest{-1.81}\tsd{0.36}
        & -0.04\tsd{0.04}
        & -0.09\tsd{0.04} \\

        \midrule

        $\sigma_t=2$
        & -1.17\tsd{0.30}
        & -1.49\tsd{0.29}
        & \tsecond{-0.13}\tsd{0.03}
        & \tbest{-0.18}\tsd{0.03} \\

        $\sigma_t=5$
        & \tbest{-1.44}\tsd{0.33}
        & \tbest{-1.74}\tsd{0.33}
        & -0.09\tsd{0.03}
        & \tsecond{-0.13}\tsd{0.03} \\

        $\sigma_t=6$
        & \tsecond{-1.43}\tsd{0.34}
        & \tsecond{-1.73}\tsd{0.33}
        & -0.06\tsd{0.04}
        & -0.09\tsd{0.04} \\

        \midrule

        \oursrow \oursname
        & -1.34\tsd{0.33}
        & -1.65\tsd{0.31}
        & \tbest{-0.14}\tsd{0.03}
        & \tbest{-0.18}\tsd{0.03} \\

        \bottomrule
    \end{tabular}
\end{table}

\Cref{tab:abl_hparams} varies the handshape-consistency tolerance $\tau_g$ of the fingers and the temporal width $\sigma_t$
of the pseudo-label kernel.
In practice, $\tau_g$ sets how much a finger may rotate between the anchors before and after a blurred
frame while still being treated as a held handshape ($\gamma_t^g$ drops to $e^{-1}$ at $\phi_t^g=\tau_g$):
a larger $\tau_g$ also corrects frames during slow handshape changes, a smaller one only frames whose
anchors are nearly identical.
$\sigma_t$ sets how far in time the pseudo-label looks: a wider kernel averages anchors over more
frames, which is more robust to a single poor anchor but may mix different handshapes, while a narrower
one relies on the closest sharp frames only.
Both show the same trade-off between synthetic and real blur: larger values let less consistent or more
distant anchors contribute, which increases the gain on blurred SGNify (up to $1.49/1.81$\,mm) but
reduces it on TriViS (down to $0.04/0.09$\,mm).
A narrower kernel ($\sigma_t{=}2$) preserves the TriViS gain but loses part of the SGNify gain.
We set $\tau_g=20^\circ$ and $\sigma_t=3$ as a compromise between the two settings: they give the largest gain
on real blur (TriViS) while retaining about $90\%$ of the best synthetic-blur improvement (SGNify).
All tested values improve blurred SGNify and none increases the TriViS error, so the refinement is not sensitive
to the exact choice.

\subsection{Runtime and Computational Cost}
\label{sec:supp_runtime}

\input{tables/runtime_cost}
\Cref{tab:computational-cost} breaks down the per-frame runtime and peak GPU memory of each pipeline, measured on the same machine (one A100 GPU, 8 CPU cores).
For all four pipelines, we report non-marginal runtimes: each step is timed on the same $52$-frame clip and its total time is divided by the number of frames, so that fixed per-clip costs, such as model loading, are included.
\ourmethod runs at $6.13$\,s per frame.
The face branch (TEASER with the face refiner) takes $2.62$\,s and the per-frame estimators (GVHMR, Sapiens2, and WiLoR) another $2.62$\,s together; the two fits take $0.51$\,s, and preprocessing, detection, occlusion scoring, and blur scoring the remaining $0.38$\,s.
Without the face branch, \ie, with a single fit, the runtime drops to $3.26$\,s per frame.
The peak memory of \ourmethod ($11.3$\,GB), set by Sapiens2 and WiLoR, fits on a single $16$\,GB GPU.
\sokestar is faster ($2.39$\,s per frame, mostly \osxc and WiLoR) but less accurate (\cref{tab:pose-reconstruction}).
The sign-language-specific optimizers are considerably slower: DexAvatar~\citep{Kundu_2026_WACV} takes $28.1$\,s per frame, mostly in SMPLify-X optimization, with a peak of $54.7$\,GB from SMPLer-X-H32~\citep{cai2023smplerx}, and SGNify takes $65.8$\,s per frame, of which $45.3$\,s is its sign-specific fitting and $19.1$\,s the per-frame SMPLify-X hand initialization.
Extrapolated to the roughly $3$M frames of the \phoenix and \csl videos, \ourmethod requires around $5.1$K GPU-h, compared to an estimated $55$K and $23$K GPU-h for SGNify and DexAvatar, making the latter two impractical for training downstream models on the full corpora.
Since fixed per-clip costs weigh less on longer clips, these estimates are upper bounds for all four pipelines.

\newsavebox{\occbox}
\newcommand{\occlusionexample}[1]{%
    \sbox{\occbox}{\includegraphics[width=0.62\linewidth]{#1}}%
    \begin{minipage}[c][\ht\occbox][c]{0.035\linewidth}
        \centering\scriptsize\bfseries
        \parbox[c][0.333\ht\occbox][c]{\linewidth}{\centering (a)}
        \parbox[c][0.333\ht\occbox][c]{\linewidth}{\centering (b)}
        \parbox[c][0.333\ht\occbox][c]{\linewidth}{\centering (c)}
    \end{minipage}%
    \hspace{4pt}%
    \begin{minipage}[c]{\wd\occbox}\usebox{\occbox}\end{minipage}%
}

\clearpage
\section{Qualitative Results}
\label{sec:supp_qualitative}
This section shows qualitative results for the face refiner under hand--face occlusions
(\cref{sec:supp_qual_instability}), the synthetic motion blur used for evaluation (\cref{sec:supp_qual_blur}),
hand refinement under motion blur (\cref{sec:supp_qual_hand_refinement}), additional comparisons with \soke
(\cref{sec:supp_qual_comparisons}), and failure cases (\cref{sec:supp_failure_cases}).

\begin{figure}[!h]
    \centering
    \occlusionexample{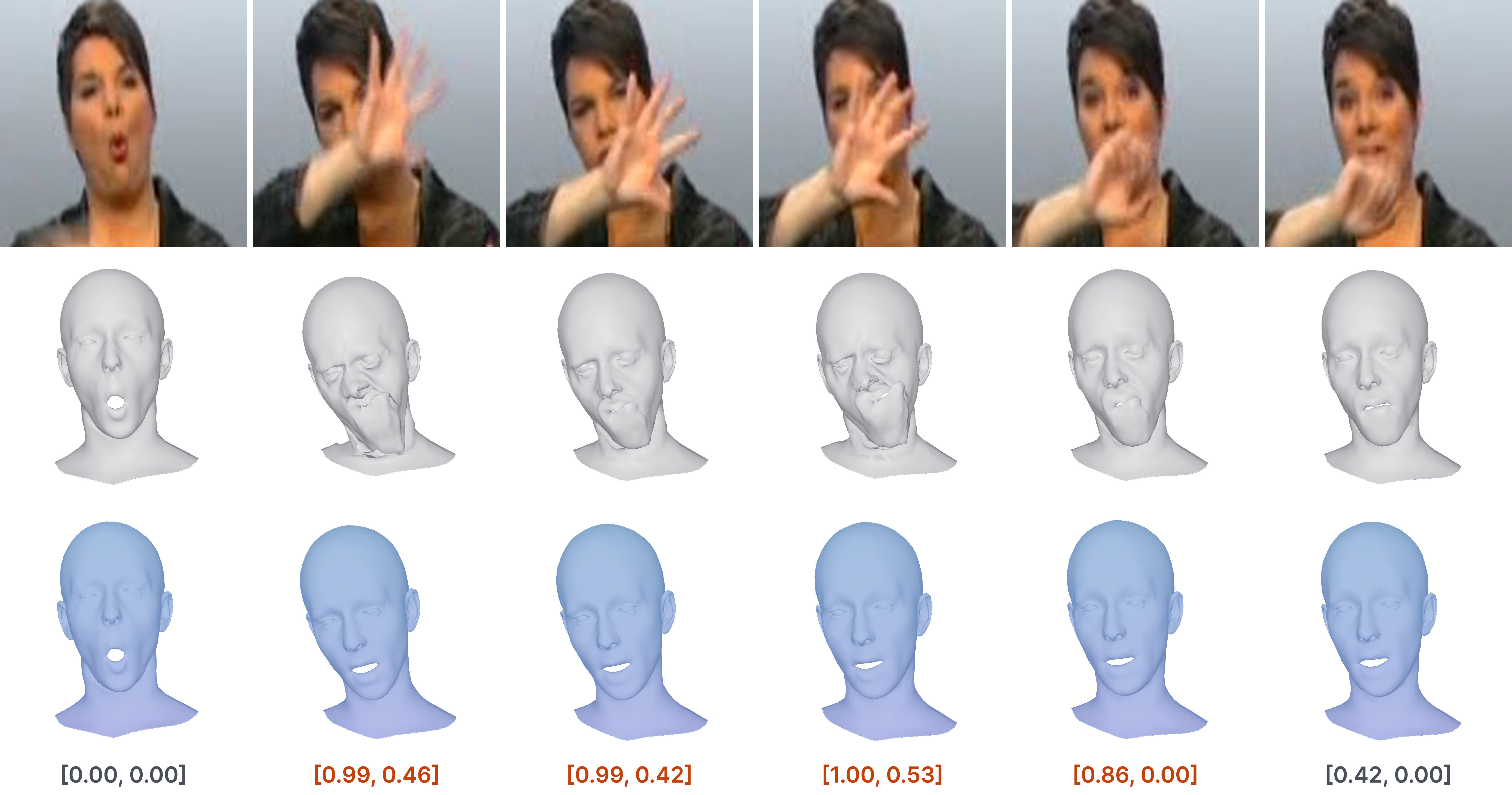}

    \par\vspace{6pt}
    \occlusionexample{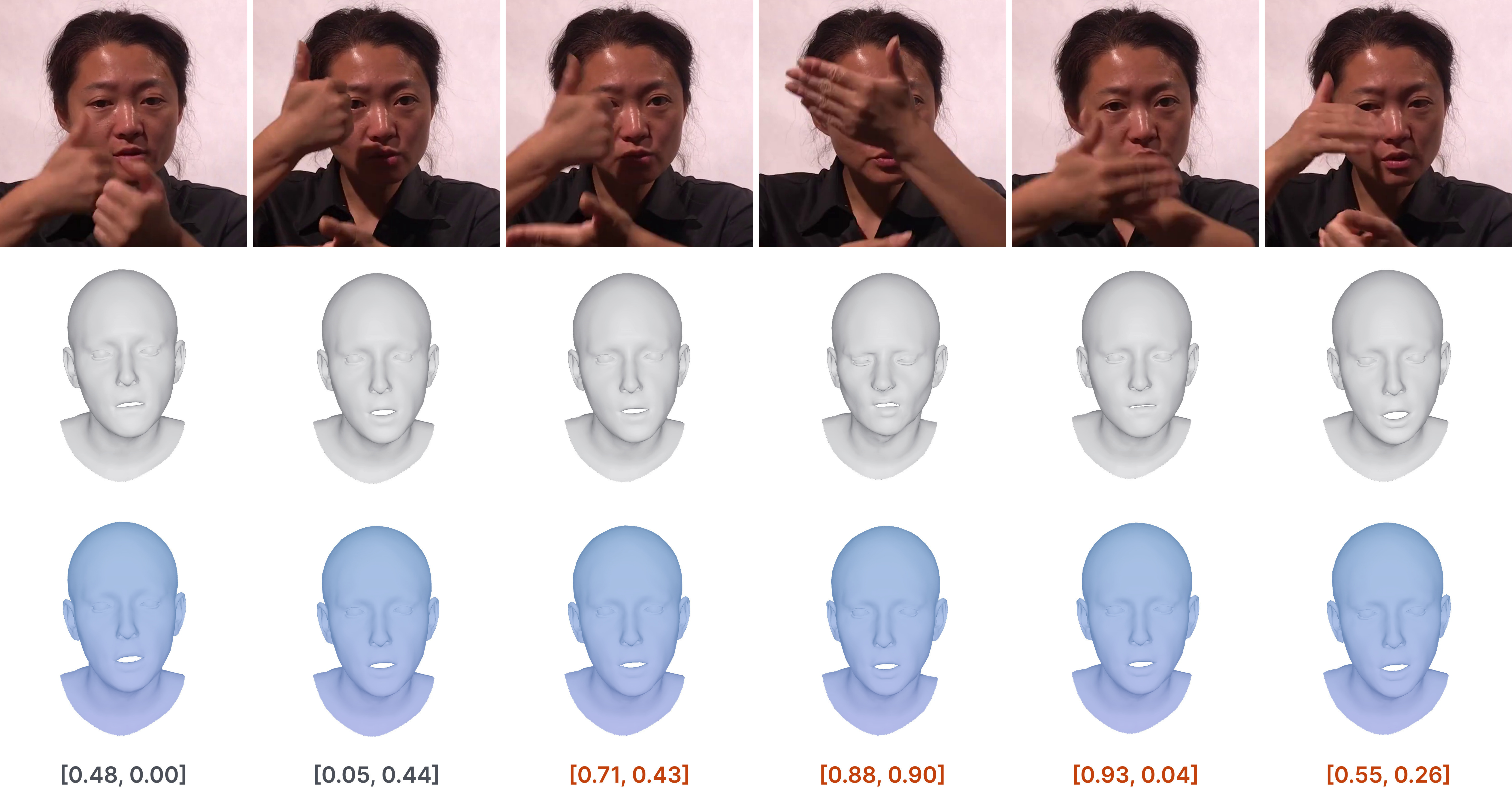}

    \par\vspace{6pt}
    \occlusionexample{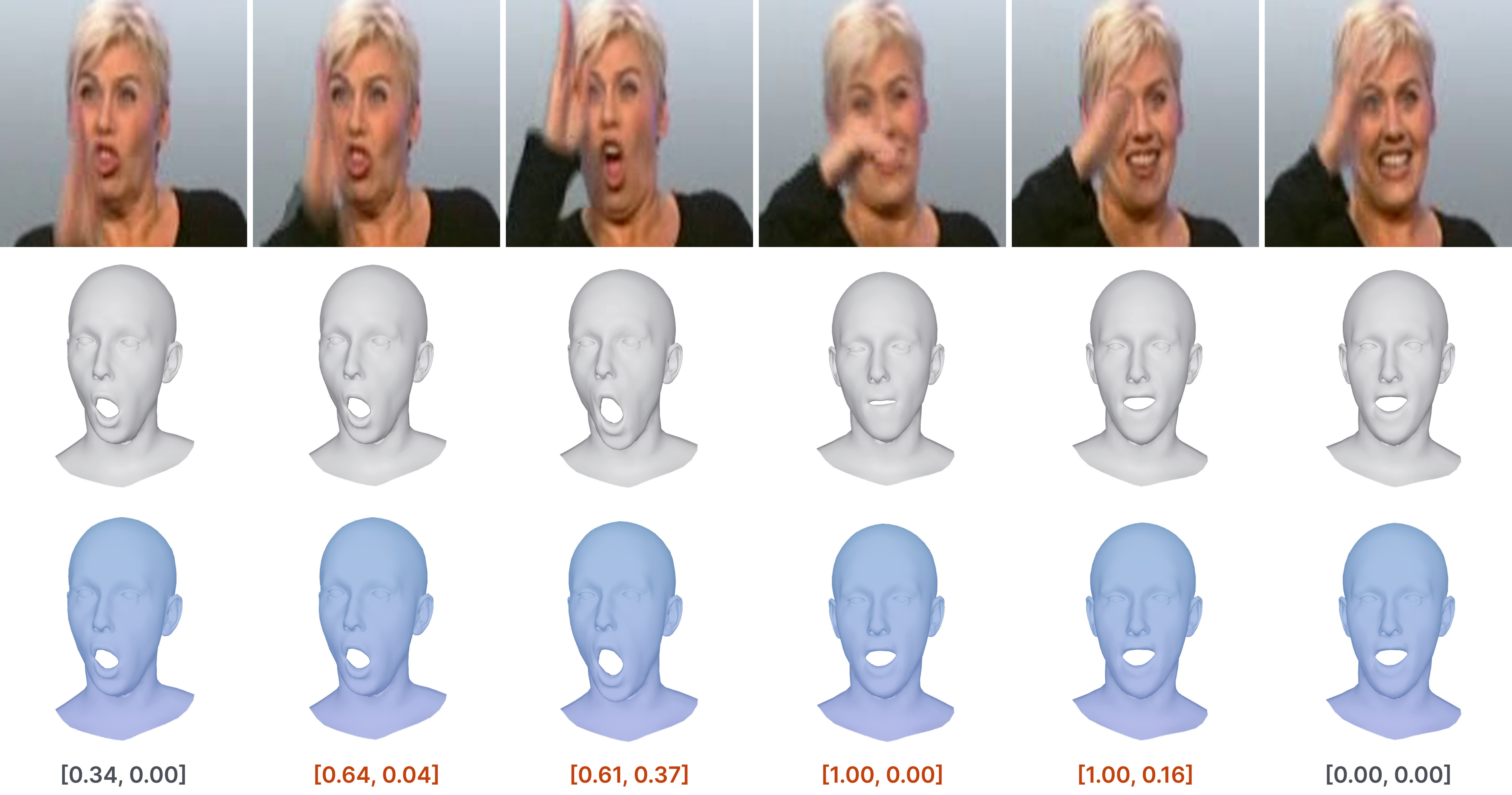}

    \caption{\textbf{Facial motion under hand--face occlusions.}
    Three sequences from \phoenixc (top, bottom) and \cslc (middle).
    (a)~Input frames.
    (b)~Per-frame estimates of the frozen frame-based face regressor (TEASER~\citep{liu2025teaser}, gray).
    (c)~Output of the face refiner of \ourmethod (blue).
    Below each column: occlusion score $\mathbf{c}_t=(c_t^{\texttt{lips}},c_t^{\texttt{eyes}})$, the fractions of the
    lips and of the eyes covered by the hands; red marks occluded frames.
    Where a hand covers the mouth, the per-frame estimate is distorted (top, middle) or closes the mouth (bottom);
    the refiner recovers a face consistent with the neighboring visible frames.
    The articulation under the hand is not observable: the examples show plausibility and temporal consistency, not
    accuracy.}
    \label{fig:supp_occlusion_qualitative}
\end{figure}

\subsection{Facial Motion under Hand–Face Occlusions}
\label{sec:supp_qual_instability}
\Cref{fig:supp_occlusion_qualitative} compares frame-based TEASER~\citep{liu2025teaser} estimates
with our temporally refined motion. In the top sequence, lip and eye occlusion
scores approach one in the central frames, indicating severe occlusion of both
regions. In these frames, the frame-based regressor becomes unstable and produces
asymmetric mouth and cheek deformations. Our face refiner uses
surrounding visible evidence to recover a plausible, temporally consistent
face.
The middle sequence follows the same pattern: occlusion is severe, but the
deformation of the frame-based regressor is less pronounced. Temporal refinement nevertheless
removes the occlusion-induced distortions and preserves a coherent estimate.
In the bottom sequence, the occlusion is concentrated around the mouth while
the eyes remain visible. The frame-based regressor predicts a nearly closed
mouth, although visible evidence and neighboring unoccluded frames indicate an
open-mouth articulation. The face refiner restores the opening, making the
reconstruction more consistent with the sequence. Since hidden articulation is
not observable, these examples assess plausibility and temporal consistency,
not per-frame ground-truth accuracy.

\subsection{Synthetic Motion Blur}
\label{sec:supp_qual_blur}

\begin{figure}[!htb]
    \centering
    \newsavebox{\blurbox}
    \sbox{\blurbox}{\includegraphics[width=0.25\linewidth]{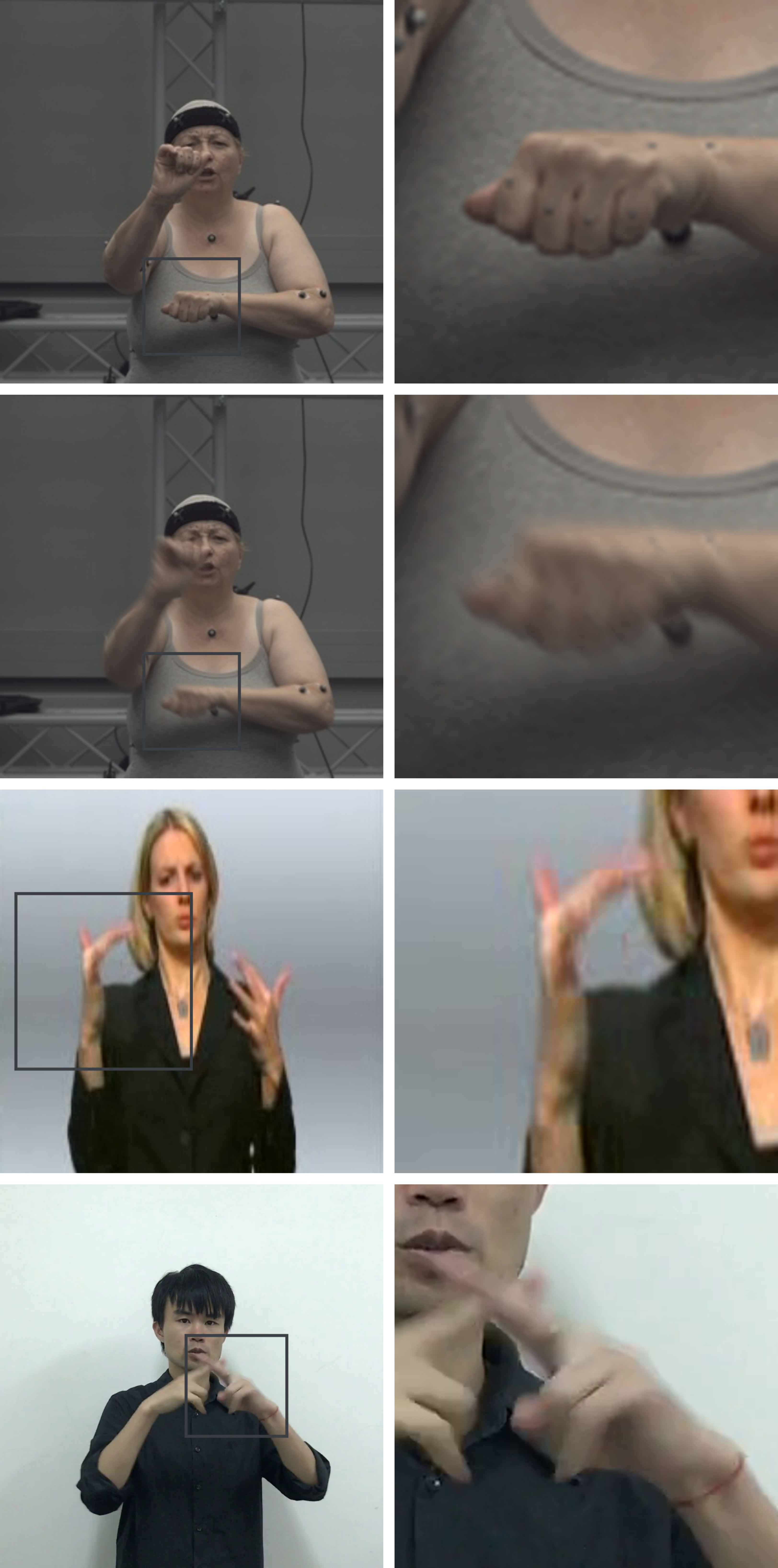}}%
    \raisebox{30pt}{%
        \begin{minipage}[c][\dimexpr\ht\blurbox+\dp\blurbox\relax][c]{0.03\linewidth}
            \centering\scriptsize\bfseries
            \vfill (a)\par\vfill (b)\par\vfill (c)\par\vfill (d)\par\vfill
        \end{minipage}%
    }%
    \hspace{0.01\linewidth}%
    \begin{minipage}[c]{0.80\linewidth}
        \centering
        \begin{minipage}[t]{0.32\linewidth}
            \centering
            \textbf{\small Blur: Mild}\par\vspace{3pt}
            \includegraphics[width=\linewidth]{figures/c3_blur_mild_sgnify_vs_real.pdf}
        \end{minipage}%
        \hfill
        \begin{minipage}[t]{0.32\linewidth}
            \centering
            \textbf{\small Blur: Moderate}\par\vspace{3pt}
            \includegraphics[width=\linewidth]{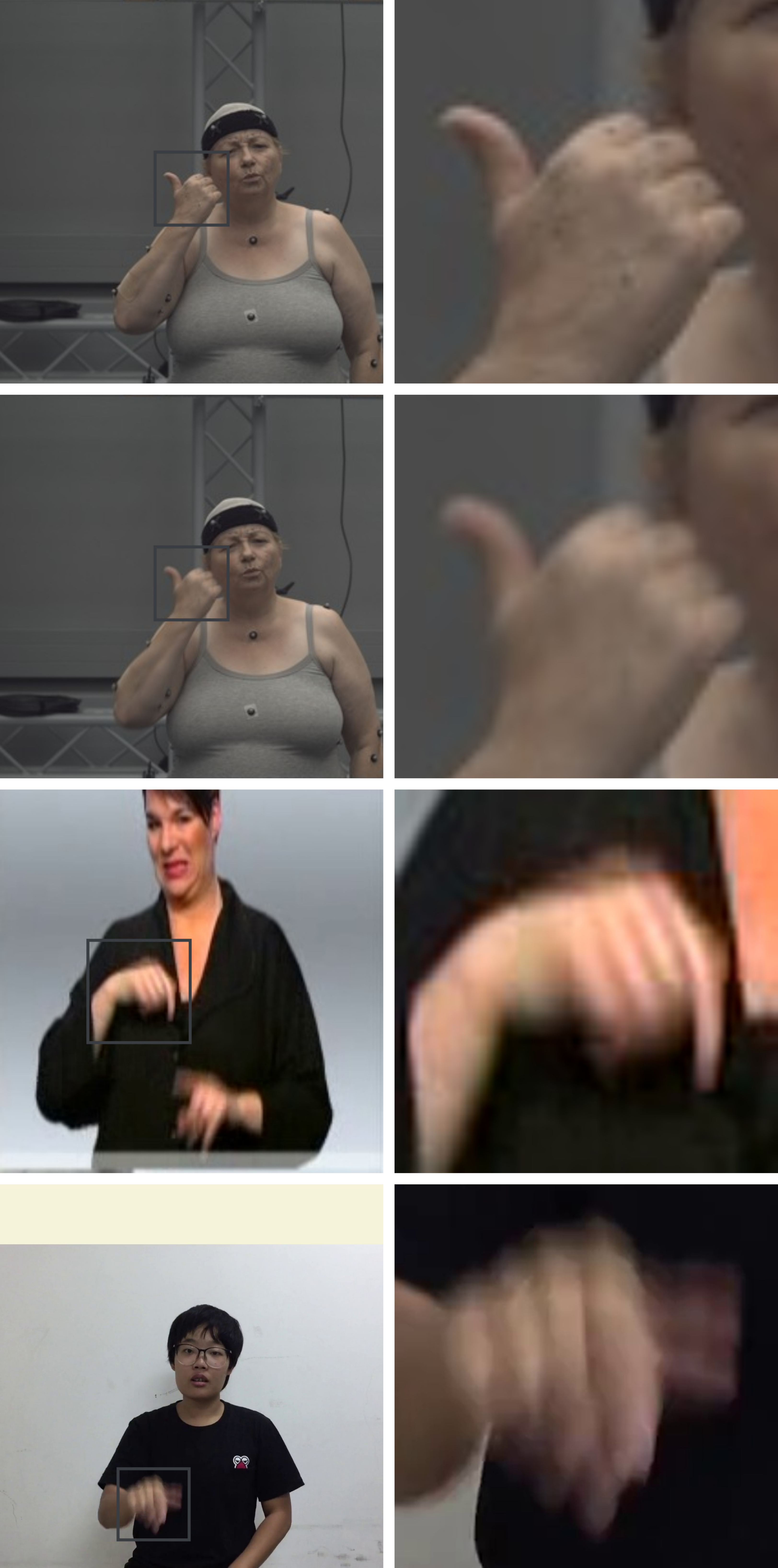}
        \end{minipage}%
        \hfill
        \begin{minipage}[t]{0.32\linewidth}
            \centering
            \textbf{\small Blur: Severe}\par\vspace{3pt}
            \includegraphics[width=\linewidth]{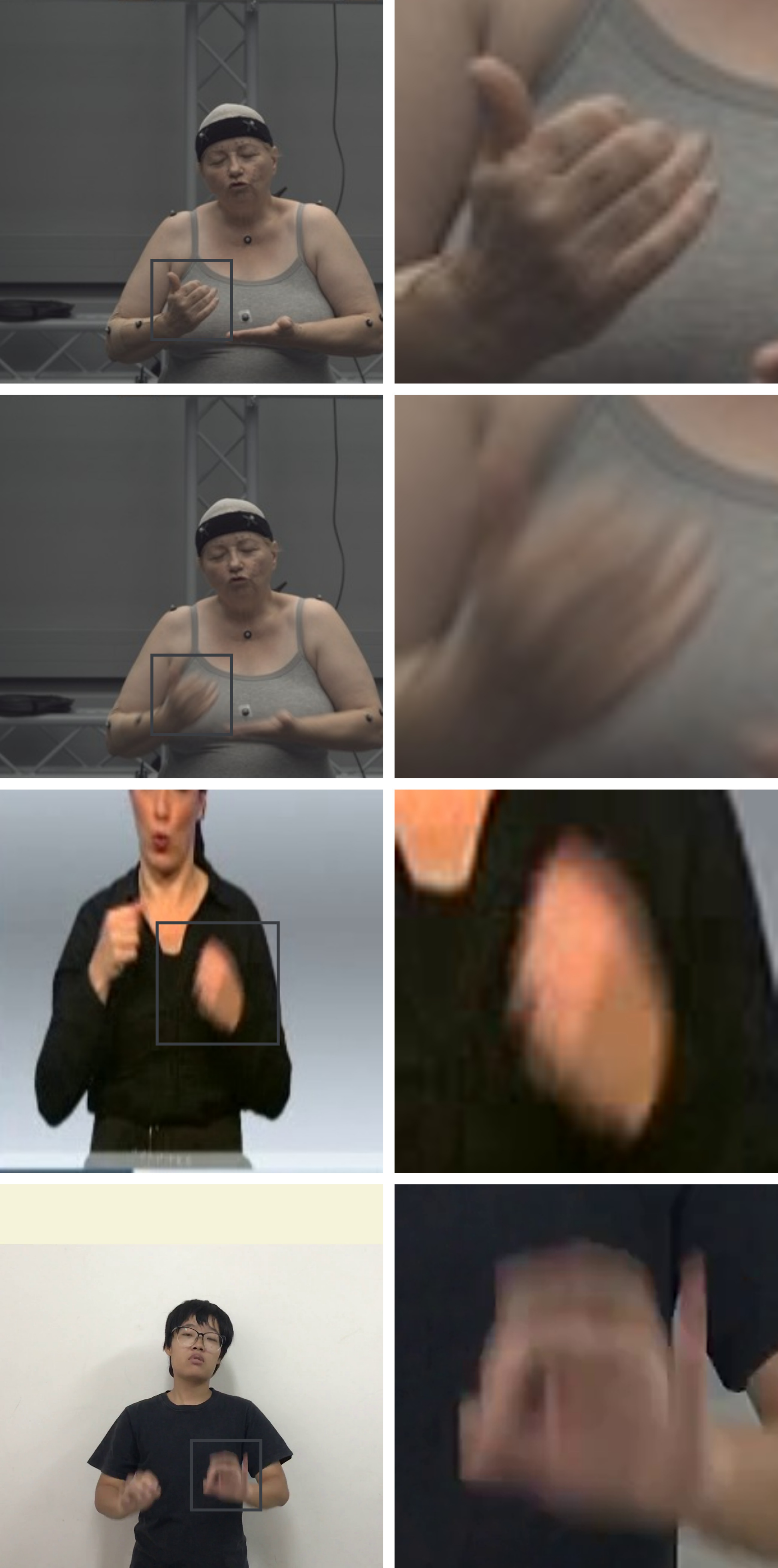}
        \end{minipage}
    \end{minipage}

    \caption{\textbf{Synthetic and real motion blur.}
    Each pair shows a frame and its hand crop (box in the frame); columns: mild, moderate, and severe blur.
    (a)~Original SGNify~\citep{forte2023reconstructing} frames.
    (b)~The same frames with synthetic blur at an exposure time of $1/25$\,s (\cref{sec:supp_blur_synth}).
    (c,\,d)~Real blur in \phoenixc and \cslc, selected to have a blur score $b_t$ comparable to that of the synthetic
    crop in the same column.
    In synthetic and real crops alike, stronger blur progressively removes the finger boundaries.}
    \label{fig:supp_blur_comparison}
\end{figure}
\Cref{fig:supp_blur_comparison} compares synthetically blurred SGNify~\citep{forte2023reconstructing} crops
with real blurred crops from \phoenixc and \cslc at matched mild, moderate, and severe
blur scores. Across the three columns, increasing blur progressively removes
finger boundaries and fine handshape details in both synthetic and real crops. This supports the use of
synthetic blur for controlled evaluation with 3D ground truth, while not
implying identical image formation; real videos also contain compression,
noise, and other camera artifacts. The protocol is in
\cref{sec:supp_blur_synth}.

\subsection{Hand Pose under Motion Blur}
\label{sec:supp_qual_hand_refinement}

\begin{figure}[!htb]
    \centering
    \begin{minipage}{0.5\linewidth}
    \centering
    {\scriptsize
    \makebox[\linewidth]{%
        \makebox[0.25\linewidth][c]{\textbf{Input frame}}%
        \makebox[0.25\linewidth][c]{\textbf{Input crop}}%
        \makebox[0.25\linewidth][c]{\textbf{\ourmethod w/o HR}}%
        \makebox[0.25\linewidth][c]{\textbf{\ourmethod}}%
    }}
    \vspace{-3pt}

    \includegraphics[width=\linewidth]{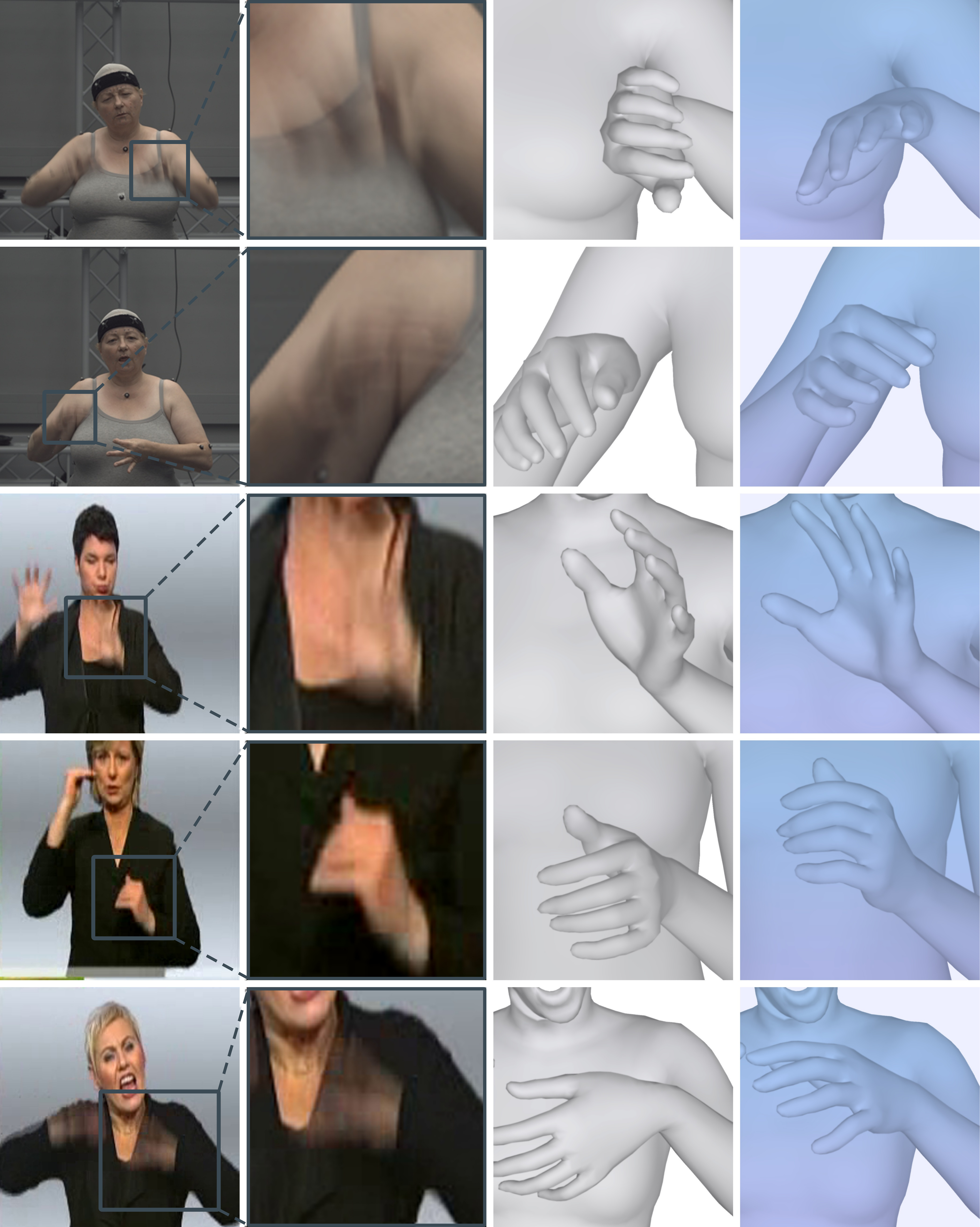}
    \end{minipage}
    \caption{\textbf{Hand refinement under motion blur.}
    Rows 1--2: SGNify~\citep{forte2023reconstructing} with synthetic blur ($1/25$\,s); rows 3--5: \phoenixc with real
    blur.
    Columns: input frame, hand crop, \ourmethod without hand refinement (w/o HR, gray), and the complete \ourmethod
    (blue).
    The refinement corrects the finger articulation, the wrist orientation, or both.}
    \label{fig:supp_hand_refinement_blur}
\end{figure}
\Cref{fig:supp_hand_refinement_blur} isolates refinement on synthetic and
real motion blur. In the top example, without refinement the hand faces unnaturally
outward; \ourmethod recovers a more plausible pose consistent with the RGB
crop. In the third example, refinement mainly corrects finger articulation
while preserving the wrist orientation. In the fourth example, it also adjusts the
wrist orientation to better match the input. These examples illustrate how refinement adapts to different sources of pose estimation error rather than applying a uniform correction. Thus, the module corrects local
finger pose or wrist orientation according to evidence from sharper
neighboring frames, while the consistency gate limits transfer when those
neighboring handshapes disagree.

\subsection{Additional Comparisons with SOKE}
\label{sec:supp_qual_comparisons}

\begin{figure}[!htb]
    \centering
    \begin{subfigure}[b]{0.42\linewidth}
        \centering
        {\scriptsize
        \makebox[\linewidth]{%
            \makebox[0.25\linewidth][c]{\hspace{1pt}\textbf{Input frame}}%
            \makebox[0.25\linewidth][c]{\hspace{2pt}\textbf{Input crop}}%
            \makebox[0.25\linewidth][c]{\hspace{7pt}\textbf{\sokec}}%
            \makebox[0.25\linewidth][c]{\hspace{2pt}\textbf{\ourmethod}}%
        }}
        \vspace{-5pt}

        \includegraphics[width=\linewidth]{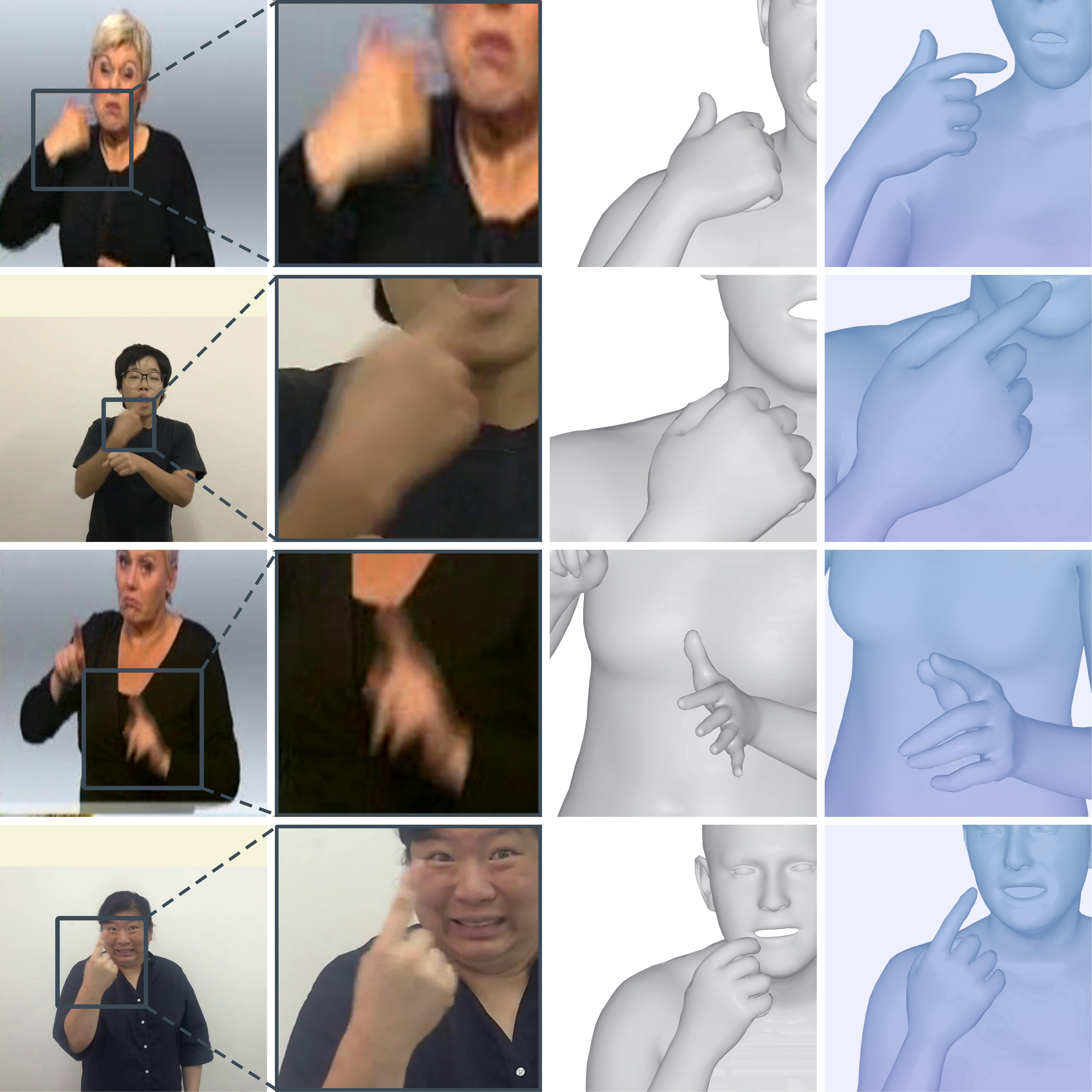}
        \caption{Hands under motion blur.}
        \label{fig:supp_qualitatives-hands}
    \end{subfigure}
    \hfill
    \begin{subfigure}[b]{0.525\linewidth}
        \centering
        {\scriptsize
        \makebox[\linewidth]{%
            \makebox[0.20\linewidth][c]{\hspace{2pt}\textbf{Input frame}}%
            \makebox[0.20\linewidth][c]{\hspace{4pt}\textbf{Visible}}%
            \makebox[0.20\linewidth][c]{\hspace{5pt}\textbf{Occluded}}%
            \makebox[0.20\linewidth][c]{\hspace{4pt}\textbf{\sokec}}%
            \makebox[0.20\linewidth][c]{\hspace{2pt}\textbf{\ourmethod}}%
        }}
        \vspace{-5pt}

        \includegraphics[width=\linewidth]{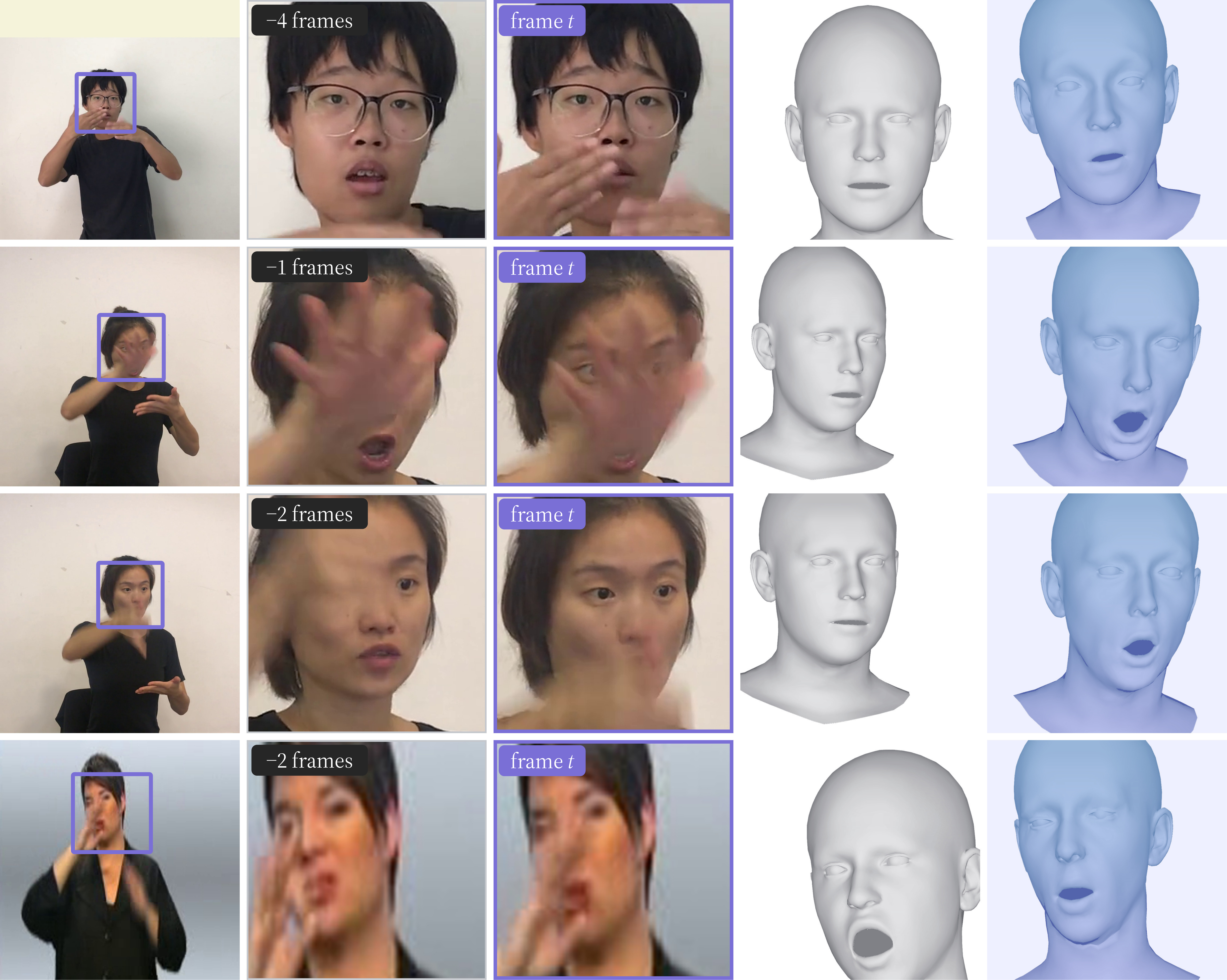}
        \caption{Face under hand--face occlusion.}
        \label{fig:supp_qualitatives-face}
    \end{subfigure}

    \caption{\textbf{Additional qualitative comparisons with SOKE.}
    Released SOKE poses~\citep{zuo2025signs} (gray) and \ourmethod (blue) on \cslc and \phoenixc.
    (a)~Hands under motion blur: input frame, blurred hand crop, and the two reconstructions.
    (b)~Face under hand--face occlusion: input frame, face crop of an earlier frame with the face visible (temporal
    offset in the label), occluded face crop at frame $t$, and the two reconstructions at $t$.
    The earlier frame shows the mouth shape around the occlusion; it is not ground truth for frame $t$.}
    \label{fig:supp_qualitatives}
\end{figure}
\Cref{fig:supp_qualitatives} compares \ourmethod with the released
\sokec poses on \csl and \phoenix. In the hand comparison
in \cref{fig:supp_qualitatives-hands}, \soke recovers an incorrect hand
orientation and finger configuration in the first row, whereas \ourmethod
reconstructs the pointing configuration suggested by the input. In the
second row, \soke places a closed hand below the chin; \ourmethod recovers the
extended fingers and their contact with the face. In the third row,
\ourmethod preserves the compact, horizontal configuration visible in the
blurred crop, while \soke predicts an open, splayed hand. In the fourth row,
\ourmethod places the extended index finger closer to the observed contact
point on the cheek.

\Cref{fig:supp_qualitatives-face} shows each occluded face together with
an earlier visible frame of the same signer. In the first three \csl
examples, \soke predicts too little mouth opening relative to the preceding
visible frames. Using this temporal context, \ourmethod recovers wider,
rounded mouth shapes consistent with the sequence. In the bottom \phoenix
example, \soke produces an excessively large jaw opening, whereas \ourmethod
yields a more moderate rounded mouth that better agrees with the earlier
frame. These earlier frames provide temporal evidence rather than
ground-truth articulation for the occluded frames.

\subsection{Failure Cases}
\label{sec:supp_failure_cases}
Both refinements need reliable neighboring frames. When a hand covers the
mouth for longer than the window $W$, or blur persists over a whole
handshape, the hidden mouthing or handshape is not recovered and the
initial estimate is kept.

%% file: tables/jitter_analysis.tex
\begin{table}[!htb]
    \centering
    \caption{
        \textbf{Temporal jitter of facial motion around hand--face occlusions.}
        Jerk ratio $R_{p,m}^{\,s}$ of the expression and jaw pose parameters on \cslc and \phoenixc: median jerk
        (magnitude of the third temporal derivative) divided by that of \emph{Per-frame + SG} on the clean frames,
        \ie, all remaining frames, of the same split and parameter group.
        Occ.: frames of hand--face occlusion episodes; Bnd.: the five frames before and after each episode.
        A ratio of $1$ matches unoccluded signing after Savitzky--Golay filtering; higher values indicate more
        jitter, values below $1$ smoother motion than in unoccluded frames.
        \emph{Per-frame}: frame-based face regressor; \emph{Per-frame + SG}: followed by the Savitzky--Golay filter
        of the pipeline; \emph{Interpolation}: cubic splines across each occlusion episode; \oursname{}: tinted rows.
    }
    \label{tab:occlusion-correction}
    \setlength{\tabcolsep}{6pt}
    \small
    \begin{tabular}{@{}l *{8}{c}@{}}
        \toprule
        & \multicolumn{4}{c}{Expression}
        & \multicolumn{4}{c}{Jaw pose} \\
        \cmidrule(lr){2-5}
        \cmidrule(l){6-9}
        & \multicolumn{2}{c}{Train}
        & \multicolumn{2}{c}{Test}
        & \multicolumn{2}{c}{Train}
        & \multicolumn{2}{c}{Test} \\
        \cmidrule(lr){2-3}
        \cmidrule(lr){4-5}
        \cmidrule(lr){6-7}
        \cmidrule(l){8-9}
        Method
        & Bnd. & Occ. & Bnd. & Occ.
        & Bnd. & Occ. & Bnd. & Occ. \\
        \midrule
        \tabgroup{9}{\cslc} \\
        Per-frame
        & 13.95 & 28.86 & 14.05 & 28.64
        & 15.11 & 33.54 & 15.07 & 32.80 \\
        Per-frame + SG
        & 3.13 & 2.94 & 3.11 & 2.95
        & 3.56 & 3.40 & 3.51 & 3.36 \\
        Interpolation
        & 2.66 & 0.50 & 2.64 & 0.50
        & 3.03 & 0.59 & 3.01 & 0.59 \\
        \oursrow
        \oursname
        & 1.22 & 1.19 & 1.22 & 1.19
        & 1.38 & 1.35 & 1.38 & 1.37 \\
        \midrule
        \tabgroup{9}{\phoenixc} \\
        Per-frame
        & 8.49 & 15.72 & 8.62 & 16.47
        & 8.24 & 14.58 & 8.38 & 15.33 \\
        Per-frame + SG
        & 1.86 & 1.85 & 1.96 & 1.87
        & 1.83 & 1.83 & 1.92 & 1.87 \\
        Interpolation
        & 1.56 & 0.44 & 1.64 & 0.45
        & 1.61 & 0.48 & 1.69 & 0.51 \\
        \oursrow
        \oursname
        & 1.08 & 1.04 & 1.14 & 1.11
        & 0.96 & 0.94 & 1.01 & 0.99 \\
        \bottomrule
    \end{tabular}
\end{table}

%% file: tables/translation_dev.tex
\begin{table}[!htb]
    \centering
    \caption{
        \textbf{Continuous sign language translation (SLT), dev splits.}
        Each translation model (group header) is trained from scratch on the 3D motion of every pose source, so
        rows within a group differ only in the input motion; \sokec: released poses.
        Scores are comparable within a model, not with published results obtained from RGB input or with
        pretraining.
        Mean $\pm$ bootstrap standard error; best in bold, second best underlined within each model.
        Test splits: \cref{tab:translation}.
    }
    \label{tab:translation-dev}
    \setlength{\tabcolsep}{4pt}
    \footnotesize
    \begin{tabular}{@{}l cccc @{\hspace{12pt}} cccc@{}}
        \toprule
        & \multicolumn{4}{c}{\phoenixc, dev} & \multicolumn{4}{c}{\cslc, dev} \\
        \cmidrule(lr){2-5} \cmidrule(l){6-9}
        Pose source & BLEU-1$\uparrow$ & BLEU-4$\uparrow$ & ROUGE$\uparrow$ & WER$\downarrow$ & BLEU-1$\uparrow$ & BLEU-4$\uparrow$ & ROUGE$\uparrow$ & WER$\downarrow$ \\
        \midrule
        \tabgroup{9}{\mskac} \\
        \hspace{0.6em}\smplestxc & 42.84\tsd{0.95} & 16.80\tsd{0.94} & 42.23\tsd{1.06} & 78.92\tsd{2.76} & 27.35\tsd{0.57} & 8.32\tsd{0.44} & 27.32\tsd{0.59} & 95.04\tsd{1.88} \\
        \hspace{0.6em}\osxc & 46.16\tsd{1.05} & 19.66\tsd{1.06} & 44.78\tsd{1.10} & 74.12\tsd{2.78} & 31.32\tsd{0.62} & 10.31\tsd{0.50} & 31.27\tsd{0.64} & 89.52\tsd{1.82} \\
        \hspace{0.6em}\sokec & \tbest{49.06}\tsd{1.01} & \tbest{22.36}\tsd{1.12} & \tsecond{47.18}\tsd{1.10} & \tbest{69.64}\tsd{2.65} & \tbest{38.12}\tsd{0.68} & \tbest{14.03}\tsd{0.56} & \tbest{37.02}\tsd{0.65} & \tbest{81.39}\tsd{1.74} \\
        \oursrow \hspace{0.6em}\oursname & \tsecond{48.29}\tsd{1.06} & \tsecond{22.25}\tsd{1.15} & \tbest{47.76}\tsd{1.12} & \tsecond{71.30}\tsd{2.85} & \tsecond{36.16}\tsd{0.66} & \tsecond{13.04}\tsd{0.53} & \tsecond{35.64}\tsd{0.66} & \tsecond{84.30}\tsd{1.83} \\
        \addlinespace[3pt]
        \tabgroup{9}{\unisignc} \\
        \hspace{0.6em}\smplestxc & 35.00\tsd{1.85} & 12.83\tsd{1.68} & 30.82\tsd{2.24} & 80.17\tsd{2.25} & 13.64\tsd{0.25} & 0.69\tsd{0.13} & 13.89\tsd{0.24} & 109.96\tsd{0.78} \\
        \hspace{0.6em}\osxc & 21.32\tsd{1.41} & 5.91\tsd{1.31} & 15.17\tsd{1.74} & 90.94\tsd{1.63} & 14.62\tsd{0.26} & 1.17\tsd{0.16} & 15.61\tsd{0.28} & 115.36\tsd{1.04} \\
        \hspace{0.6em}\sokec & \tsecond{45.73}\tsd{1.99} & \tsecond{20.78}\tsd{2.11} & \tsecond{42.28}\tsd{2.38} & \tsecond{69.55}\tsd{2.45} & \tsecond{36.82}\tsd{1.22} & \tsecond{12.95}\tsd{1.09} & \tsecond{38.20}\tsd{1.25} & \tsecond{80.40}\tsd{1.44} \\
        \oursrow \hspace{0.6em}\oursname & \tbest{46.73}\tsd{2.06} & \tbest{22.76}\tsd{2.25} & \tbest{44.44}\tsd{2.47} & \tbest{67.07}\tsd{2.42} & \tbest{38.22}\tsd{1.24} & \tbest{13.92}\tsd{1.08} & \tbest{39.27}\tsd{1.26} & \tbest{79.09}\tsd{1.43} \\
        \addlinespace[3pt]
        \tabgroup{9}{\cvsltc} \\
        \hspace{0.6em}\smplestxc & 41.23\tsd{0.94} & 16.26\tsd{0.93} & 41.50\tsd{1.03} & 72.37\tsd{2.17} & 26.35\tsd{0.50} & 6.50\tsd{0.40} & 26.28\tsd{0.50} & 87.02\tsd{1.14} \\
        \hspace{0.6em}\osxc & 41.37\tsd{0.93} & 17.10\tsd{0.93} & 43.50\tsd{1.01} & 68.89\tsd{1.97} & 27.93\tsd{0.52} & 7.21\tsd{0.41} & 27.96\tsd{0.54} & 85.70\tsd{1.17} \\
        \hspace{0.6em}\sokec & \tsecond{43.00}\tsd{1.00} & \tsecond{18.70}\tsd{1.02} & \tsecond{44.84}\tsd{1.05} & \tsecond{67.16}\tsd{2.10} & \tsecond{47.84}\tsd{0.63} & \tsecond{20.57}\tsd{0.62} & \tsecond{47.64}\tsd{0.63} & \tsecond{66.94}\tsd{1.40} \\
        \oursrow \hspace{0.6em}\oursname & \tbest{46.97}\tsd{1.01} & \tbest{21.59}\tsd{1.11} & \tbest{48.33}\tsd{1.09} & \tbest{63.85}\tsd{2.20} & \tbest{48.50}\tsd{0.63} & \tbest{21.37}\tsd{0.64} & \tbest{48.46}\tsd{0.63} & \tbest{66.45}\tsd{1.46} \\
        \bottomrule
    \end{tabular}
\end{table}

%% file: tables/ablation_face_lve.tex
\begin{table}[!htb]
    \centering
    \caption{
        \textbf{Ablation of the temporal face residual model: lips.}
        Lip vertex error LVE-ms (mm): maximum error over the lip vertices after subtracting each vertex's temporal
        mean, on \trivisc (frontal view) against the multi-view pseudo-ground truth.
        Columns: frames with low ($c_t^{\texttt{lips}}\leq0.3$) or severe ($c_t^{\texttt{lips}}>0.3$) occlusion,
        where $c_t^{\texttt{lips}}$ is the fraction of the lips covered by a hand (share of frames in parentheses),
        and all frames.
        \emph{Per-frame}: frame-based face regressor; \emph{Per-frame + SG}: followed by the Savitzky--Golay filter
        of the pipeline; \emph{Interpolation}: linear interpolation of the facial parameters across each
        severe-occlusion episode.
        Best in bold, second best underlined.
    }
    \label{tab:ablation-lve}
    \footnotesize
    \setlength{\tabcolsep}{3pt}
    \begin{tabularx}{0.6\linewidth}{l *{3}{>{\centering\arraybackslash}X}}
        \toprule
        & \multicolumn{3}{c}{LVE-ms (mm) $\downarrow$} \\
        \cmidrule(l){2-4}
        Method & Low \scriptsize(92.8\%) & Severe \scriptsize(7.2\%) & All \\
        \midrule
        Per-frame     & 3.74 & 10.34 & 4.21 \\
        Per-frame + SG & \tsecond{3.65} & 8.64 & 4.01 \\
        Interpolation & 3.68 & \tsecond{6.25} & \tsecond{3.87} \\
        \midrule
        \oursrow \oursname & \tbest{3.52} & \tbest{5.30} & \tbest{3.65} \\
        \bottomrule
    \end{tabularx}
\end{table}

%% file: tables/ablation_face_fve.tex
\begin{table}[!htb]
    \centering
    \caption{
        \textbf{Ablation of the temporal face residual model: whole face.}
        Face vertex error FVE-ms (mm): LVE-ms (\cref{tab:ablation-lve}) computed over all the face vertices (scalp,
        neck, ears, and eyeballs excluded), on \trivisc (frontal view) against the multi-view pseudo-ground truth.
        Columns: frames with low ($c_t^{\texttt{lips}}\leq0.3$) or severe ($c_t^{\texttt{lips}}>0.3$) occlusion,
        where $c_t^{\texttt{lips}}$ is the fraction of the lips covered by a hand (share of frames in parentheses),
        and all frames.
        \emph{Per-frame}: frame-based face regressor; \emph{Per-frame + SG}: followed by the Savitzky--Golay filter
        of the pipeline; \emph{Interpolation}: linear interpolation of the facial parameters across each
        severe-occlusion episode.
        Best in bold, second best underlined.
    }
    \label{tab:ablation-fve}
    \footnotesize
    \setlength{\tabcolsep}{3pt}
    \begin{tabularx}{0.6\linewidth}{l *{3}{>{\centering\arraybackslash}X}}
        \toprule
        & \multicolumn{3}{c}{FVE-ms (mm) $\downarrow$} \\
        \cmidrule(l){2-4}
        Method & Low \scriptsize(92.8\%) & Severe \scriptsize(7.2\%) & All \\
        \midrule
        Per-frame     & 4.42 & 12.17 & 4.97 \\
        Per-frame + SG & \tsecond{4.33} & 10.32 & 4.76 \\
        Interpolation & 4.34 & \tsecond{7.39} & \tsecond{4.55} \\
        \midrule
        \oursrow \oursname & \tbest{4.12} & \tbest{6.11} & \tbest{4.26} \\
        \bottomrule
    \end{tabularx}
\end{table}

%% file: tables/runtime_cost.tex
\begin{table}[!htb]
    \centering
    \caption{
        \textbf{Runtime and peak GPU memory.}
        Runtime in seconds per frame (s/fr) and peak GPU memory (GB) of each step, grouped by function, for
        \oursname, \sokestar~\citep{zuo2025signs} (our re-implementation of SOKE), DexAvatar~\citep{Kundu_2026_WACV},
        and SGNify~\citep{forte2023reconstructing}, on one A100 GPU with 8 CPU cores.
        All runtimes are \emph{non-marginal}: the total time of each step on the same $52$-frame clip divided by
        its number of frames, thus including fixed per-clip costs such as model loading.
        Total memory is the peak over the whole run, not the sum of the rows.
        Best total in bold, second best underlined.
    }
    \label{tab:computational-cost}
    \setlength{\tabcolsep}{2pt}
    \renewcommand{\arraystretch}{1.1}
    \footnotesize
    \resizebox{\linewidth}{!}{%
    \begin{tabular}{@{}l lcc lcc lcc lcc@{}}
        \toprule
        & \multicolumn{3}{c}{\oursname}
        & \multicolumn{3}{c}{\sokestar~\citep{zuo2025signs}}
        & \multicolumn{3}{c}{DexAvatar~\citep{Kundu_2026_WACV}}
        & \multicolumn{3}{c}{SGNify~\citep{forte2023reconstructing}} \\
        \cmidrule(lr){2-4} \cmidrule(lr){5-7} \cmidrule(lr){8-10} \cmidrule(l){11-13}
        Stage
        & Module & s/fr & GB
        & Module & s/fr & GB
        & Module & s/fr & GB
        & Module & s/fr & GB \\
        \midrule
        \multirow{2}{*}{Preproc.\ \& detection}
        & Preprocessing & 0.14 & $<$0.1 & Preprocessing & 0.15 & $<$0.1 & & & & YOLO & $<$0.10 & -- \\
        & RTMDet & 0.17 & 0.7 & RTMDet & 0.17 & 0.7 & & & & MediaPipe ($\times2$) & 0.10 & 3.5 \\
        \midrule
        \multirow{2}{*}{Body \& keypoints}
        & GVHMR & 1.07 & 7.0 & OSX & 1.09 & 8.4 & Sapiens-1B + RTMDet & 3.90 & 10.0 & ViTPose & 0.90 & 3.3 \\
        & Sapiens2 & 0.87 & 11.0 & & & & SMPLer-X-H32 & 4.90 & 54.7 & & & \\
        \midrule
        \multirow{2}{*}{Hands}
        & WiLoR & 0.68 & 11.0 & WiLoR & 0.70 & 10.5 & Mean shape + HaMeR & 6.40 & 12.1 & SMPLify-X (R) & 19.10 & 12.4 \\
        & Blur score & 0.01 & $<$0.1 & & & & & & & & & \\
        \midrule
        \multirow{2}{*}{Face}
        & Occlusion score & 0.06 & 0.8 & & & & & & & SPECTRE & 0.40 & 30.1 \\
        & TEASER + refiner & 2.62 & 1.4 & & & & & & & & & \\
        \midrule
        \multirow{3}{*}{Fitting \& refinement}
        & Body--hand fit & 0.25 & 0.8 & SMPL-X fit & 0.28 & 3.7 & SMPLify-X & 12.90 & 1.2 & Sign priors & $<$0.10 & 3.5 \\
        & Fusion + hand refinement & 0.26 & 1.3 & & & & & & & SGNify fit & 45.30 & 15.5 \\
        & & & & & & & & & & Video output & $<$0.10 & 3.5 \\
        \midrule
        \textbf{Total}
        & & \tsecond{6.13} & \tsecond{11.3}
        & & \tbest{2.39} & \tbest{10.7}
        & & 28.10 & 54.7
        & & 65.80 & 30.1 \\
        \bottomrule
    \end{tabular}%
    }
\end{table}

%% file: main.bib
@String(PAMI = {IEEE Trans. Pattern Anal. Mach. Intell.})

@String(CVPR= {IEEE Conf. Comput. Vis. Pattern Recog.})

@String(ICCV= {Int. Conf. Comput. Vis.})

@String(ECCV= {Eur. Conf. Comput. Vis.})

@String(NIPS= {Adv. Neural Inform. Process. Syst.})

@String(ICPR = {Int. Conf. Pattern Recog.})

@String(TOG= {ACM Trans. Graph.})

@String(ACMMM= {ACM Int. Conf. Multimedia})

@String(ICASSP=	{ICASSP})

@String(ICLR = {Int. Conf. Learn. Represent.})

@String(PR   = {Pattern Recognition})

@String(AAAI = {AAAI})

@String(CVPRW= {IEEE Conf. Comput. Vis. Pattern Recog. Worksh.})

@String(PAMI  = {IEEE TPAMI})

@String(CVPR  = {CVPR})

@String(ICCV  = {ICCV})

@String(ECCV  = {ECCV})

@String(NIPS  = {NeurIPS})

@String(ICPR  = {ICPR})

@String(TOG   = {ACM TOG})

@String(ACMMM = {ACM MM})

@String(ICLR  = {ICLR})

@String(PR = {PR})

@String(CVPRW= {CVPRW})

@String(ICMI = {ICMI})

@String(WACV = {WACV})

@String(THREEDV = {3DV})

@String(ICCVW = {ICCVW})

@String(SIGGRAPH = {SIGGRAPH})

@String(CVPRF = {CVPR Findings})

@String(TIST = {ACM TIST})

@String(ICASSPW = {ICASSPW})

@String(FPSYG = {Front. Psychol.})

@String(SPIE = {Proc. SPIE})

@String(JDSDE = {J. Deaf Stud. Deaf Educ.})

@String(CVPRWAVR = {CVPR Workshop on Computer Vision for Augmented and Virtual Reality})

@String(SIGGRAPHASIA = {SIGGRAPH Asia})

@inproceedings{zuo2025signs,
  author = {Zuo, RongLai and Potamias, Rolandos Alexandros and Ververas, Evangelos and Deng, JianKang and Zafeiriou, Stefanos P.},
  title = {Signs as tokens: A retrieval-enhanced multilingual sign language generator},
  booktitle = ICCV,
  year = {2025},
}

@misc{wfd,
  author = {{WFD}},
  title = {{World Federation of the Deaf}},
  year = {2026},
  howpublished = {\url{https://wfdeaf.org/contact/faqs/}},
  }

@inproceedings{liu2026kinematics,
  author = {Liu, Chang and Han, Ke and Talon, Davide and Ricci, Elisa and Sebe, Nicu},
  title = {Kinematics-Centric Continuous Sign Language Retrieval with Gloss-Guided Boundary-Aware Alignment},
  booktitle = ACMMM,
  year = {2026},
  doi = {10.1145/3767308.3835973},
}

@inproceedings{forte2023reconstructing,
  author = {Forte, Maria-Paola and Kulits, Peter and Huang, Chun-Hao P. and Choutas, Vasileios and Tzionas, Dimitrios and Kuchenbecker, Katherine J. and Black, Michael J.},
  title = {Reconstructing signing avatars from video using linguistic priors},
  booktitle = CVPR,
  year = {2023},
}

@article{zuo2026madis,
  title={{MaDiS}: Taming Masked Diffusion Language Models for Sign Language Generation},
  author={RongLai Zuo and Rolandos Alexandros Potamias and Qi Sun and Evangelos Ververas and JianKang Deng and Zafeiriou, Stefanos P.},
  journal={arXiv preprint arXiv:2601.19577},
  year={2026},
}

@inproceedings{baltatzis2024neural,
  author = {Baltatzis, Vasileios and Potamias, Rolandos Alexandros and Ververas, Evangelos and Sun, Guanxiong and Deng, JianKang and Zafeiriou, Stefanos P.},
  title = {Neural sign actors: A diffusion model for {3D} sign language production from text},
  booktitle = CVPR,
  year = {2024},
}

@inproceedings{zuo2024simple,
  author = {Zuo, RongLai and Wei, Fangyun and Chen, Zenggui and Mak, Brian and Yang, Jiaolong and Tong, Xin},
  title = {A simple baseline for spoken language to sign language translation with {3D} avatars},
  booktitle = ECCV,
  year = {2024}
}

@inproceedings{khan2025signflow,
  author = {Khan, Nabeela and Wu, Bowen and Tan, Sihan and Ishi, Carlos Toshinori and Nakadai, Kazuhiro},
  title = {{SignFlow}: End-to-end sign language generation for one-to-many modeling using conditional flow matching},
  booktitle = ICMI,
  year = {2025},
}

@inproceedings{yu2024signavatars,
  author = {Yu, Zhengdi and Huang, Shaoli and Cheng, Yongkang and Birdal, Tolga},
  title = {{SignAvatars}: A large-scale {3D} sign language holistic motion dataset and benchmark},
  booktitle = ECCV,
  year = {2024},
}

@inproceedings{zhang2026large,
  author = {Zhang, Sen and He, Xiaoxiao and Liu, Di and Xia, Zhaoyang and Zhao, Mingyu and Tan, Chaowei and Li, Vivian and Liu, Bo and Metaxas, Dimitris N. and Kapadia, Mubbasir},
  title = {Large Sign Language Models: Toward {3D} {American} Sign Language Translation},
  booktitle = WACV,
  year = {2026},
}

@inproceedings{kratimenos2021independent,
  author = {Kratimenos, Agelos and Pavlakos, Georgios and Maragos, Petros},
  title = {Independent sign language recognition with {3D} body, hands, and face reconstruction},
  booktitle = ICASSP,
  year = {2021}
  }

@article{fang2025signx,
  author = {Fang, Sen and Feng, Yalin and Sui, Chunyu and Zhong, Hongbin and Zhang, Yanxin and Yi, Hongwei and Hu, Hezhen and Metaxas, Dimitris N.},
  title = {{SignX}: Continuous Sign Recognition in Compact Pose-Rich Latent Space},
  journal = {arXiv preprint arXiv:2504.16315},
  year = {2025},
}

@inproceedings{pavlakos2024reconstructing,
  author = {Pavlakos, Georgios and Shan, Dandan and Radosavovic, Ilija and Kanazawa, Angjoo and Fouhey, David and Malik, Jitendra},
  title = {Reconstructing hands in {3D} with transformers},
  booktitle = CVPR,
  year = {2024},
}

@inproceedings{liu2025teaser,
  author = {Liu, Yunfei and Zhu, Lei and Lin, Lijian and Zhu, Ye and Zhang, Ailing and Li, Yu},
  title = {{TEASER}: Token enhanced spatial modeling for expressions reconstruction},
  booktitle = ICLR,
  year = {2025}
}

@inproceedings{yang2023effective,
  author = {Yang, Zhendong and Zeng, Ailing and Yuan, Chun and Li, Yu},
  title = {Effective whole-body pose estimation with two-stages distillation},
  booktitle = ICCVW,
  year = {2023},
}

@inproceedings{DBLP:conf/cvpr/LiCLG26,
  author = {Bohao Li and Zhicheng Cao and Huixian Li and Yangming Guo},
  title = {{CIGPose}: Causal Intervention Graph Neural Network for Whole-Body Pose Estimation},
  booktitle = CVPR,
  year = {2026},

}

@inproceedings{DBLP:conf/eccv/KhirodkarBMZJSAS24,
  author = {Rawal Khirodkar and Timur M. Bagautdinov and Julieta Martinez and Su, Zhaoen and Austin James and Peter Selednik and Stuart Anderson and Shunsuke Saito},
  title = {Sapiens: Foundation for Human Vision Models},
  booktitle = ECCV,
  year = {2024}
}

@inproceedings{DBLP:conf/cvpr/JooSS18,
  author = {Hanbyul Joo and Tomas Simon and Yaser Sheikh},
  title = {Total Capture: {A} {3D} Deformation Model for Tracking Faces, Hands, and Bodies},
  booktitle = CVPR,
  year = {2018}
}

@inproceedings{DBLP:conf/cvpr/XuBZFSS20,
  author = {Hongyi Xu and Eduard Gabriel Bazavan and Andrei Zanfir and William T. Freeman and Rahul Sukthankar and Cristian Sminchisescu},
  title = {{GHUM} {\&} {GHUML:} Generative {3D} Human Shape and Articulated Pose Models},
  booktitle = CVPR,
  year = {2020}
}

@inproceedings{xiang2019monocular,
  author = {Xiang, Donglai and Joo, Hanbyul and Sheikh, Yaser},
  title = {Monocular total capture: Posing face, body, and hands in the wild},
  booktitle = CVPR,
  year = {2019}
}

@inproceedings{SMPL-X:2019,
  author = {Pavlakos, Georgios and Choutas, Vasileios and Ghorbani, Nima and Bolkart, Timo and Osman, Ahmed A. A. and Tzionas, Dimitrios and Black, Michael J.},
  title = {Expressive Body Capture: {3D} Hands, Face, and Body from a Single Image},
  booktitle = CVPR,
  year = {2019}

}

@inproceedings{rong2021frankmocap,
  author = {Rong, Yu and Shiratori, Takaaki and Joo, Hanbyul},
  title = {{FrankMocap}: A Monocular {3D} Whole-Body Pose Estimation System via Regression and Integration},
  booktitle = ICCVW,
  year = {2021}
}

@inproceedings{ExPose:2020,
  author = {Choutas, Vasileios and Pavlakos, Georgios and Bolkart, Timo and Tzionas, Dimitrios and Black, Michael J.},
  title = {Monocular Expressive Body Regression through Body-Driven Attention},
  booktitle = ECCV,
  year = {2020}
}

@inproceedings{PIXIE:2021,
  author = {Yao Feng and Vasileios Choutas and Timo Bolkart and Dimitrios Tzionas and Michael J. Black},
  title = {Collaborative Regression of Expressive Bodies using Moderation},
  booktitle = THREEDV,
  year = {2021},
}

@inproceedings{Moon_2022_CVPRW_Hand4Whole,
  author = {Moon, Gyeongsik and Choi, Hongsuk and Lee, Kyoung Mu},
  title = {Accurate {3D} Hand Pose Estimation for Whole-Body {3D} Human Mesh Estimation},
  booktitle = CVPRW,
  year = {2022}
}

@article{pymafx2023,
  author = {Zhang, Hongwen and Tian, Yating and Zhang, Yuxiang and Li, Mengcheng and An, Liang and Sun, Zhenan and Liu, Yebin},
  title = {{PyMAF-X}: Towards Well-aligned Full-body Model Regression from Monocular Images},
  journal = PAMI,
  year = {2023}
}

@inproceedings{lin2023one,
  author = {Lin, Jing and Zeng, Ailing and Wang, Haoqian and Zhang, Lei and Li, Yu},
  title = {One-Stage {3D} Whole-Body Mesh Recovery with Component Aware Transformer},
  booktitle = CVPR,
  year = {2023},
}

@inproceedings{cai2023smplerx,
  author = {Cai, Zhongang and Yin, Wanqi and Zeng, Ailing and Wei, Chen and Sun, Qingping and Wang, Yanjun and Pang, Hui En and Mei, Haiyi and Zhang, Mingyuan and Zhang, Lei and Loy, Chen Change and Yang, Lei and Liu, Ziwei},
  title = {{SMPLer-X}: Scaling up expressive human pose and shape estimation},
  booktitle = NIPS,
  year = {2023}
}

@inproceedings{Sun_2024_CVPR,
  author = {Sun, Qingping and Wang, Yanjun and Zeng, Ailing and Yin, Wanqi and Wei, Chen and Wang, Wenjia and Mei, Haiyi and Leung, Chi-Sing and Liu, Ziwei and Yang, Lei and Cai, Zhongang},
  title = {{AiOS}: All-in-One-Stage Expressive Human Pose and Shape Estimation},
  booktitle = CVPR,
  year = {2024},
}

@inproceedings{wu2026pear,
  author = {Wu, Jiahao and Liu, Yunfei and Lin, Lijian and Zhu, Ye and Zhu, Lei and Li, Jingyi and Li, Yu},
  title = {{PEAR}: Pixel-aligned Expressive humAn mesh Recovery},
  booktitle = SIGGRAPH,
  year = {2026},
}

@inproceedings{Potamias_2025_CVPR,
  author = {Potamias, Rolandos Alexandros and Zhang, Jinglei and Deng, JianKang and Zafeiriou, Stefanos P.},
  title = {{WiLoR}: End-to-end {3D} Hand Localization and Reconstruction in-the-wild},
  booktitle = CVPR,
  year = {2025},
}

@inproceedings{filntisis2023spectre,
  author = {Filntisis, Panagiotis P. and Retsinas, George and Paraperas-Papantoniou, Foivos and Katsamanis, Athanasios and Roussos, Anastasios and Maragos, Petros},
  title = {{SPECTRE}: Visual Speech-Aware Perceptual {3D} Facial Expression Reconstruction from Videos},
  booktitle = CVPRW,
  year = {2023}
}

@inproceedings{wham:cvpr:2024,
  author = {Shin, Soyong and Kim, Juyong and Halilaj, Eni and Black, Michael J.},
  title = {{WHAM}: Reconstructing World-grounded Humans with Accurate {3D} Motion},
  booktitle = CVPR,
  year = {2024}
}

@inproceedings{shen2024gvhmr,
  author = {Shen, Zehong and Pi, Huaijin and Xia, Yan and Cen, Zhi and Peng, Sida and Hu, Zechen and Bao, Hujun and Hu, Ruizhen and Zhou, Xiaowei},
  title = {World-Grounded Human Motion Recovery via Gravity-View Coordinates},
  booktitle = SIGGRAPHASIA,
  year = {2024},
}

@inproceedings{Kundu_2026_WACV,
  author = {Kundu, Kaustubh and Barua, Hrishav Bakul and Robertson-Bell, Lucy and Cai, Zhixi and Stefanov, Kalin},
  title = {{DexAvatar}: {3D} Sign Language Reconstruction with Hand and Body Pose Priors},
  booktitle = WACV,
  year = {2026},
}

@article{alghamdi2026tamaththul3d,
  author = {Alghamdi, Eyad and Altuuaim, Sattam and Ghulam, Obay and Qutah, Abdulrahman and Basoodan, Yousef},
  title = {{Tamaththul3D}: High-Fidelity {3D} {Saudi} Sign Language Avatars from Monocular Video},
    journal = {arXiv preprint arXiv:2605.05367},
    year = {2026},
}

@inproceedings{Tempfli_2026_CVPR,
  author = {Tempfli, Levente and Huber, Stephan and Koller, Oscar and Duarte, Amanda},
  title = {{How2Sign-Synth3D}: Markerless Holistic Sign Language Performance Capture and Synthetic Data for Dense Landmark Tracking},
  booktitle = CVPRF,
  year = {2026},
}

@inproceedings{wang2026phosa,
  author = {Wang, Haodong and Hu, Hezhen and Zhou, Wengang and Li, Houqiang},
  title = {{PHOSA}: Photorealistic {3D} Sign Avatar Modeling and Benchmark},
  booktitle = ECCV,
  year = {2026},
}

@article{brock2020learning,
  author = {Brock, Heike and Law, Felix and Nakadai, Kazuhiro and Nagashima, Yuji},
  title = {Learning Three-dimensional Skeleton Data from Sign Language Video},
  journal = TIST,
  year = {2020},
}

@inproceedings{Krishna_2021_ICCV,
  author = {Krishna, Shyam and P, Vijay Vignesh and J, Dinesh Babu},
  title = {{SignPose}: Sign Language Animation Through {3D} Pose Lifting},
  booktitle = ICCVW,
  year = {2021},
}

@inproceedings{ivashechkin2023improving,
  author = {Ivashechkin, Maksym and Mendez, Oscar and Bowden, Richard},
  title = {Improving {3D} Pose Estimation For Sign Language},
  booktitle = ICASSPW,
  year = {2023},

}

@article{10.3389/fpsyg.2022.992589,
  author = {Loos, Cornelia and German, Austin and Meier, Richard P.},
  title = {Simultaneous structures in sign languages: Acquisition and emergence},
  journal = FPSYG,
  year = {2022},
}

@incollection{Sandler_Lillo-Martin_2006,
    author    = {Sandler, Wendy and Lillo-Martin, Diane},
    title     = {One Human Language or Two?},
    booktitle = {Sign Language and Linguistic Universals},
    publisher = {Cambridge University Press},
    year      = {2006},
    doi       = {10.1017/CBO9781139163910.003},
}

@inproceedings{csldaily,
  author = {Zhou, Hao and Zhou, Wengang and Qi, Weizhen and Pu, Junfu and Li, Houqiang},
  title = {Improving sign language translation with monolingual data by sign back-translation},
  booktitle = CVPR,
  year = {2021},
}

@inproceedings{phoenix,
  author = {Camgoz, Necati Cihan and Hadfield, Simon and Koller, Oscar and Ney, Hermann and Bowden, Richard},
  title = {Neural sign language translation},
  booktitle = CVPR,
  year = {2018},
}

@inproceedings{li2025uni,
  author = {Li, Zecheng and Zhou, Wengang and Zhao, Weichao and Wu, Kepeng and Hu, Hezhen and Li, Houqiang},
  title = {{Uni-Sign}: Toward unified sign language understanding at scale},
  booktitle = ICLR,
  year = {2025},
}

@article{guan2025mska,
  author = {Guan, Mo and Wang, Yan and Ma, Guangkun and Liu, Jiarui and Sun, Mingzu},
  title = {{MSKA}: Multi-stream keypoint attention network for sign language recognition and translation},
  journal = PR,
  year = {2025},
}

@inproceedings{jiao2023cosign,
  author = {Jiao, Peiqi and Min, Yuecong and Li, Yanan and Wang, Xiaotao and Lei, Lei and Chen, Xilin},
  title = {{CoSign}: Exploring co-occurrence signals in skeleton-based continuous sign language recognition},
  booktitle = ICCV,
  year = {2023},
}

@inproceedings{zhao2024conditional,
  author = {Zhao, Rui and Zhang, Liang and Fu, Biao and Hu, Cong and Su, Jinsong and Chen, Yidong},
  title = {Conditional variational autoencoder for sign language translation with cross-modal alignment},
  booktitle = AAAI,
  year = {2024},
}

@article{yin2025smplest,
  author = {Yin, Wanqi and Cai, Zhongang and Wang, Ruisi and Zeng, Ailing and Wei, Chen and Sun, Qingping and Mei, Haiyi and Wang, Yanjun and Pang, Hui En and Zhang, Mingyuan and Zhang, Lei and Loy, Chen Change and Yamashita, Atsushi and Yang, Lei and Liu, Ziwei},
  title = {{SMPLest-X}: Ultimate scaling for expressive human pose and shape estimation},
  journal = PAMI,
  year = {2026},
}

@misc{trivis,
  author = {Son Dinh Nguyen and Duc-Tri Tran and Dai Lam Le and Cong-Thai Dinh and Dang Huy Pham Nguyen and Thieu Thanh Nguyen and Cong Huy Nguyen and Ha Bach Viet and Minh Hoai and Phi Le Nguyen},
  title = {{TriViS}: A Large-Scale Multi-View Benchmark for {Vietnamese} Sign Language Recognition},
  howpublished = {Preprint},
  year = {2026},
}

@book{Sandler1989,
    author    = {Sandler, Wendy},
    title     = {Phonological Representation of the Sign: Linearity and Nonlinearity in {American} Sign Language},
    series    = {Publications in Language Sciences},
    number    = {32},
    publisher = {Foris Publications},
    address   = {Dordrecht},
    year      = {1989},
}

@article{Liddellmovementhold,
  author = {Liddell, Scott and Johnson, Robert},
  title = {{American} Sign Language: The Phonological Base},
  journal = {Sign Language Studies},
  year = {1989},
}

@inproceedings{richard2021meshtalk,
  author = {Richard, Alexander and Zollh{\"o}fer, Michael and Wen, Yandong and de la Torre, Fernando and Sheikh, Yaser},
  title = {{MeshTalk}: {3D} Face Animation from Speech using Cross-Modality Disentanglement},
  booktitle = ICCV,
  year = {2021},
}

@inproceedings{creteroffet,
  author = {Crété-Roffet, Frédérique and Dolmière, Thierry and Ladret, Patricia and Nicolas, Marina},
  title = {The Blur Effect: Perception and Estimation with a New No-Reference Perceptual Blur Metric},
  booktitle = {Human Vision and Electronic Imaging XII},
  series = SPIE,
  year = {2007},
}

@inproceedings{huang2022eccv-realtime,
  author    = {Huang, Zhewei and Zhang, Tianyuan and Heng, Wen and Shi, Boxin and Zhou, Shuchang},
  title     = {Real-Time Intermediate Flow Estimation for Video Frame Interpolation},
  booktitle = ECCV,
  year      = {2022},
}

@inproceedings{Nah_2017_CVPR,
  author = {Nah, Seungjun and Kim, Tae Hyun and Lee, Kyoung Mu},
  title = {Deep Multi-Scale Convolutional Neural Network for Dynamic Scene Deblurring},
  booktitle = CVPR,
  year = {2017},
}

@inproceedings{SMIRK:CVPR:2024,
  author = {Retsinas, George and Filntisis, Panagiotis P. and Danecek, Radek and Abrevaya, Victoria F. and Roussos, Anastasios and Bolkart, Timo and Maragos, Petros},
  title = {{3D} Facial Expressions through Analysis-by-Neural-Synthesis},
  booktitle = CVPR,
  year = {2024},
}

@article{DecafTOG2023,
  author = {Shimada, Soshi and Golyanik, Vladislav and P\'{e}rez, Patrick and Theobalt, Christian},
  title = {Decaf: Monocular Deformation Capture for Face and Hand Interactions},
  journal = TOG,
  year = {2023},
}

@inproceedings{Oh_2023_CVPR,
  author = {Oh, Yeonguk and Park, JoonKyu and Kim, Jaeha and Moon, Gyeongsik and Lee, Kyoung Mu},
  title = {Recovering {3D} Hand Mesh Sequence From a Single Blurry Image: A New Dataset and Temporal Unfolding},
  booktitle = CVPR,
  year = {2023},
}

@inproceedings{wudice,
  author = {Wu, Qingxuan and Dou, Zhiyang and Xu, Sirui and Shimada, Soshi and Wang, Chen and Yu, Zhengming and Liu, Yuan and Lin, Cheng and Cao, Zeyu and Komura, Taku and Golyanik, Vladislav and Theobalt, Christian and Wang, Wenping and Liu, Lingjie},
  title = {{DICE}: End-to-end Deformation Capture of Hand-Face Interactions from a Single Image},
  booktitle = ICLR,
  year = {2025},

}

@inproceedings{Fu_2023_ICCV,
  author = {Fu, Qichen and Liu, Xingyu and Xu, Ran and Niebles, Juan Carlos and Kitani, Kris M.},
  title = {Deformer: Dynamic Fusion Transformer for Robust Hand Pose Estimation},
  booktitle = ICCV,
  year = {2023},
}

@article{Lugaresi2019MediaPipeAF,
  author = {Camillo Lugaresi and Jiu-Qiang Tang and Hadon Nash and Chris McClanahan and Esha Uboweja and Michael P. Hays and Fan Zhang and Chuo-Ling Chang and Ming-Guang Yong and Juhyun Lee and Wan-Teh Chang and Wei Hua and Manfred Georg and Matthias Grundmann},
  title = {{MediaPipe}: A Framework for Building Perception Pipelines},
    journal = {arXiv preprint arXiv:1906.08172},
    year = {2019},
}

@article{flame2017,
  author = {Li, Tianye and Bolkart, Timo and Black, Michael J. and Li, Hao and Romero, Javier},
  title = {Learning a model of facial shape and expression from {4D} scans},
  journal = TOG,
  year = {2017},
}

@article{stokoe2005sign,
  author = {Stokoe, William C.},
  title = {Sign Language Structure: An Outline of the Visual Communication Systems of the {American} Deaf},
  journal = JDSDE,
  year = {2005},
}

@incollection{pfau2010nonmanuals,
    author    = {Pfau, Roland and Quer, Josep},
    title     = {Nonmanuals: Their Grammatical and Prosodic Roles},
    booktitle = {Sign Languages},
    editor    = {Brentari, Diane},
    series    = {Cambridge Language Surveys},
    publisher = {Cambridge University Press},
    year      = {2010},
}

@book{boyesbraem2001hands,
    editor    = {Boyes Braem, Penny and Sutton-Spence, Rachel},
    title     = {The Hands Are the Head of the Mouth: The Mouth as Articulator in Sign Languages},
    series    = {International Studies on Sign Language and Communication of the Deaf},
    volume    = {39},
    publisher = {Signum},
    address   = {Hamburg},
    year      = {2001},
}

@inproceedings{duarte2021how2sign,
  author = {Duarte, Amanda and Palaskar, Shruti and Ventura, Lucas and Ghadiyaram, Deepti and DeHaan, Kenneth and Metze, Florian and Torres, Jordi and Giró-i-Nieto, Xavier},
  title = {{How2Sign}: A Large-scale Multimodal Dataset for Continuous {American} Sign Language},
  booktitle =  CVPR,
  year = {2021},
}

@inproceedings{khirodkar2026sapiens2,
  author = {Khirodkar, Rawal and Wen, He and Martinez, Julieta and Dong, Yuan and Su, Zhaoen  and Saito, Shunsuke},
  title = {Sapiens2},
  booktitle = ICLR,
  year = {2026},
}

@inproceedings{kartynnik2019real,
  author = {Kartynnik, Yury and Ablavatski, Artsiom and Grishchenko, Ivan and Grundmann, Matthias},
  title = {Real-time facial surface geometry from monocular video on mobile {GPUs}},
  booktitle = CVPRWAVR,
  year = {2019},
}

@inproceedings{danecek2022emoca,
  title = {{EMOCA}: Emotion Driven Monocular Face Capture and Animation},
  author = {Dan{\v{e}}{\v{c}}ek, Radek and Black, Michael J. and Bolkart, Timo},
  booktitle = CVPR,
  year = {2022}
}

@inproceedings{yan2018stgcn,
  title     = {Spatial Temporal Graph Convolutional Networks for Skeleton-Based Action Recognition},
  author    = {Yan, Sijie and Xiong, Yuanjun and Lin, Dahua},
  booktitle = AAAI,
  year      = {2018}
}

@inproceedings{pechpacheco2000diatom,
  author    = {Pech-Pacheco, Jos{\'e} Luis and Crist{\'o}bal, Gabriel and Chamorro-Mart{\'i}nez, Jes{\'u}s and Fern{\'a}ndez-Valdivia, Joaqu{\'i}n},
  title     = {Diatom Autofocusing in Brightfield Microscopy: A Comparative Study},
  booktitle = ICPR,
  year      = {2000},
}

@article{rother2004grabcut,
  author  = {Rother, Carsten and Kolmogorov, Vladimir and Blake, Andrew},
  title   = {{GrabCut}: Interactive Foreground Extraction Using Iterated Graph Cuts},
  journal = TOG,
  year    = {2004},
}

@article{MANO:SIGGRAPHASIA:2017,
  author = {Romero, Javier and Tzionas, Dimitrios and Black, Michael J.},
  title = {Embodied Hands: Modeling and Capturing Hands and Bodies Together},
  journal = TOG,
  year = {2017}
}

@article{liu2020mbart,
  title={Multilingual Denoising Pre-training for Neural Machine Translation},
  author={Liu, Yinhan and Gu, Jiatao and Goyal, Naman and Li, Xian and Edunov, Sergey and Ghazvininejad, Marjan and Lewis, Mike and Zettlemoyer, Luke},
  journal={TACL}, year={2020}
}
